\documentclass[10pt,twocolumn,letterpaper]{article}

\usepackage{cvpr}              

\usepackage{soul}
\usepackage{float} 
\usepackage{cuted}
\usepackage{capt-of}
\usepackage{booktabs}
\usepackage{tabularx}
\usepackage{makecell}
\usepackage{xcolor}
\usepackage{amsmath}
\usepackage{amssymb}
\usepackage{bm}
\usepackage[table]{xcolor}
\usepackage{multirow}
\usepackage{xcolor,colortbl}
\usepackage[table]{xcolor}
\usepackage{subcaption}   

\definecolor{oursrow}{HTML}{EEF3FB}
\definecolor{gaingreen}{HTML}{2E8B57}
\definecolor{groupgray}{gray}{0.45}

\newcolumntype{G}{@{\hspace{\tabcolsep}}l}   
\newcommand{\gain}[1]{{\scriptsize\textcolor{gaingreen}{+#1}}}
\newcommand{\grp}[2]{\multicolumn{#1}{@{}l}{\textcolor{groupgray}{\footnotesize\textit{#2 backbone}}}}

\definecolor{cvprblue}{rgb}{0.21,0.49,0.74}
\usepackage[pagebackref,breaklinks,colorlinks,allcolors=cvprblue]{hyperref}
\usepackage{adjustbox}

\def\confName{CVPR}
\def\confYear{2027}

\title{\textit{One Object, Many Forms:} Equivariant Object Representations in Vision Foundation Models via Post-Training}

\author{
    Syed Mohammed Danish\thanks{Equal contribution.} \quad
    Rishubh Parihar\footnotemark[1] \quad
    R. Venkatesh Babu \\
    Vision and AI Lab, IISc Bangalore
}

\newcommand{\benchmark}{\textsc{ObjectIP-Bench}}
\newcommand{\method}{\textsc{EquiIPped}}
\newcommand{\ipt}{IP transformation}
\newcommand{\ipts}{IP transformations}

\begin{document}
\maketitle

\begin{strip}
    \centering
    \vspace{-1.75cm}
    \includegraphics[width=\textwidth]{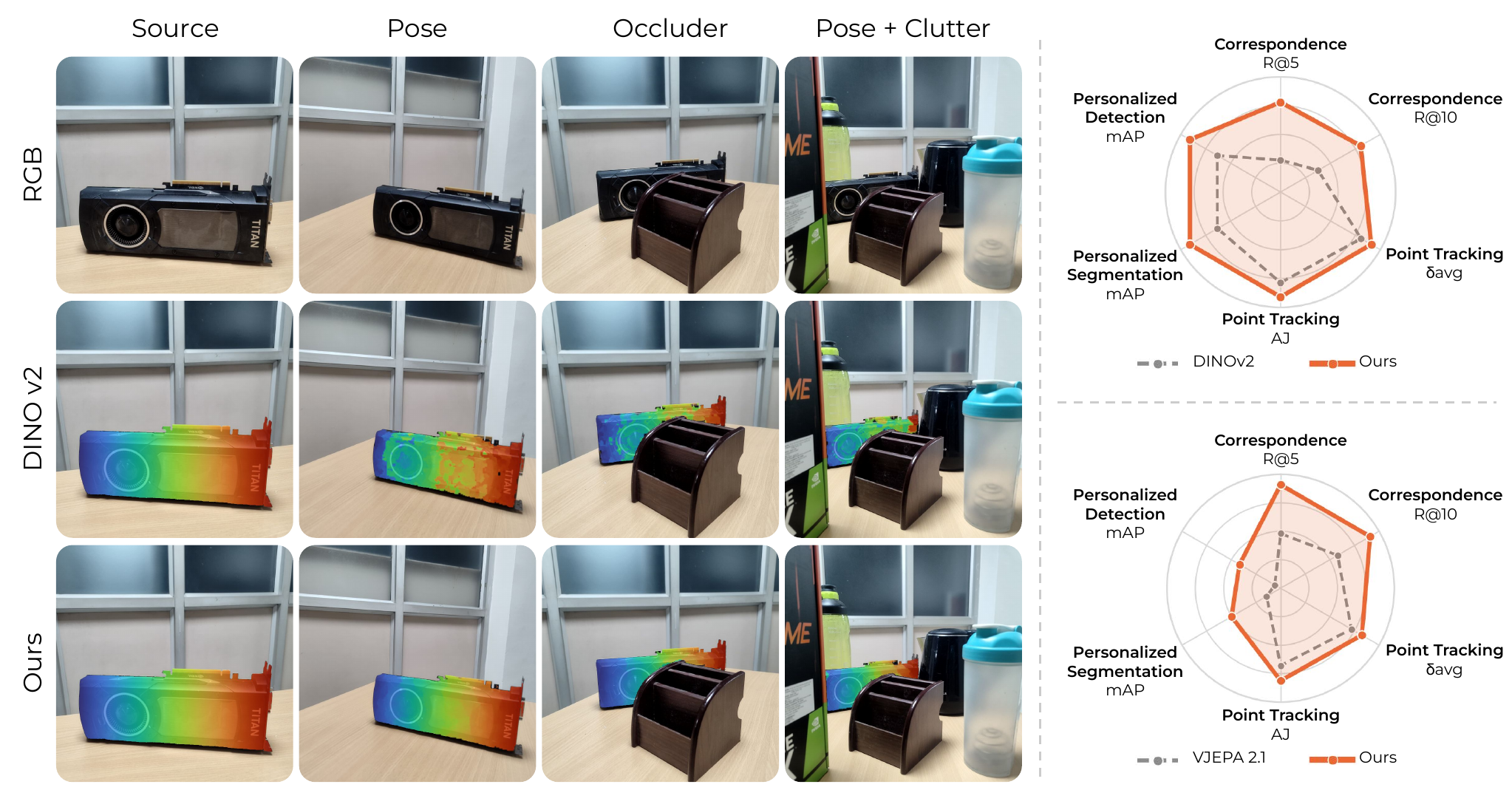}
    \vspace{-6mm}
    \captionof{figure}{\textbf{Left.} Feature equivariance of vision foundation models under object identity-preserving transformations. Given a source image containing an isolated object, we apply a range of such transforms (top row) and visualize features extracted from pretrained DINOv2 (middle row) versus our fine-tuned model (bottom row). Matching colors indicate corresponding semantic features. To visualize dense correspondences, we sample points in the object region of the transformed image and retrieve their nearest neighbors in the source image's feature space. An ideal equivariant representation preserves smooth spatial gradations across all transformations. While pretrained DINOv2 features drift, exhibiting erroneous correspondences and broken color gradients, our method maintains consistent, spatially coherent object representations.
    \textbf{Right.} Downstream task performance using DINOv2 and V-JEPA 2.1 backbones. We evaluate our representations on real-world object-centric tasks including keypoint correspondence, video point tracking, and personalized detection and segmentation of tagged objects, demonstrating consistent performance gains over base models across both the foundation models and tasks.}
    \vspace{-4mm}
    \label{fig:teaser}
\end{strip}

\vspace{-6mm}
\begin{abstract}
Vision foundation models trained via self-supervised learning learn powerful semantic representations, yet their robustness to spatial and contextual changes in objects remains poorly understood. In this work, we study foundation model equivariance under object identity-preserving transformations (\ipts{}) -- operations that alter an object's 3D position, orientation, background, or scene composition. To systematically evaluate this, we introduce \benchmark{}, a diverse benchmark of paired images capturing controlled \ipts{}. Evaluating state-of-the-art DINO and V-JEPA models reveals that existing features drift significantly under moderate-to-large transformations, such as pose changes and scene clutter. To bridge this gap, we propose a fine-tuning approach with dual, complementary objectives: a local feature-matching loss to enforce dense correspondence consistency and a global consistency loss to ensure that pooled object representations remain invariant under transformations. Despite being trained on synthetic data, our fine-tuned models exhibit strong object equivariance and yield substantial gains across downstream tasks benchmarked on real datasets, including video object tracking, correspondence estimation, and personalized representation learning.

\end{abstract}

    
\vspace{-4mm}
\section{Introduction}
\label{sec:intro}
\vspace{-1mm}


Recently, self-supervised vision foundation models~\cite{dino,dinov2,dinov3,ijepa,vjepa,vjepa21} have emerged as a standard source of visual representations across a wide range of tasks, including dense perception~\cite{depthanything, depth_anything_v2, cutler, dino_tracker_2024, amradio}, 3D reconstruction~\cite{vggt,any4d,depthanything3,mapanything,pi3}, world modeling~\cite{zhou2024dinowmworldmodelspretrained,assran2025vjepa2selfsupervisedvideo,karypidis2025dinoforesight,backtothefeatures}, and robot policy learning~\cite{dipalo2024dinobotrobotmanipulationretrieval, wang2024d3fields,kim24openvla,shang2024theia}. These applications inherently assume that learned features remain consistently anchored to the physical points and objects they represent across varying environments. For instance, a tracker relies on stable point-to-point correspondences across video frames, while an interactive agent must reliably recognize an object under novel viewpoints. However, current vision foundation models frequently violate this core assumption. As illustrated in \Cref{fig:teaser}, when the graphics card undergoes object identity-preserving transformations (\ipts{}) such as rotation, partial occlusion, or distractor addition, feature correspondences extracted by pretrained DINOv2 drift significantly, manifesting as broken color gradients and erroneous point assignments.


We define these changes \emph{Identity-Preserving Transformations} (\ipts{})~\cite{DICARLO2007333, dicarlo2012how}, consisting of variations in an object's background, position, pose, occlusion, and surrounding clutter. Following \cite{Lenc2014UnderstandingIR}, we define equivariance as the property by which an image feature follows the transformation of the physical point it represents. Formally, if an \ipt{} $T$ maps an object point from pixel $x$ to $\pi_T(x)$, then $\mathcal{F}(T(I))_{\pi_T(x)}$ should remain consistent with $\mathcal{F}(I)_x$.  We evaluate this property for vision foundation models at two levels: \emph{local equivariance}, which measures the spatial deviation of feature matches from their ground-truth positions, and \emph{global equivariance}, which measures how well the object's pooled feature localizes the object independently of its surrounding environment. In this work, we investigate the robustness of pretrained vision foundation models to object \ipts{} by addressing three core questions: \textit{i) Are state-of-the-art vision foundation models equivariant to object \ipts{}? ii) Can we improve equivariance to object \ipts{} through post-training? iii) Does improving equivariance to \ipts{} translate into stronger performance on downstream object-centric tasks?} \par




Existing robustness benchmarks vary pose and background but work with a global semantic embedding, often at a level of class labels~\cite{objectnet, strikeapose, bordes2023pugphotorealisticsemanticallycontrollable}. 3D-awareness
probes~\cite{probe3d} and fine-tuning~\cite{fit3d, multiviewfeatequivICLR25, splatndistillICLR26, segre2025multi} approaches
address the local level under viewpoint change only. Personalized representations~\cite{sundaram2025personalized}
address the global level, but need one model per object. Regardless of these efforts, there remains no structured way of evaluating a vision foundation model's ability to preserve object identity across comprehensive \ipts{}~\cite{garrido2023selfsupervisedlearningsplitinvariant, bordes2023pugphotorealisticsemanticallycontrollable, kim2025orida}. 

To address the first question, \emph{Are foundation models locally and globally equivariant to \ipts{}?}, we introduce \benchmark{} a benchmark consisting of image pairs in which one object undergoes one or several \ipts{}, rendered with 3D objects in diverse environments~\cite{denninger2019blenderproc}. We evaluate two major families of vision foundation models, DINO~\cite{dinov2,dinov3} and V-JEPA~\cite{vjepa}, on the proposed \benchmark{}, revealing that their features lack robust object equivariance. As shown in \Cref{fig:teaser}, the DINOv2~\cite{dinov2} features exhibit inconsistent correspondences for the same graphics card under different \ipts{}.

To address these challenges, we introduce a lightweight post-training approach that integrates LoRA adapters~\cite{hu2021loralowrankadaptationlarge} into vision foundation models to enforce equivariance under object \ipts{}. We design two complementary objectives targeting local and global equivariance: a local objective that enforces dense point-to-point consistency of the features from the source and transformed images, and a global objective that works on the aggregated object features. While the local objective ensures fine-grained spatial tracking, it can tend to fragment object features in isolation; the global objective counters this by requiring the pooled object representation to localize the transformed object, ensuring that dense features remain globally discriminative while preserving internal structural coherence. For training, we construct a large-scale synthetic dataset of image pairs featuring diverse objects rendered under various \ipts{} annotated with the true 3D correspondences and object segments. 

We present experiments on three state-of-the-art vision foundation models, DINOv2~\cite{dinov2}, DINOv3~\cite{dinov3}, and VJEPA-2.1~\cite{vjepa21}, and observe significant improvements in local and global feature equivariance of objects on our \benchmark{} and the existing object-centric benchmark ORIDa~\cite{kim2025orida}. Finally, to address the third question, we evaluate the learned feature extractors on several object-centric downstream tasks, benchmarked against standard real-world datasets for object correspondence~\cite{dai2017scannetrichlyannotated3dreconstructions,splatndistillICLR26}, object tracking~\cite{doersch2023tapvidbenchmarktrackingpoint,ponttuset20182017davischallengevideo,multiviewfeatequivICLR25}, and personalized representation learning~\cite{sundaram2025personalized}. The fine-tuned version of the model significantly outperforms the baselines~\cite{multiviewfeatequivICLR25,splatndistillICLR26} across tasks, indicating strong generalization of the learned object \ipts{} equivariance to real scenes. \par

\section{Related Work}
\label{sec:related}
\vspace{-1mm}

\begin{figure*}[t]
    \centering
    \includegraphics[width=\textwidth]{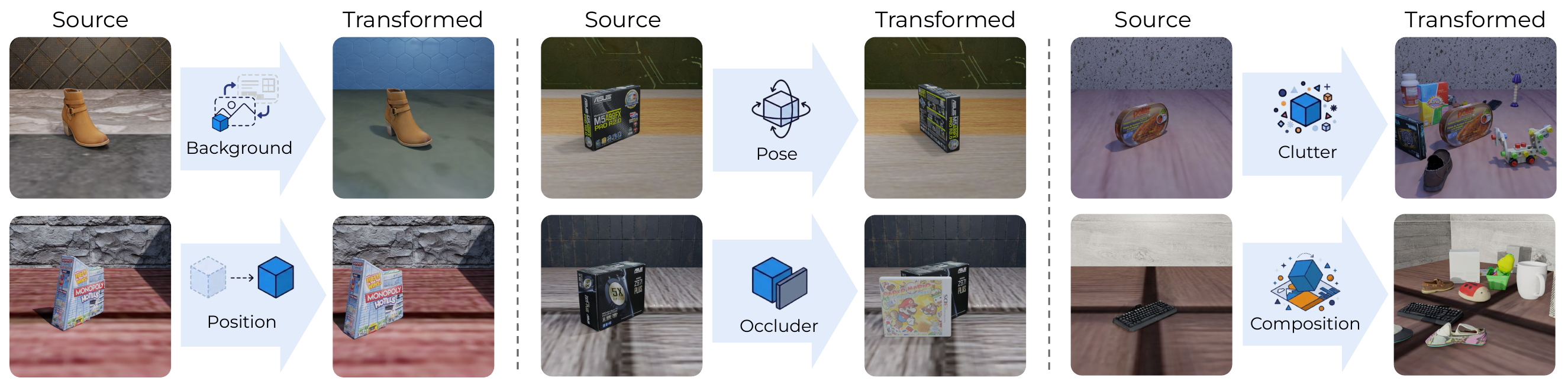}
    \vspace{-6mm}
    \caption{\textbf{\benchmark{}.} Samples from our benchmark dataset, each comprising a source image of an isolated object and a target image undergoing either a single or combined \ipts{}. We consider five atomic transformations: background changes, position or pose shifts, object occlusion, and scene clutter, which together capture most real-world object variations.}
    \vspace{-4mm}
    \label{fig:synth-data}
\end{figure*}

\paragraph{Vision foundation models.}
Modern vision encoders are pretrained at scale, either with language supervision~\cite{Radford2021LearningTV, zhai2023sigmoidlosslanguageimage, tschannen2025siglip2multilingualvisionlanguage, bolya2025perceptionencoderbestvisual} or with self-supervised objectives such as masked image modelling~\cite{he2021maskedautoencodersscalablevision}, self-distillation~\cite{dino,zhou2022ibotimagebertpretraining,dinov2,dinov3} and latent prediction~\cite{ijepa,vjepa,assran2025vjepa2selfsupervisedvideo,vjepa21}, and AM-RADIO~\cite{amradio} distils several of them into one. A growing line of work asks how much 3D structure their features encode. Probe3D~\cite{probe3d} found that they capture depth and normals but lose correspondence across views. Semantic-correspondence studies found that they confuse symmetric object parts~\cite{tang2023emergentcorrespondenceimagediffusion,zhang2023talefeaturesstablediffusion,zhang2024tellingleftrightidentifying}, and humans still
outperform them at multi-view shape inference~\cite{mochi}. Further probes target point maps and camera
poses~\cite{vidfm3d}, novel-view synthesis~\cite{feat2gs}, $\mathrm{SE}(3)$ structure~\cite{seese3} and 3D scene
understanding~\cite{lexicon3d}. These studies move the camera around a static scene and read the features through
learned probes. \benchmark{} instead moves the object, under isolated and combined \ipts{}, and reads both levels of
equivariance directly from the features.

\vspace{-4mm}
\paragraph{Robustness and equivariance.}
How models cope with changes to an object's pose, background or occlusion has long been studied for recognition~\cite{objectnet,strikeapose,xiao2020noisesignalroleimage,zhao2022oodcvbenchmarkrobustnessoutofdistribution,bordes2023pugphotorealisticsemanticallycontrollable,zhang2024imagenetdbenchmarkingneuralnetwork}, but with class labels rather than features. Equivariance itself has been measured in learned representations~\cite{Lenc2014UnderstandingIR}, built into architectures~\cite{cohen2016groupequivariantconvolutionalnetworks} and encouraged in self-supervised learning~\cite{dangovski2022equivariantcontrastivelearning,lee2021improvingtransferabilityrepresentationsaugmentationaware,devillers2023equimodequivariancemoduleimprove}. In this line, 3DIEBench~\cite{garrido2023selfsupervisedlearningsplitinvariant} evaluates global embeddings under object rotation. Closest to our setting, ORIDa~\cite{kim2025orida} photographs real objects moved across scenes, but provides no dense correspondences.

\vspace{-4mm}
\paragraph{Improving foundation features.}
Several methods fine-tune foundation features for multi-view consistency. Some distil features lifted to 3D Gaussians~\cite{fit3d,splatndistillICLR26}, and others enforce agreement at multi-view correspondences~\cite{multiviewfeatequivICLR25}. Further work processes several views jointly~\cite{segre2025multi},
pretrains multi-view models from scratch~\cite{mum,muskie,poincar3}, or improves patch consistency without 3D supervision~\cite{pariza2025nearfarpatchorderingenhances}. All of them target the local level, and the 3D methods only under viewpoint change. At the global level, personalized representations~\cite{sundaram2025personalized} fine-tune one model per object instance, while DreamSim~\cite{fu2023dreamsimlearningnewdimensions}, PerSAM~\cite{zhang2023personalizesegmentmodelshot} and Matcher~\cite{liu2024matchersegmentshotusing} build on frozen features. \method{} covers both levels in one model, with objectives that draw on dense~\cite{pinheiro2020unsupervisedlearningdensevisual,wang2021densecontrastivelearningselfsupervised} and object-level~\cite{hénaff2021efficientvisualpretrainingcontrastive, 
hénaff2021efficientvisualpretrainingcontrastive,lebailly2024criboselfsupervisedlearningcrossimage} contrastive learning. It trains under \ipts{} beyond viewpoint because improving one level does not improve the other (\cref{sec:bencheval}).

\section{\benchmark{}}
\label{sec:bencheval} 
\vspace{-1mm}

\begin{figure*}[h]
    \centering
    \includegraphics[width=\textwidth]{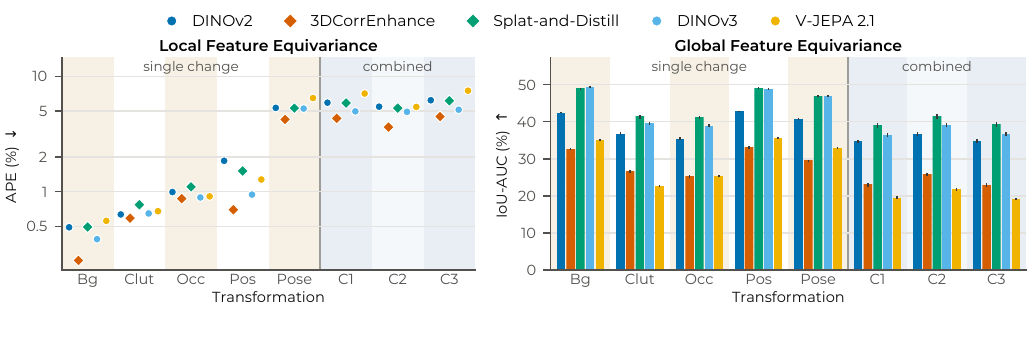}
    \vspace{-12mm}
    \caption{We benchmark vision foundation models on single and combined \ipts{}. \textbf{(Left)} Average Pixel Error (APE) between query points in the source image and their predicted correspondences in the transformed image. As transformation complexity increases, APE rises sharply, indicating a deviation from local feature equivariance. \textbf{(Right)} IoU-AUC (\%) for object localization, computed by thresholding target image patches based on their similarity to the aggregated source object feature and evaluating against the ground-truth target object mask. All methods score below $60\%$, with V-JEPA 2.1 performing the weakest at localizing objects.}
    \label{fig:method-benchmarking}
    \vspace{-4mm}
\end{figure*}


We construct a benchmark to evaluate the equivariance of vision foundation models under \ipts{}. Each benchmark instance comprises a source image with an object on a clean background and a transformed image in which the object undergoes \ipts{}. Considered transformations include background variations, changes in position and pose, occlusion, scene clutter, and their combinations, as illustrated in \Cref{fig:synth-data}.

We generate such image pairs procedurally by placing a 3D asset of the same object in different environments in the Blender 3D rendering engine. More precisely, given an object \textit{o} and its corresponding 3D asset, we place it into environment $e_s$ consisting of floor textures, backgrounds, and render it to obtain source object image $I_s$ = $\mathcal{R}(o;e_s)$. Next, we apply one of the \ipts{} consisting of geometric object transformation $\mathcal{T}$, such as positional change, and a potentially changed environment $e_t$ to yield a transformed object image $I_t$ = $\mathcal{R}(\mathcal{T}(o);e_t)$. We also render the object masks in the source and transformed images as $M_{s}$ and $M_{t}$, respectively.  

\benchmark{} contains $15\text{K}$ such image pairs of $148$ Google Scanned Objects~\cite{gsod} from all object categories, rendered with BlenderProc~\cite{denninger2019blenderproc}. They cover the five single \ipts{} and three of their combinations, and every pair comes with object masks and dense ground-truth correspondences (\Cref{tab:dataset-description}). Complete details about the data generation process and additional samples are provided in \Cref{sec:supp-data}.

 \begin{table}[t]
  \centering
  \small
  \setlength{\tabcolsep}{7pt}
  \renewcommand{\arraystretch}{1.15}
  \begin{tabular}{@{}ll@{}}
    \toprule
    \textbf{Transformation} & \textbf{Modification from $I_s$ to $I_t$} \\
    \midrule
    \multicolumn{2}{@{}l}{\textit{Individual transformations}} \\
    Background (Bg) & New wall, floor, and lighting \\
    Clutter (Clut)  & Addition of 7--10 distractor objects \\
    Occlusion (Occ) & 20--70\% of the object occluded \\
    Position (Pos)  & Object translated across the floor \\
    Pose            & Object rotated by 30--75$^\circ$ \\
    \midrule
    \multicolumn{2}{@{}l}{\textit{Combined transformations}} \\
    C1 & Pos + Pose + Clut \\
    C2 & C1 + Camera viewpoint change \\
    C3 & C1 + Bg \\
    \bottomrule
  \end{tabular}
  \vspace{-2mm}
  \caption{\textbf{Transformations in \benchmark{}.}}
  \label{tab:dataset-description}
  \vspace{-6mm}
\end{table}


\subsection{Evaluation Protocol} 
\label{sec:bencheval:metrics}
\vspace{-1mm}

We evaluate the vision foundation models $\mathcal{F}$ for equivariance to object \ipts{} at two levels of granularity: local feature equivariance and global feature equivariance. An ideal representation should preserve both dense local correspondences and aggregated object-level features while undergoing transformations. We evaluate three state-of-the-art vision foundation models: DINOv2, DINOv3, and V-JEPA-2.1. We also evaluate models from two existing works, 3DCorrEnhance~\cite{multiviewfeatequivICLR25} and Splat-and-Distill~\cite{splatndistillICLR26}, which fine-tune DINOv2 for multi-view equivariance. We include a visual illustration of the two metrics in \Cref{fig:metric-visuals}.

\noindent 

\vspace{-4mm}
\paragraph{Local Feature Equivariance.} 
Following~\cite{multiviewfeatequivICLR25}, we evaluate dense local features using feature correspondences. We start by segmenting the object in $I_s$ and randomly sampling a set of query points $C_s$. Next, we extract features from the vision foundation model $\mathcal{F}(I_s)$ at these points and find their nearest neighbors in the transformed image $I_t$. We compute the Average Pixel Error\% (APE), which measures the average pixel distance between ground-truth and predicted correspondences. We also report the Percentage of Correct Dense Points \% (PCDP) by thresholding APE at different distances relative to the shorter image size (5\%, 10\%, 20\%).

The results for local and global feature equivariance are shown in \Cref{fig:method-benchmarking}. For local features, all methods exhibit low APE under background changes. However, APE increases significantly under large transformations such as pose changes or object occlusion. Furthermore, combined \ipts{} lead to high APE values, indicating that compounding transformations degrade dense equivariance. Interestingly, V-JEPA-2.1 performs the worst compared to the DINO-based baselines. 

\vspace{-4mm}
\paragraph{Global Feature Equivariance.}
We measure global feature robustness by obtaining an aggregated object feature in the source image and using it to localize the object in the transformed image. Specifically, we aggregate object features in $I_s$ by averaging feature embeddings $\mathcal{F}(I_s)$ within the object mask $M_s$. We then compute the cosine similarity between this aggregated feature and each patch embedding of the transformed image $\mathcal{F}(I_t)$ to generate an object similarity map. This similarity map is thresholded and compared against the ground-truth mask $M_t$ in the transformed image. An ideal representation should accurately localize the object using this single pooled feature. 

For global equivariance, we report the fraction of IoU-AUC (\%) for object localization in \Cref{fig:method-benchmarking}b). All methods score relatively low, ranging from 20\% to 55\% IoU-AUC, with DINOv3 emerging as the most robust baseline for object \ipts{}. The fine-tuned Splat-and-Distill DINOv2 model improves object localization compared to standard DINOv2 by enforcing multi-view feature aggregation at each 3D point during training, resulting in smoother object features. Both V-JEPA~2.1 and 3DCorrEnhance yield the lowest object localization scores. Despite being trained on a latent space prediction objective, V-JEPA~2.1 doesn't explicitly enforce object equivariance to \ipts{}. Its representations can thus be inconsistent in object correspondences under such transformation. While 3DCorrEnhance uses a smoothAP loss that pushes features apart within a single object image.

\begin{figure*}[t]
    \centering
    \includegraphics[width=\textwidth]{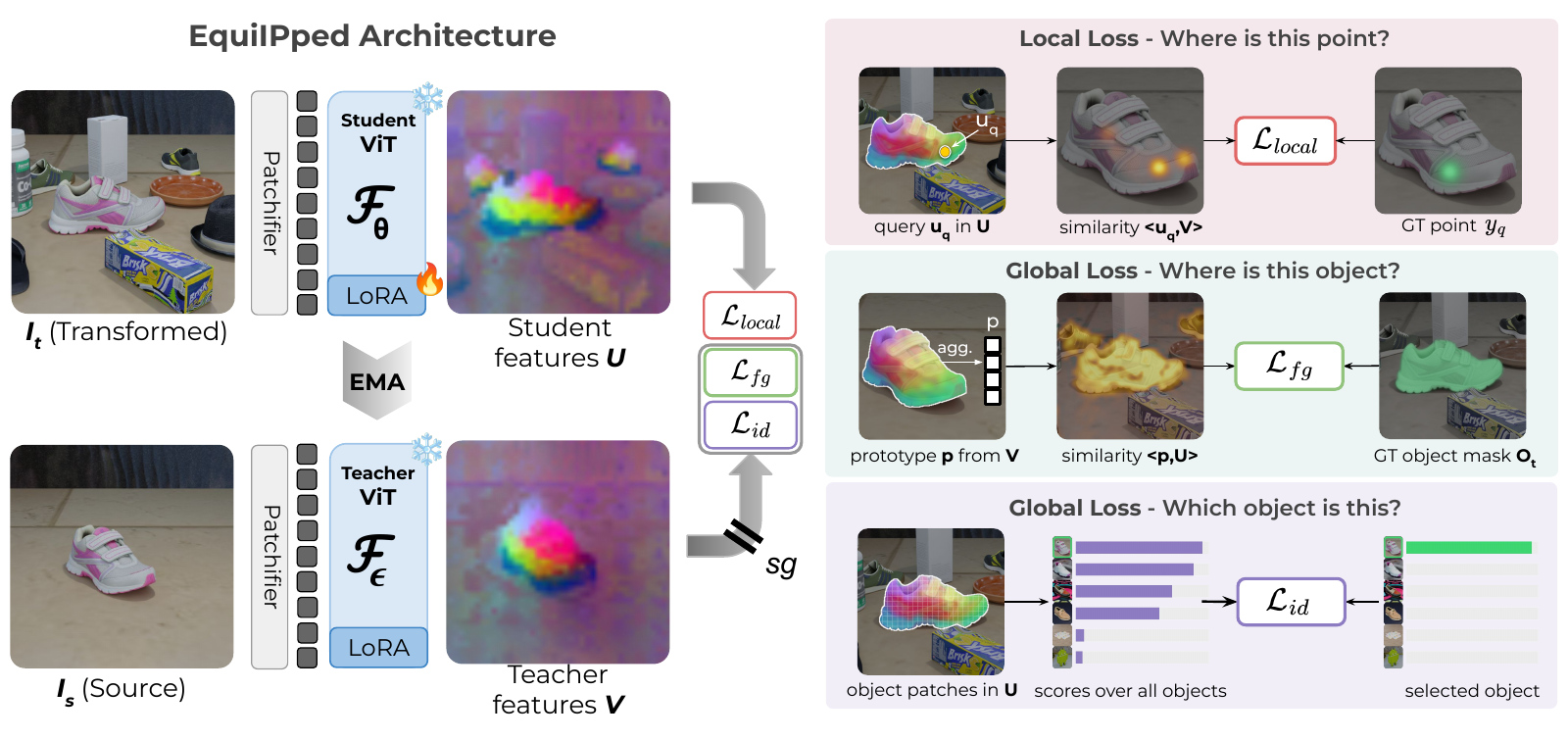}
    \vspace{-9mm}
    \caption{\textbf{(Left) Method Overview.} The source image $I_s$ shows an isolated object, $I_t$ is the transformed image with the object undergoing \ipts{}. The student and teacher models encode $I_t$ and $I_s$ into features $U$ and $V$, respectively. The student's LoRA parameters are trained via gradient updates, while the teacher's weights are updated as an exponential moving average (EMA) of the student's weights. \textbf{(Right) Training Objectives.} We define two sets of objectives to enforce global and local equivariance. 
    For the \emph{local} loss, a point $q$ is sampled from $I_t$ with feature $\mathbf{u}_q$ and compared against all source patches in $\mathbf{V}$ to compute a similarity map $\langle \mathbf{u}_q, \mathbf{V} \rangle$, which is supervised to peak (warm) at the corresponding 3D point in $I_s$. The \emph{global} loss combines two objectives: (i) aligning the aggregated source object feature $\mathbf{p}$ with the entire object in $I_t$ by matching the similarity map $\langle \mathbf{p}, \mathbf{U} \rangle$ to the ground-truth object mask, and (ii) ensuring that the object's patches score highest for their true object identity across all training instances.}
    \label{fig:method}
    \vspace{-4mm}
\end{figure*}

\section{Method}
\label{sec:method}
\vspace{-1mm}
The benchmark evaluation in \Cref{sec:bencheval} exposes two primary limitations of current vision foundation models under object \ipts{}: a lack of both local and global feature equivariance. To bridge this gap, we introduce a lightweight post-training approach that adapts existing foundation models via tailored objectives. Formally, given a pretrained dense vision foundation model $\mathcal{F}_0$ that maps an image $I$ to a grid of patch features $\mathcal{F}_0(I) \in \mathbb{R}^{h \times w \times D}$, our goal is to obtain an adapted model $\mathcal{F}$ that maintains robust equivariance to \ipts{}. To achieve this, we train \method{} using two complementary objectives that enforce local and global feature consistency, as detailed in \Cref{sec:method:objectives}.
For training, we generate a synthetic training dataset using the pipeline described in Section~\ref{sec:bencheval}. Specifically, for each training sample, we obtain source ($I_s$) and transformed ($I_t$) images, along with their corresponding object masks ($M_s$) and ($M_t$). 

\subsection{\method{}}
\label{sec:method:overview}
We present the overall training diagram of \method{} in \Cref{fig:method} (left). Our goal is to enforce equivariance between the features extracted from the source object image $I_s$ and those from its transformed version $I_t$. We follow a student-teacher framework, where $I_s$ is encoded through the \emph{teacher} model $\mathcal{F}_\xi$ and $I_t$ is encoded through the \emph{student} model $\mathcal{F}_\theta$ i.e. $\mathbf{V} = \mathcal{F}_\xi(I_s)$ and $\mathbf{U} = \mathcal{F}_\theta(I_t)$
with corresponding patch features $\mathbf{v}_j$ and $\mathbf{u}_j$. 
Both models are initialized with the pretrained foundation model $\mathcal{F}_0$, and an adapter is trained during optimization. Further, during training,  only the student is optimized, and the teacher is an exponential moving average (EMA) of the student, $\xi \leftarrow \mu\,\xi + (1-\mu)\,\theta$. The insight is that the targets improve as training proceeds, yet change slowly enough to remain a stable reference for meaningful optimization. Both feature maps are read after the backbone's final LayerNorm and $\ell_2$-normalised, exactly as the pretrained models are used downstream, so inner products $\langle\cdot,\cdot\rangle$ are cosine similarities, and our features are a drop-in replacement. After training, the teacher model is the final deployed model. 

\vspace{1mm}
\noindent 
\textbf{Architecture.} As our goal is to change how the features act under transformations, we retain the pretrained weights and two lightweight learnable modules to carry the update: \textbf{a)} LoRA~\cite{hu2021loralowrankadaptationlarge} adapters on the key, query, value, and output projection layers of every attention block \textbf{b)} a residual $3\times3$ convolution on the output tokens $\mathbf{H}$ as  $\mathbf{\tilde{H}} = \mathbf{H} + \mathrm{Conv}_{3\times3}(\mathbf{H})$, which lets neighboring patches exchange information. Both start as identity operations: LoRA with a zero update and the convolution zero-initialized, so training begins from pretrained $\mathcal{F}_0$. We include a detailed ablation study of architectural choices in \Cref{sec:supp-abl-arch}.


\subsection{Objectives}
\label{sec:method:objectives}
\vspace{-1mm}
To make the features equivariant to both the local and global features under \ipts{}, we formulate two objectives to enforce local and global feature equivariance. A detailed ablation the objective choices is presented in \Cref{sec:supp-abl-loss}.



\paragraph{Local Object Feature Loss.}
The goal of local feature equivariance is to ensure that dense object features transform consistently with the ground-truth object IP transformation $\mathcal{T}$ applied to form the transformed image $I_t$. Specifically, we enforce that the feature at a sampled point $q$ in the source image $I_s$ matches the feature at its corresponding transformed location $y_q = \mathcal{T}(q)$ in $I_t$. Since the student processes the transformed image $I_t$ while the teacher processes the source image $I_s$, we query the student feature $u_q$ at location $q$ and compare it against all source patch features $V$ extracted by the teacher. This yields a spatial similarity map $\langle u_q, V \rangle$ over $I_s$, as illustrated in \Cref{fig:method}~(Right). Ideally, this similarity map should peak sharply around the ground-truth transformed location $y_q$. We formulate the local equivariance objective as the cross-entropy loss between the softmax-normalized similarity map and a softened target distribution centered at $y_q$. Rather than using a hard one-hot target, we construct this soft distribution using a Gaussian kernel over the 2D Euclidean distance between the 2D point at $y_q$ and each source patch center, setting the standard deviation to half a patch width and restricting support to patches of the same semantic type (object or background).

\vspace{-4mm}
\begin{equation}
\small
\begin{split}
  \mathcal{L}_\text{local} = -\frac{1}{|Q|} \sum_{q \in Q} \sum_{j} y_{qj}\, \log \frac{\exp\!\big(\langle \mathbf{u}_q, \mathbf{v}_j \rangle / \tau_p\big)}
              {\sum_{j'} \exp\!\big(\langle \mathbf{u}_q, \mathbf{v}_{j'} \rangle / \tau_p\big)}
\end{split}
\label{eq:dense}
\end{equation}
\vspace{-4mm} 

\noindent 

The soft target keeps neighboring points close in feature space, so the features vary smoothly spatially.

\paragraph{Global Object Feature Loss.}
While the local feature loss enforces consistency between corresponding points, it can push distinct points within the same object apart, fragmenting a single object's representation into disjoint regions. This fragmentation can degrade performance on region-level tasks such as semantic segmentation and object localization. To address this, we introduce a global objective that enforces representation consistency among all patches belonging to the same object.

We formulate this objective as a cross-image object localization problem. Specifically, we extract an aggregated object descriptor $\mathbf{p}$ as the $\ell_2$-normalized average of patch features within the source object region $\mathcal{O}_s$ (i.e., patches covered by the source mask $M_s$) from the feature map $V$. This global descriptor $\mathbf{p}$ captures the overall object semantics and is used to query the object in the transformed feature map $U$. Computing the inner product yields a spatial similarity map $\langle \mathbf{p}, U \rangle$ over the transformed image, as shown in \Cref{fig:method}~(Right). Ideally, this similarity map should exhibit high responses within the target object region $\mathcal{O}_t$ and low responses across the background. We formalize this foreground localization loss as:

\vspace{-2mm}
\begin{equation}
\small
  \mathcal{L}_\text{fg} = -\log
  \frac{\sum_{j \in \mathcal{O}_t} \exp\!\big(\langle \mathbf{u}_j, \mathbf{p} \rangle / \tau_o\big)}
       {\sum_{j} \exp\!\big(\langle \mathbf{u}_j, \mathbf{p} \rangle / \tau_o\big)},
\label{eq:fg}
\end{equation}

\noindent 
where $\mathbf{u}_j$ denotes the $j$-th patch feature in $U$ and $\tau_o$ is a temperature hyperparameter.



\paragraph{Discriminating between similar objects.}
While $\mathcal{L}_\text{fg}$ enforces intra-object feature consistency across transformed views, it does not prevent distinct objects from collapsing onto similar aggregated representations. Consequently, two similar-looking objects may map to nearly indistinguishable global features. To address this, we introduce a simple regularizer that maintains a learnable dictionary of unit-norm object prototypes $\{\hat{\mathbf{w}}_k\}_{k \in \mathcal{C}}$ across the set of all training objects $\mathcal{C}$, initialized from the pretrained model's mean object features. Every foreground patch in $I_t$ is classified across all training objects and encouraged to align with its corresponding ground-truth object prototype:

\vspace{-2mm}
\begin{equation}
\small
  \mathcal{L}_\text{id} = -\frac{1}{|\mathcal{O}_t|} \sum_{j \in \mathcal{O}_t}
  \log \frac{\exp\!\big(\langle \mathbf{u}_j, \hat{\mathbf{w}}_o \rangle / \tau_o\big)}
            {\sum_{k \in \mathcal{C}} \exp\!\big(\langle \mathbf{u}_j, \hat{\mathbf{w}}_k \rangle / \tau_o\big)},
  \label{eq:id}
\end{equation}
\vspace{-2mm}

\noindent 
where $o \in \mathcal{C}$ denotes the ground-truth object identity of the training pair. Because this classification spans the entire training set $\mathcal{C}$ rather than a single mini-batch, each patch is explicitly pushed away from its most confusable look-alikes, acquiring a fine-grained identity that persists under \ipts{}. These learnable prototypes are used strictly during training and discarded at inference time. Combining both yields global objective, $\mathcal{L}_\text{global} = \mathcal{L}_\text{fg} + \mathcal{L}_\text{id}$.

\paragraph{Staying close to the pretrained model.}
Both objectives are discriminative, and unchecked they would overwrite the semantic structure that makes foundation features valuable in the first place. A similarity regulariser $\mathcal{L}_\text{sim}$ prevents this: it asks the student's patch-similarity matrix on $I_t$ to match that of the frozen $\mathcal{F}_0$, constraining relations between patches rather than the features themselves, so the features remain free to sharpen where the objectives require it. The overall objective is: $\mathcal{L} = \mathcal{L}_\text{local} + \lambda_g\,\mathcal{L}_\text{global} + \lambda_s\,\mathcal{L}_\text{sim}$, where $\lambda_g$ and $\lambda_{s}$ are hyperparameters. This regularizer preserves the model's performance on standard probes such as Depth/Normal Estimation and Semantic Segmentation while making the feature extractor robust to \ipts{}. Detailed results are shown in \Cref{sec:supp-probes}.

\section{Experiments}
\label{sec:experiments}

We evaluate the representations learned by \method{} in two stages: first, evaluating equivariance on the test set (unseen objects) of \benchmark{} and on ORIDa~\cite{kim2025orida}, a real-world object-centric benchmark; and second, on three real-world downstream applications: correspondence, tracking, and segmentation and detection.

\newsavebox{\tabA}\newsavebox{\tabB}\newsavebox{\tabC}

\begin{table*}[t]
\centering
\footnotesize
\setlength{\tabcolsep}{3pt}
\renewcommand{\arraystretch}{1.12}

\sbox{\tabA}{%
\begin{tabular}[t]{l rG rG rG rG}
\toprule
 & \multicolumn{4}{c}{Detection} & \multicolumn{4}{c}{Segmentation} \\
\cmidrule(lr){2-5} \cmidrule(lr){6-9}
Method & \multicolumn{2}{c}{mAP$\uparrow$} & \multicolumn{2}{c}{F1$\uparrow$}
       & \multicolumn{2}{c}{mAP$\uparrow$} & \multicolumn{2}{c}{F1$\uparrow$} \\
\midrule
\grp{9}{DINOv2} \\
Pretrained     & 10.76 & & 10.80 & & \underline{12.63} & & \underline{14.25} & \\
3DCE           & 0.77  & & 0.61  & & 4.79  & & 4.60  & \\
S\&D$$ & \underline{11.46} & & \underline{12.20} & & 10.46 & & 11.64 & \\
\rowcolor{oursrow}
\textbf{Ours}  & \textbf{14.87} & \gain{4.1} & \textbf{14.20} & \gain{3.4} & \textbf{17.37} & \gain{4.7} & \textbf{18.91} & \gain{4.7} \\
\midrule
\grp{9}{DINOv3} \\
Pretrained     & 10.97 & & 11.59 & & 11.66 & & 12.67 & \\
\rowcolor{oursrow}
\textbf{Ours}  & \textbf{12.22} & \gain{1.3} & \textbf{11.77} & \gain{0.2} & \textbf{14.99} & \gain{3.3} & \textbf{16.47} & \gain{3.8} \\
\midrule
\grp{9}{VJEPA 2.1} \\
Pretrained     & 1.09 & & 0.73 & & 3.33 & & 3.06 & \\
\rowcolor{oursrow}
\textbf{Ours}  & \textbf{8.37} & \gain{7.3} & \textbf{5.78} & \gain{5.1} & \textbf{11.23} & \gain{7.9} & \textbf{9.66} & \gain{6.6} \\
\bottomrule
\end{tabular}}

\sbox{\tabB}{%
\begin{tabular}[t]{l rG rG}
\toprule
 & \multicolumn{4}{c}{Recall (\%)} \\
\cmidrule(lr){2-5}
Method & \multicolumn{2}{c}{@5px$\uparrow$} & \multicolumn{2}{c}{@10px$\uparrow$} \\
\midrule
\grp{5}{DINOv2} \\
Pretrained     & 17.82 & & 27.03 & \\
3DCE           & 33.10 & & 41.55 & \\
S\&D$$ & \underline{33.59} & & \underline{46.24} & \\
\rowcolor{oursrow}
\textbf{Ours}  & \textbf{49.80} & \gain{32.0} & \textbf{57.45} & \gain{30.4} \\
\midrule
\grp{5}{DINOv3} \\
Pretrained     & 36.43 & & 48.40 & \\
\rowcolor{oursrow}
\textbf{Ours}  & \textbf{53.24} & \gain{16.8} & \textbf{61.61} & \gain{13.2} \\
\midrule
\grp{5}{VJEPA 2.1} \\
Pretrained     & 30.85 & & 41.48 & \\
\rowcolor{oursrow}
\textbf{Ours}  & \textbf{58.27} & \gain{27.4} & \textbf{65.15} & \gain{23.7} \\
\bottomrule
\end{tabular}}

\sbox{\tabC}{%
\begin{tabular}[t]{l rG rG rG}
\toprule
 & \multicolumn{6}{c}{Video Point Tracking} \\
\cmidrule(lr){2-7}
Method & \multicolumn{2}{c}{AJ$\uparrow$} & \multicolumn{2}{c}{OA$\uparrow$}
       & \multicolumn{2}{c}{$<\!\delta^{x}_{\text{avg}}\!\uparrow$} \\
\midrule
\grp{7}{DINOv2} \\
Pretrained     & 42.53 & & \underline{84.37} & & 59.03 & \\
3DCE           & \underline{47.10} & & 84.25 & & \underline{64.11} & \\
S\&D           & 39.94 & & 79.71 & & 58.30 & \\
\rowcolor{oursrow}
\textbf{Ours}  & \textbf{48.90} & \gain{6.4} & \textbf{84.57} & \gain{0.2} & \textbf{66.17} & \gain{7.1} \\
\midrule
\grp{7}{DINOv3} \\
Pretrained     & 40.08 & & 79.91 & & 58.47 & \\
\rowcolor{oursrow}
\textbf{Ours}  & \textbf{46.76} & \gain{6.7} & \textbf{83.18} & \gain{3.3} & \textbf{64.62} & \gain{6.2} \\
\midrule
\grp{7}{VJEPA 2.1} \\
Pretrained     & 38.49 & & 77.53 & & 57.85 & \\
\rowcolor{oursrow}
\textbf{Ours}  & \textbf{47.89} & \gain{9.4} & \textbf{84.61} & \gain{7.1} & \textbf{64.89} & \gain{7.0} \\
\bottomrule
\end{tabular}}

\begin{subtable}[t]{\wd\tabA}
\usebox{\tabA}
\caption{\textbf{Detection and segmentation on PODS.} COCO mAP and F1 on the 70-object set (1,200 test images).}
\label{tab:det-seg-main}
\end{subtable}%
\hfill%
\begin{subtable}[t]{\wd\tabB}
\usebox{\tabB}
\caption{\textbf{Correspondence on ScanNet.} Recall on the 1,500-pair subset of S\&D.}
\label{tab:correspondence-results}
\end{subtable}%
\hfill%
\begin{subtable}[t]{\wd\tabC}
\usebox{\tabC}
\caption{\textbf{Point tracking on TAP-Vid DAVIS.} AJ, OA, and $<\!\delta^{x}_{\text{avg}}$ on the 30-video set.}
\label{tab:tracking-results-main}
\end{subtable}

\vspace{-1mm}
\caption{\textbf{Downstream results across backbones.} 3DCorrEnhance (3DCE) and Splat and Distill (S\&D)
are based on DINOv2}
\vspace{-2mm}
\label{tab:combined-results}
\end{table*}

\subsection{Training Data}
\label{sec:experiments:data}
\vspace{-1mm}
We train on $84{,}924$ image pairs ($768\times768$) of 834 Google Scanned Objects~\cite{gsod}, rendered with BlenderProc~\cite{denninger2019blenderproc} in randomly drawn rooms. The pairs cover the five single \ipts{} (about $11{,}900$ pairs each) and the three combinations C1--C3 (about $8{,}500$ each). Every pair comes with object masks and dense ground-truth correspondences.

\subsection{Implementation Details}
\label{sec:experiments:implementation}
\vspace{-1mm}
We apply one design, with the same hyperparameters, to DINOv2 ViT-B/14~\cite{dinov2}, DINOv3 ViT-B/16~\cite{dinov3} and V-JEPA~2.1 ViT-B/16~\cite{vjepa21}. A rank-96 LoRA~\cite{hu2021loralowrankadaptationlarge} adapts the attention projections of all $12$ blocks, and the residual $3\times3$ convolution gives every output feature a $42\times42$\,px ($48\times48$\,px for patch $16$) local context. Input training images are independently cropped and resized to $756\times756$ (for models with a patch size of $14$) or $768\times768$ (for models with a patch size of $16$). We use $\tau_p = 0.05$, $\tau_o = 0.2$, $\lambda_g = 0.5$ and $\lambda_s = 30$, and train for $3{,}075$ steps of $64$ pairs with AdamW (learning rate $10^{-4}$ for LoRA and $10^{-3}$ for the convolution and the learnable prototypes, with cosine decay). The EMA momentum rises from $0.996$ to $0.9995$. A single training run takes about $75$ minutes on four A100 GPUs. We run all evaluations on the final EMA teacher. Additional details are provided in \Cref{sec:supp-method}. 

\subsection{Feature Equivariance}
\label{sec:experiments:equiv}
\begin{figure}[t]
    \centering
\includegraphics[width=\linewidth]{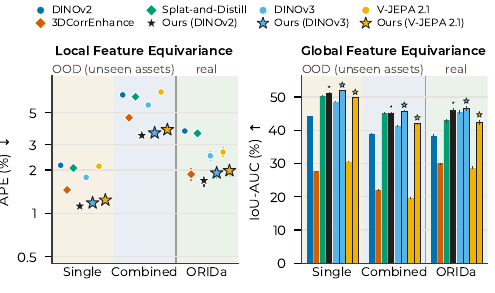}
    \vspace{-8mm}
    \caption{\method{} improves local and global equivariance on unseen objects and real images. Panels show our model's performance on a test split from \benchmark{} under single and combined \ipts{}, alongside real-world ORIDa pairs. Error bars indicate 95\% bootstrap confidence intervals over pairs.}
    
    \vspace{-6mm}
    \label{fig:improved-feat-equiv}
\end{figure}

\vspace{-1mm}
We measure the local and global equivariance of \method{} to \ipts{} with the metrics of \Cref{sec:bencheval}: APE for local equivariance and IoU-AUC for global equivariance (\Cref{fig:improved-feat-equiv}) on unseen renders with novel objects and backgrounds from \benchmark{} and a real image dataset ORIDa~\cite{kim2025orida}. Additionally, we present detailed ablations of the loss function in \Cref{sec:supp-abl-loss}, the architecture choices in \Cref{sec:supp-abl-arch}, and the training data and resolution in \Cref{sec:supp-abl-data,sec:supp-abl-res}.

\vspace{-3mm}
\paragraph{Evaluation on unseen \benchmark{}.} We render another version of \benchmark{} composed of novel objects and floor/wall textures not seen in the training dataset as described in \Cref{sec:experiments:data}. We sample 295 assets from Objaverse-XL~\cite{deitke2023objaversexluniverse10m3d} and use the Describable Textures Dataset~\cite{cimpoi2013describingtextureswild} for wall and floor textures (2920 PBR materials each). We follow the same data-generation pipeline discussed in ~\Cref{sec:method} to render image pairs with \ipts{}. The results are shown in \Cref{fig:improved-feat-equiv}. Under single transformations, 3DCorrEnhance reduces APE but sacrifices identity, whereas Splat-and-Distill preserves identity while leaving point equivariance unchanged. \method{} advances both: cutting point error by $48\%$ and boosting localization by $16\%$, under single and combined transformations alike, giving the lowest point error of all methods while matching Splat-and-Distill on localization. The gains are consistent for DINOv3 and V-JEPA~2.1 (point error $-34\%$ and $-42\%$, localization $+7\%$ and $+63\%$ under single transformations).

\vspace{-4mm}
\paragraph{Evaluation on Real Images.}
In addition to our synthetic \benchmark{}, we evaluate the equivariance of our method in a real-world setting. The ORIDa~\cite{kim2025orida} dataset is a suitable choice, as it photographs objects in diverse real scenes under a fixed camera. We form two sets of pairs: (a) \emph{object-moved}, where the object is repositioned in the same scene, and (b) \emph{cross-scene}, where the same object appears in different scenes. Since ORIDa provides masks but no correspondences, we use RoMa-Omega~\cite{romaomega} to obtain pseudo-ground truth inside the object masks, keeping only confident matches. As seen on the right side of the plots in \Cref{fig:improved-feat-equiv}, 3DCorrEnhance and Splat-and-Distill behave as they did on the synthetic dataset, each trading point error for object localization or vice versa. \method{} improves DINOv2 on both axes, with $55\%$ lower point error and $20\%$ better localization. It is also the most accurate method at the point level for local equivariance. 

\subsection{Downstream Tasks}
\label{sec:experiments:downstream}
\vspace{-1mm}
We evaluate the impact of the representations learned by \method{} on three downstream tasks that evaluate the features implicitly at both the local and global levels. Point tracking in videos and keypoint correspondence need fine local features that follow a physical point, while personalized object detection and segmentation need consistent global features that can distinguish between look-alike objects. For each task, we briefly outline the evaluation protocol and then discuss the results. 

\paragraph{Personalized Detection and Segmentation.}
Equivariance at the global level requires a model to accurately locate a \emph{specific} object in a scene with multiple distractors, including look-alikes. PODS~\cite{sundaram2025personalized} contains everyday objects in five categories, each with 20 look-alike instances, captured under pose changes and in cluttered scenes. Following \cite{sundaram2025personalized}, we construct an object feature by aggregating patch features in a single reference image and compare it with every patch of a test image; the resulting similarity map is thresholded into a mask and a bounding box. We report COCO mAP~\cite{lin2015microsoftcococommonobjects} and F1 for segmentation and detection on PODS. As observed in \Cref{sec:bencheval}, where 3DCorrEnhance collapsed in the object-level test, it nearly loses its ability to detect objects. \method{} improves DINOv2 by 38\% in both detection and segmentation mAP, and more than triples the scores of V-JEPA~2.1.

\begin{figure}[t]
    \centering
    \includegraphics[width=\linewidth]{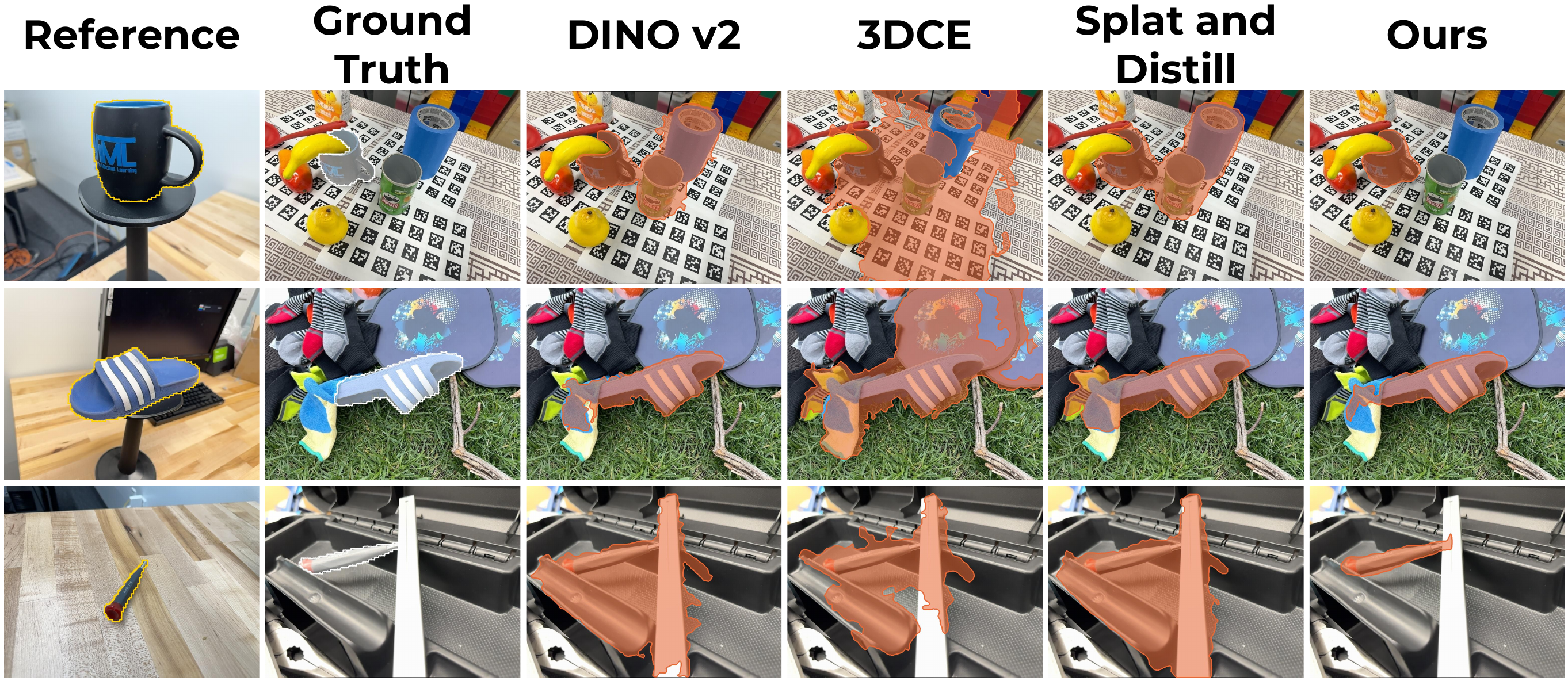}
    \vspace{-6mm}
    \caption{\textbf{Personalized segmentation on PODS.} Given a single reference image, \method{} better segments the target object in the presence of visually similar distractors and clutter.}
    \vspace{-4mm}
    \label{fig:segmentation-qual-results}
\end{figure}

\paragraph{Multi-view Correspondence.}
Following Probe3D's protocol (also used by Splat-and-Distill), we use ScanNet-1500~\cite{dai2017scannetrichlyannotated3dreconstructions,sarlin2020supergluelearningfeaturematching}, 1{,}500 wide-baseline image pairs from 100 indoor scenes. Points are matched between the two views using nearest-neighbor in feature space and checked against the ground-truth geometry. We report the fraction of matches within 5 and 10 pixels of the truth. \method{} more than doubles DINOv2's recall and improves on the strongest baseline, Splat-and-Distill, by 24\%. Importantly, only one of our eight training transformations (C2) moves the camera. We also report the correspondence recall broken down by the rotation angle between the two views in \Cref{tab:correspondence-results}. 

\begin{figure}[t]
    \centering
    \includegraphics[width=0.90\linewidth]{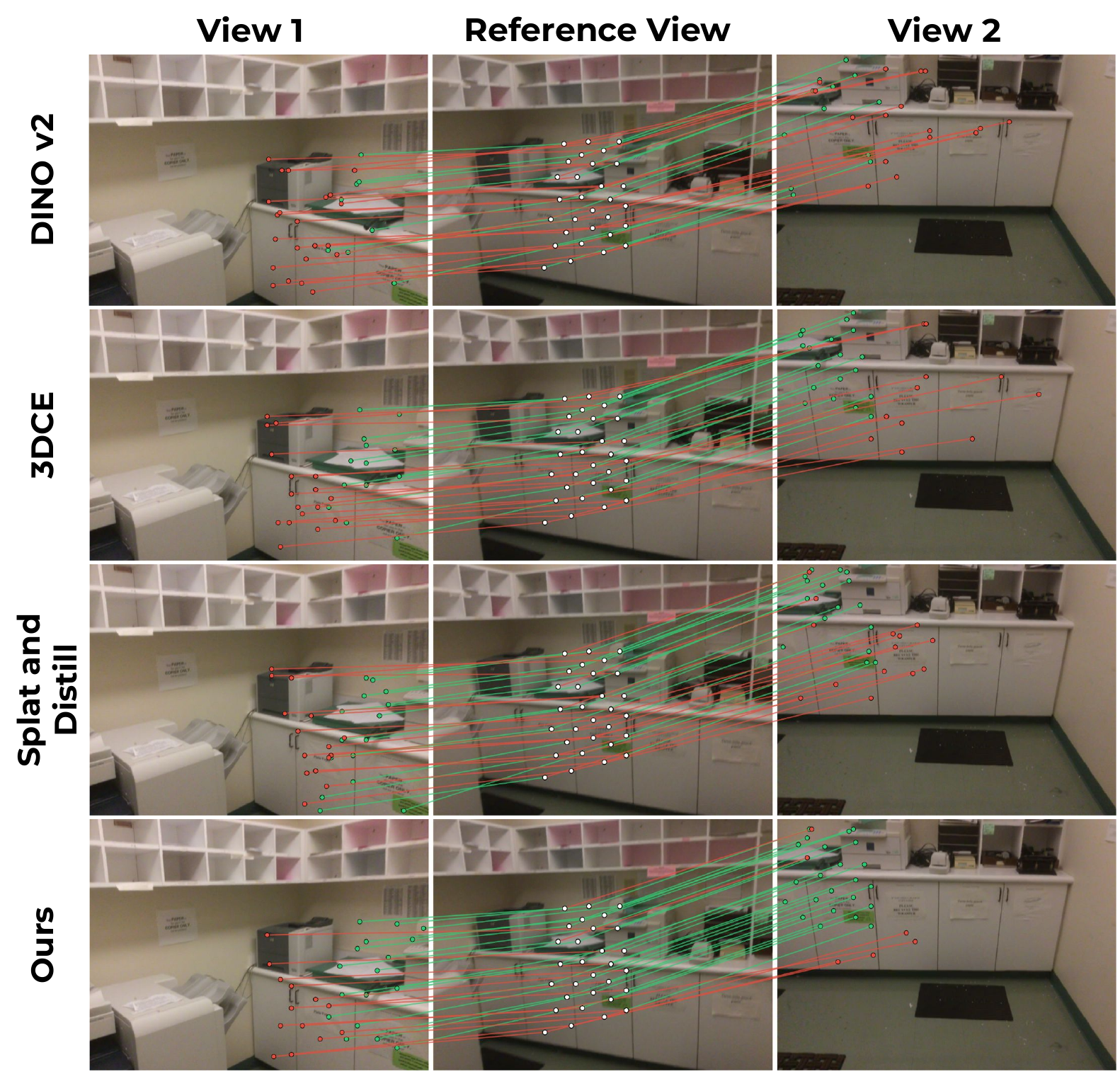}
    \caption{\textbf{Correspondence on ScanNet-$1500$.} Nearest-neighbor feature matches across two views of the same scene. \method{} preserves more correct correspondences under viewpoint changes.}
    \vspace{-4mm} 
    \label{fig:correspondence-qual-results}
\end{figure}

\paragraph{Point Tracking.} Can we follow a point on an object over time, under real motion, deformation, and occlusion? Following 3DCorrEnhance's protocol, we use TAP-Vid DAVIS~\cite{doersch2023tapvidbenchmarktrackingpoint,ponttuset20182017davischallengevideo}, 30 real videos with human-annotated point tracks. Specifically, each query point in the reference frame is located in each of the other frames solely on the basis of feature similarity, and is marked occluded when the match is weak or inconsistent. We report position accuracy $\delta_\text{avg}$, average Jaccard (AJ) and occlusion accuracy (OA). Interestingly, Splat-and-Distill falls below DINOv2 here, while \method{} improves position accuracy by 10--12\% and AJ by 15--24\% on all three backbones. Furthermore, it outperforms 3DCorrEnhance under its own protocol, without sacrificing OA. The complete tracking table and qualitative results are in \Cref{tab:tracking-results} and \Cref{sec:supp-qual-downstream}.

\section{Conclusion}
\label{sec:conclusion}

In this work, we introduce \benchmark{} to systematically evaluate the equivariance of vision foundation models to object-level \ipts{}, revealing that state-of-the-art models degrade sharply under combined transformations. To address this, we propose a lightweight post-training adapter guided by complementary local and global equivariance objectives. Across multiple backbones, our approach substantially improves equivariance on \benchmark{} and yields strong gains on real-world downstream tasks, including object correspondence, tracking, and personalized representation learning. Our synthetic training data primarily models rigid object transformations; extending post-training to handle severe non-rigid deformations (e.g., articulated human poses or soft-body dynamics) remains an avenue for future work. In future work, we plan to extend equivariant adaptation to spatio-temporal video representations and explore incorporating \ipts{} equivariance directly into foundation model pretraining. Overall, our findings highlight a critical blind spot in current vision foundation models and offer a simple, effective path toward truly object-centric representations.

\section*{AI Usage Statement}
Claude Opus 5.5 and ChatGPT were used as writing assistants during the preparation of this paper, primarily for drafting and editing text, improving grammatical correctness and sentence structure, and refining phrasing to align with academic writing conventions. LLMs were also used to assist with code and figure preparation. All research ideas, methodological designs, experimental analyses, results, and mathematical formulations were conceived and developed by the authors. No generative AI tools were used for research ideation or data analysis.



\appendix
\setcounter{page}{1}
\maketitlesupplementary


\tableofcontents

\section{Ablations}
\label{sec:supp-ablations}
Every row in this section changes one choice of our DINOv2~\cite{dinov2} recipe and keeps everything else fixed: the training data, the schedule (3,075 steps of 64 pairs) and the evaluation (correspondence on ScanNet~\cite{dai2017scannetrichlyannotated3dreconstructions}, tracking on TAP-Vid DAVIS~\cite{ponttuset20182017davischallengevideo, doersch2023tapvidbenchmarktrackingpoint}, personalized segmentation and detection on PODS~\cite{sundaram2025personalized}, and equivariance on the full held-out \benchmark{} set).

\subsection{Losses}
\label{sec:supp-abl-loss}
\Cref{tab:abl-loss} adds the loss terms one at a time. The local term alone yields the best correspondence (R@10: 68.1) and tracking, but its object maps collapse: PODS~\cite{sundaram2025personalized} segmentation drops to 0.4 mAP and IoU-AUC to 12.0, far below the pretrained backbone (12.6 and 38.4). Each global term recovers part of the object level, and only the two together restore the full object level (IoU-AUC: 53.4). The similarity regulariser $\mathcal{L}_\text{sim}$ trades correspondence (R@10 63.6 $\to$ 57.5) for better tracking and personalized detection (det mAP 12.3 $\to$ 14.9). Without the local term, object-level detection peaks (PODS det: 16.6), while correspondence falls below that of the pretrained backbone (R@10: 18.6 vs 27.0). The local and global terms are complementary, and our full model chooses a balanced operating point between the two regimes.

\providecommand{\drop}[1]{\textcolor{red!70!black}{\scriptsize$-$#1}}  

\begin{table*}[t]
\centering
\footnotesize
\setlength{\tabcolsep}{4pt}
\renewcommand{\arraystretch}{1.12}
\begin{tabular}{cccc rG rG rG rG rG rG rG rG}
\toprule
\multicolumn{4}{c}{Loss terms} & \multicolumn{4}{c}{Correspondence} & \multicolumn{4}{c}{Tracking} & \multicolumn{4}{c}{Personalized Seg.\ \& Det.} & \multicolumn{4}{c}{Equivariance} \\
\cmidrule(lr){1-4} \cmidrule(lr){5-8} \cmidrule(lr){9-12} \cmidrule(lr){13-16} \cmidrule(lr){17-20}
$\mathcal{L}_\text{local}$ & $\mathcal{L}_\text{fg}$ & $\mathcal{L}_\text{id}$ & $\mathcal{L}_\text{sim}$
 & \multicolumn{2}{c}{R@5 $\uparrow$} & \multicolumn{2}{c}{R@10 $\uparrow$} & \multicolumn{2}{c}{$\delta_\text{avg}$ $\uparrow$} & \multicolumn{2}{c}{AJ $\uparrow$} & \multicolumn{2}{c}{Seg mAP $\uparrow$} & \multicolumn{2}{c}{Det mAP $\uparrow$} & \multicolumn{2}{c}{APE $\downarrow$} & \multicolumn{2}{c}{IoU-AUC $\uparrow$} \\
\midrule
\multicolumn{4}{l}{Pretrained DINOv2} & 17.8 &  & 27.0 &  & 59.0 &  & 42.5 &  & 12.6 &  & 10.8 &  & 2.86 &  & 38.4 &  \\
\midrule
\grp{20}{$\mathcal{L}_\text{local}$ + global terms} \\
\checkmark &  &  &  & \textbf{60.9} & \gain{43.1} & \textbf{68.1} & \gain{41.1} & \textbf{68.6} & \gain{9.6} & \textbf{53.5} & \gain{11.0} & 0.4 & \drop{12.2} & 0.1 & \drop{10.7} & 1.21 & \gain{1.65} & 12.0 & \drop{26.4} \\  
\checkmark & \checkmark &  &  & \underline{57.2} & \gain{39.4} & 64.3 & \gain{37.3} & 66.8 & \gain{7.8} & 51.1 & \gain{8.6} & 4.7 & \drop{7.9} & 2.5 & \drop{8.3} & \textbf{1.15} & \gain{1.71} & 40.4 & \gain{2.0} \\  
\checkmark &  & \checkmark &  & 56.6 & \gain{38.8} & \underline{64.7} & \gain{37.7} & 66.4 & \gain{7.4} & 49.1 & \gain{6.6} & 12.3 & \drop{0.3} & 7.2 & \drop{3.6} & 1.22 & \gain{1.64} & 40.3 & \gain{1.9} \\  
\checkmark & \checkmark & \checkmark &  & 55.6 & \gain{37.8} & 63.6 & \gain{36.6} & 65.4 & \gain{6.4} & 48.8 & \gain{6.3} & 16.1 & \gain{3.5} & 12.3 & \gain{1.5} & 1.26 & \gain{1.60} & \underline{53.4} & \gain{15.0} \\  
\midrule
\grp{20}{$\mathcal{L}_\text{local}$ + global terms + $\mathcal{L}_\text{sim}$} \\
\checkmark &  &  & \checkmark & 52.3 & \gain{34.5} & 59.3 & \gain{32.3} & \textbf{68.6} & \gain{9.6} & \underline{53.2} & \gain{10.7} & 3.9 & \drop{8.7} & 1.3 & \drop{9.5} & \underline{1.16} & \gain{1.70} & 19.3 & \drop{19.1} \\  
\checkmark & \checkmark &  & \checkmark & 51.8 & \gain{34.0} & 58.9 & \gain{31.9} & \underline{67.8} & \gain{8.8} & 52.2 & \gain{9.7} & 9.4 & \drop{3.2} & 5.9 & \drop{4.9} & \underline{1.16} & \gain{1.70} & 41.2 & \gain{2.8} \\  
\checkmark &  & \checkmark & \checkmark & 50.7 & \gain{32.9} & 58.4 & \gain{31.4} & 66.8 & \gain{7.8} & 49.5 & \gain{7.0} & 14.8 & \gain{2.2} & 11.9 & \gain{1.1} & 1.19 & \gain{1.67} & 44.8 & \gain{6.4} \\  
\rowcolor{oursrow}
\checkmark & \checkmark & \checkmark & \checkmark & 49.8 & \gain{32.0} & 57.5 & \gain{30.5} & 66.2 & \gain{7.2} & 48.9 & \gain{6.4} & \textbf{17.4} & \gain{4.8} & \underline{14.9} & \gain{4.1} & 1.24 & \gain{1.62} & 53.2 & \gain{14.8} \\  
\midrule
\grp{20}{Without $\mathcal{L}_\text{local}$} \\
 & \checkmark & \checkmark & \checkmark & 11.8 & \drop{6.0} & 18.6 & \drop{8.4} & 57.1 & \drop{1.9} & 39.4 & \drop{3.1} & \underline{16.3} & \gain{3.7} & \textbf{16.6} & \gain{5.8} & 3.04 & \drop{0.18} & \textbf{57.0} & \gain{18.6} \\  
\bottomrule
\end{tabular}
\caption{\textbf{Ablation on the loss terms.} Every row is our DINOv2~\cite{dinov2} recipe trained on the same data and schedule with the marked loss terms only: the local equivariance term $\mathcal{L}_\text{local}$, the global terms $\mathcal{L}_\text{fg}$ (foreground localization) and $\mathcal{L}_\text{id}$ (object identity), and the similarity regulariser $\mathcal{L}_\text{sim}$. The first two blocks cross the global terms with $\mathcal{L}_\text{sim}$: each row of the second block adds $\mathcal{L}_\text{sim}$ to the corresponding row of the first. We evaluate correspondence on ScanNet~\cite{dai2017scannetrichlyannotated3dreconstructions}, tracking on TAP-Vid DAVIS~\cite{doersch2023tapvidbenchmarktrackingpoint, ponttuset20182017davischallengevideo}, personalized segmentation and detection on PODS~\cite{sundaram2025personalized}, and equivariance on the full 15,076-pair held-out \benchmark{} set. \textbf{Bold} marks the best result and \underline{underline} the second best among the ablations. \textcolor{gaingreen}{Green} numbers give the absolute gain over the pretrained backbone (for APE, the reduction in error) and \textcolor{red!70!black}{red} numbers indicate a drop below it.}
\label{tab:abl-loss}
\end{table*}

\subsection{Architecture}
\label{sec:supp-abl-arch}
\Cref{tab:abl-arch} varies the adapter. Both adapter components contribute substantially and are complementary: the $3{\times}3$ residual convolution alone (no LoRA) gives a larger single-component correspondence gain (R@10 44.8, $+17.8$ over the pretrained backbone) than LoRA alone (39.9, $+12.9$), and combining them reaches 57.5. However, LoRA alone achieves higher object-level scores (IoU-AUC 58.7, PODS seg 18.4, det 15.9), so adding the $3{\times}3$ convolution trades some object-level peak performance for stronger correspondence and tracking. Larger kernels further improve correspondence (R@10 60.7 for $5{\times}5$) but lower PODS, and $3{\times}3$ balances the two. Across LoRA~\cite{hu2021loralowrankadaptationlarge} ranks from 16 to 192, differences remain small (R@10 55.3--58.0) and comparable to run-to-run variation. Without an EMA teacher, \ie with the student itself (gradients stopped) providing the targets, correspondence (54.3) and tracking ($\delta_\text{avg}$ 62.0 vs 66.2) drop.

\providecommand{\drop}[1]{\textcolor{red!70!black}{\scriptsize$-$#1}}  

\begin{table*}[t]
\centering
\footnotesize
\setlength{\tabcolsep}{4pt}
\renewcommand{\arraystretch}{1.12}
\begin{tabular}{ccc rG rG rG rG rG rG rG rG}
\toprule
\multicolumn{3}{c}{Design} & \multicolumn{4}{c}{Correspondence} & \multicolumn{4}{c}{Tracking} & \multicolumn{4}{c}{Personalized Seg.\ \& Det.} & \multicolumn{4}{c}{Equivariance} \\
\cmidrule(lr){1-3} \cmidrule(lr){4-7} \cmidrule(lr){8-11} \cmidrule(lr){12-15} \cmidrule(lr){16-19}
LoRA rank & Conv & Teacher
 & \multicolumn{2}{c}{R@5 $\uparrow$} & \multicolumn{2}{c}{R@10 $\uparrow$} & \multicolumn{2}{c}{$\delta_\text{avg}$ $\uparrow$} & \multicolumn{2}{c}{AJ $\uparrow$} & \multicolumn{2}{c}{Seg mAP $\uparrow$} & \multicolumn{2}{c}{Det mAP $\uparrow$} & \multicolumn{2}{c}{APE $\downarrow$} & \multicolumn{2}{c}{IoU-AUC $\uparrow$} \\
\midrule
\multicolumn{3}{l}{Pretrained DINOv2} & 17.8 &  & 27.0 &  & 59.0 &  & 42.5 &  & 12.6 &  & 10.8 &  & 2.86 &  & 38.4 &  \\
\midrule
\rowcolor{oursrow}
\textbf{96} & \textbf{$3{\times}3$} & \textbf{EMA} & 49.8 & \gain{32.0} & 57.5 & \gain{30.5} & 66.2 & \gain{7.2} & 48.9 & \gain{6.4} & 17.4 & \gain{4.8} & 14.9 & \gain{4.1} & \underline{1.24} & \gain{1.62} & 53.2 & \gain{14.8} \\  
\midrule
\grp{19}{Adapter components} \\
-- & $3{\times}3$ & EMA & 36.0 & \gain{18.2} & 44.8 & \gain{17.8} & 63.4 & \gain{4.4} & 45.3 & \gain{2.8} & 13.1 & \gain{0.5} & 11.7 & \gain{0.9} & 1.77 & \gain{1.09} & 43.4 & \gain{5.0} \\  
96 & -- & EMA & 31.0 & \gain{13.2} & 39.9 & \gain{12.9} & 62.6 & \gain{3.6} & 45.7 & \gain{3.2} & \underline{18.4} & \gain{5.8} & \textbf{15.9} & \gain{5.1} & 1.46 & \gain{1.40} & \textbf{58.7} & \gain{20.3} \\  
\midrule
\grp{19}{Conv kernel size} \\
96 & $1{\times}1$ & EMA & 36.7 & \gain{18.9} & 46.0 & \gain{19.0} & 63.9 & \gain{4.9} & 46.2 & \gain{3.7} & \textbf{18.6} & \gain{6.0} & \underline{15.5} & \gain{4.7} & 1.36 & \gain{1.50} & \underline{56.3} & \gain{17.9} \\  
96 & $5{\times}5$ & EMA & \textbf{52.9} & \gain{35.1} & \underline{60.7} & \gain{33.7} & \textbf{66.7} & \gain{7.7} & \underline{50.2} & \gain{7.7} & 16.0 & \gain{3.4} & 14.3 & \gain{3.5} & \underline{1.24} & \gain{1.62} & 53.3 & \gain{14.9} \\  
96 & $7{\times}7$ & EMA & \underline{52.8} & \gain{35.0} & \textbf{60.8} & \gain{33.8} & \underline{66.5} & \gain{7.5} & \textbf{50.6} & \gain{8.1} & 15.0 & \gain{2.4} & 14.3 & \gain{3.5} & 1.26 & \gain{1.60} & 51.7 & \gain{13.3} \\  
\midrule
\grp{19}{LoRA rank} \\
16 & $3{\times}3$ & EMA & 47.2 & \gain{29.4} & 55.3 & \gain{28.3} & 65.5 & \gain{6.5} & 48.0 & \gain{5.5} & 16.9 & \gain{4.3} & 15.4 & \gain{4.6} & 1.36 & \gain{1.50} & 51.6 & \gain{13.2} \\  
48 & $3{\times}3$ & EMA & 48.6 & \gain{30.8} & 56.4 & \gain{29.4} & 66.0 & \gain{7.0} & 48.8 & \gain{6.3} & 17.3 & \gain{4.7} & 15.0 & \gain{4.2} & 1.29 & \gain{1.57} & 52.6 & \gain{14.2} \\  
192 & $3{\times}3$ & EMA & 50.5 & \gain{32.7} & 58.0 & \gain{31.0} & 66.4 & \gain{7.4} & 49.1 & \gain{6.6} & 17.0 & \gain{4.4} & 14.6 & \gain{3.8} & \textbf{1.19} & \gain{1.67} & 53.8 & \gain{15.4} \\  
\midrule
\grp{19}{Teacher without EMA} \\
96 & $3{\times}3$ & Student & 46.1 & \gain{28.3} & 54.3 & \gain{27.3} & 62.0 & \gain{3.0} & 46.1 & \gain{3.6} & 14.8 & \gain{2.2} & 12.5 & \gain{1.7} & 1.41 & \gain{1.45} & 55.9 & \gain{17.5} \\  
\bottomrule
\end{tabular}
\caption{\textbf{Ablation on the architecture.} Our model (highlighted) adapts DINOv2~\cite{dinov2} with LoRA~\cite{hu2021loralowrankadaptationlarge} of rank 96 and a $3{\times}3$ output convolution, and takes its targets from an EMA teacher. Every other row changes one of these choices: removing either adapter component, the convolution's kernel size, the LoRA~\cite{hu2021loralowrankadaptationlarge} rank, or using the student itself (with stop-gradient) instead of the EMA teacher. All runs use the same loss, data, and schedule. We evaluate correspondence on ScanNet~\cite{dai2017scannetrichlyannotated3dreconstructions}, tracking on TAP-Vid DAVIS~\cite{doersch2023tapvidbenchmarktrackingpoint, ponttuset20182017davischallengevideo}, personalized segmentation and detection on PODS~\cite{sundaram2025personalized}, and equivariance on the full 15,076-pair held-out \benchmark{} set. \textbf{Bold} marks the best result and \underline{underline} the second best among our variants. \textcolor{gaingreen}{Green} numbers give the absolute gain over the pretrained backbone (for APE, the reduction in error) and \textcolor{red!70!black}{red} numbers indicate a drop below it.}
\label{tab:abl-arch}
\end{table*}

\subsection{Training data}
\label{sec:supp-abl-data}
\Cref{tab:abl-data-mix} trains on 24k pairs drawn from subsets of the eight transformations. Geometric transformations alone (pose, position) leave the object level weak (PODS seg 13.6, IoU-AUC 47.0), and context transformations alone (background, clutter, occlusion) leave correspondence weak (R@10 46.9, APE 1.82); training on all eight is best overall.
\begin{table*}[t]
\centering
\footnotesize
\setlength{\tabcolsep}{4pt}
\renewcommand{\arraystretch}{1.12}
\begin{tabular}{l rG rG rG rG rG rG rG rG}
\toprule
\multirow{2}{*}{Training data} & \multicolumn{4}{c}{Correspondence} & \multicolumn{4}{c}{Tracking} & \multicolumn{4}{c}{Personalized Seg.\ \& Det.} & \multicolumn{4}{c}{\benchmark{}} \\
\cmidrule(lr){2-5} \cmidrule(lr){6-9} \cmidrule(lr){10-13} \cmidrule(lr){14-17}
 & \multicolumn{2}{c}{R@5 $\uparrow$} & \multicolumn{2}{c}{R@10 $\uparrow$}
 & \multicolumn{2}{c}{$\delta_\text{avg}$ $\uparrow$} & \multicolumn{2}{c}{AJ $\uparrow$}
 & \multicolumn{2}{c}{Seg mAP $\uparrow$} & \multicolumn{2}{c}{Det mAP $\uparrow$}
 & \multicolumn{2}{c}{APE $\downarrow$} & \multicolumn{2}{c}{IoU-AUC $\uparrow$} \\
\midrule
Pretrained DINOv2                     & 17.8 &  & 27.0 & & 59.0 & & 42.5 & & 12.6 & & 10.8 & & 2.86 & & 38.4 & \\
\midrule
Single transformations only (5)       & 43.3 & \gain{25.5} & 50.0 & \gain{23.0} & \underline{66.0} & \gain{7.0} & \textbf{49.3} & \gain{6.8} & \underline{17.6} & \gain{5.0} & 14.3 & \gain{3.5} & 1.43 & \gain{1.43} & \underline{53.1} & \gain{14.7} \\
Combinations only (3)                 & \underline{47.0} & \gain{29.2} & \underline{55.3} & \gain{28.3} & 65.6 & \gain{6.6} & 47.9 & \gain{5.4} & 17.2 & \gain{4.6} & \textbf{15.7} & \gain{4.9} & \textbf{1.22} & \gain{1.64} & 53.0 & \gain{14.6} \\
Geometric only (pose, position)       & 45.1 & \gain{27.3} & 52.0 & \gain{25.0} & \underline{66.0} & \gain{7.0} & 48.1 & \gain{5.6} & 13.6 & \gain{1.0} & 11.9 & \gain{1.1} & 1.49 & \gain{1.37} & 47.0 & \gain{8.6} \\
Context only (bg, clutter, occl.)     & 40.2 & \gain{22.4} & 46.9 & \gain{19.9} & 65.3 & \gain{6.3} & \underline{49.2} & \gain{6.7} & 17.5 & \gain{4.9} & 13.8 & \gain{3.0} & 1.82 & \gain{1.04} & 50.3 & \gain{11.9} \\
\rowcolor{oursrow}
\textbf{All 8 transformations (ours)} & \textbf{49.7} & \gain{31.9} & \textbf{57.4} & \gain{30.4} & \textbf{66.2} & \gain{7.2} & 48.8 & \gain{6.3} & \textbf{18.1} & \gain{5.5} & \underline{15.6} & \gain{4.8} & \underline{1.23} & \gain{1.63} & \textbf{53.4} & \gain{15.0} \\
\bottomrule
\end{tabular}
\caption{\textbf{Ablation on the training-set mix.} Every row is our DINOv2~\cite{dinov2} recipe trained on 24k pairs drawn from a different subset of the transformations; only the training split changes. We evaluate correspondence on ScanNet~\cite{dai2017scannetrichlyannotated3dreconstructions}, tracking on TAP-Vid DAVIS~\cite{doersch2023tapvidbenchmarktrackingpoint, ponttuset20182017davischallengevideo}, personalized segmentation and detection on PODS~\cite{sundaram2025personalized}, and equivariance on the full 15,076-pair held-out \benchmark{} set. \textbf{Bold} marks the best result and \underline{underline} the second best. \textcolor{gaingreen}{Green} numbers give the absolute gain over the pretrained backbone; for APE, the reduction in error.}
\label{tab:abl-data-mix}
\end{table*}

\subsection{Training resolution}
\label{sec:supp-abl-res}
Training at DINOv2's~\cite{dinov2} own high-resolution stage of 518\,px instead of 756\,px gives nearly the same results (\Cref{tab:abl-res}; R@10 56.1 vs 57.5, IoU-AUC 54.2 vs 53.2), within run-to-run variation, so the gains do not come from the training resolution.
\providecommand{\drop}[1]{\textcolor{red!70!black}{\scriptsize$-$#1}}  

\begin{table*}[t]
\centering
\footnotesize
\setlength{\tabcolsep}{4pt}
\renewcommand{\arraystretch}{1.12}
\begin{tabular}{l rG rG rG rG rG rG rG rG}
\toprule
\multirow{2}{*}{Training resolution} & \multicolumn{4}{c}{Correspondence} & \multicolumn{4}{c}{Tracking} & \multicolumn{4}{c}{Personalized Seg.\ \& Det.} & \multicolumn{4}{c}{Equivariance} \\
\cmidrule(lr){2-5} \cmidrule(lr){6-9} \cmidrule(lr){10-13} \cmidrule(lr){14-17}
 & \multicolumn{2}{c}{R@5 $\uparrow$} & \multicolumn{2}{c}{R@10 $\uparrow$} & \multicolumn{2}{c}{$\delta_\text{avg}$ $\uparrow$} & \multicolumn{2}{c}{AJ $\uparrow$} & \multicolumn{2}{c}{Seg mAP $\uparrow$} & \multicolumn{2}{c}{Det mAP $\uparrow$} & \multicolumn{2}{c}{APE $\downarrow$} & \multicolumn{2}{c}{IoU-AUC $\uparrow$} \\
\midrule
Pretrained DINOv2 & 17.8 &  & 27.0 &  & 59.0 &  & 42.5 &  & 12.6 &  & 10.8 &  & 2.86 &  & 38.4 &  \\
\midrule
518\,px & 48.3 & \gain{30.5} & 56.1 & \gain{29.1} & 65.4 & \gain{6.4} & 48.1 & \gain{5.6} & \textbf{18.1} & \gain{5.5} & \textbf{16.1} & \gain{5.3} & 1.26 & \gain{1.60} & \textbf{54.2} & \gain{15.8} \\  
\rowcolor{oursrow}
\textbf{756\,px (ours)} & \textbf{49.8} & \gain{32.0} & \textbf{57.5} & \gain{30.5} & \textbf{66.2} & \gain{7.2} & \textbf{48.9} & \gain{6.4} & 17.4 & \gain{4.8} & 14.9 & \gain{4.1} & \textbf{1.24} & \gain{1.62} & 53.2 & \gain{14.8} \\  
\bottomrule
\end{tabular}
\caption{\textbf{Ablation on the training resolution.} Our DINOv2~\cite{dinov2} recipe trained at 518\,px ($37{\times}37$ patches, DINOv2's~\cite{dinov2} own high-resolution stage) instead of 756\,px ($54{\times}54$ patches), with everything else unchanged. Evaluation is identical for both rows, since each benchmark fixes its own input size. We evaluate correspondence on ScanNet~\cite{dai2017scannetrichlyannotated3dreconstructions}, tracking on TAP-Vid DAVIS~\cite{doersch2023tapvidbenchmarktrackingpoint, ponttuset20182017davischallengevideo}, personalized segmentation and detection on PODS~\cite{sundaram2025personalized}, and equivariance on the full 15,076-pair held-out \benchmark{} set. \textbf{Bold} marks the better of the two resolutions. \textcolor{gaingreen}{Green} numbers give the absolute gain over the pretrained backbone (for APE, the reduction in error).}
\label{tab:abl-res}
\end{table*}




\begin{table*}[t]
\centering
\footnotesize
\setlength{\tabcolsep}{4pt}
\renewcommand{\arraystretch}{1.12}
\begin{tabular}{l rG rG rG rG rG rG rG}
\toprule
\multirow{2}{*}{Method} & \multicolumn{6}{c}{Recall} & \multicolumn{8}{c}{Binned Recall@10px} \\
\cmidrule(lr){2-7} \cmidrule(lr){8-15}
 & \multicolumn{2}{c}{@5px $\uparrow$} & \multicolumn{2}{c}{@10px $\uparrow$} & \multicolumn{2}{c}{@20px $\uparrow$}
 & \multicolumn{2}{c}{0--15$^\circ$ $\uparrow$} & \multicolumn{2}{c}{15--30$^\circ$ $\uparrow$}
 & \multicolumn{2}{c}{30--60$^\circ$ $\uparrow$} & \multicolumn{2}{c}{60--180$^\circ$ $\uparrow$} \\
\midrule
\grp{15}{DINOv2} \\
Pretrained                   & 17.82 &  & 27.03 &  & 38.59 &  & 36.97 &  & 27.48 &  & 19.69 &  & 11.20 &  \\
3DCorrEnhance                & 33.10 &  & 41.55 &  & 50.84 &  & 54.42 &  & 44.76 &  & 31.14 &  & 14.13 &  \\
Splat and Distill$^\dagger$  & \underline{33.59} &  & \underline{46.24} &  & \underline{58.38} &  & \underline{59.45} &  & \underline{49.87} &  & \underline{35.01} &  & \underline{18.30} &  \\
\rowcolor{oursrow}
\textbf{Ours}                & \textbf{49.80} & \gain{32.0} & \textbf{57.45} & \gain{30.4} & \textbf{64.25} & \gain{25.7} & \textbf{70.72} & \gain{33.8} & \textbf{62.57} & \gain{35.1} & \textbf{46.16} & \gain{26.5} & \textbf{24.32} & \gain{13.1} \\
\midrule
\grp{15}{DINOv3} \\
Pretrained                   & 36.43 &  & 48.40 &  & 58.69 &  & 62.42 &  & 51.64 &  & 37.09 &  & 19.41 &  \\
\rowcolor{oursrow}
\textbf{Ours}                & \textbf{53.24} & \gain{16.8} & \textbf{61.61} & \gain{13.2} & \textbf{68.21} & \gain{9.5} & \textbf{75.63} & \gain{13.2} & \textbf{67.57} & \gain{15.9} & \textbf{48.98} & \gain{11.9} & \textbf{26.37} & \gain{7.0} \\
\midrule
\grp{15}{VJEPA 2.1} \\
Pretrained                   & 30.85 &  & 41.48 &  & 51.76 &  & 55.68 &  & 45.91 &  & 28.80 &  & 11.05 &  \\
\rowcolor{oursrow}
\textbf{Ours}                & \textbf{58.27} & \gain{27.4} & \textbf{65.15} & \gain{23.7} & \textbf{70.50} & \gain{18.7} & \textbf{79.46} & \gain{23.8} & \textbf{73.23} & \gain{27.3} & \textbf{52.26} & \gain{23.5} & \textbf{22.21} & \gain{11.2} \\
\midrule
\grp{15}{Perception Encoder} \\
Pretrained                   & 25.82 &  & 36.02 &  & 47.72 &  & 47.85 &  & 38.42 &  & 26.26 &  & 13.16 &  \\
\rowcolor{oursrow}
\textbf{Ours}                & \textbf{56.44} & \gain{30.6} & \textbf{64.26} & \gain{28.2} & \textbf{70.48} & \gain{22.8} & \textbf{77.51} & \gain{29.7} & \textbf{71.28} & \gain{32.9} & \textbf{52.91} & \gain{26.7} & \textbf{24.65} & \gain{11.5} \\  
\bottomrule
\end{tabular}
\caption{\textbf{Correspondence results on ScanNet~\cite{dai2017scannetrichlyannotated3dreconstructions}.} We follow the Splat-and-Distill~\cite{splatndistillICLR26} protocol on its 1,500-pair ScanNet~\cite{dai2017scannetrichlyannotated3dreconstructions} subset and report the recall of matches within 5, 10 and 20\,px, and the recall@10px binned by the relative rotation between the two views. \textbf{Bold} marks the best result and \underline{underline} the second best within each backbone. \textcolor{gaingreen}{Green} numbers give the absolute gain over the pretrained backbone. $^\dagger$Without blending.}
\label{tab:correspondence-results}
\end{table*}


\begin{table*}[t]
\centering
\footnotesize
\setlength{\tabcolsep}{4pt}
\renewcommand{\arraystretch}{1.12}
\begin{tabular}{l rG rG rG rG rG rG rG rG}
\toprule
\multirow{2}{*}{Method} & \multicolumn{6}{c}{Overall} & \multicolumn{10}{c}{Position accuracy $\delta$ within threshold} \\
\cmidrule(lr){2-7} \cmidrule(lr){8-17}
 & \multicolumn{2}{c}{AJ $\uparrow$} & \multicolumn{2}{c}{OA $\uparrow$} & \multicolumn{2}{c}{$\delta_\text{avg}$ $\uparrow$}
 & \multicolumn{2}{c}{1\,px $\uparrow$} & \multicolumn{2}{c}{2\,px $\uparrow$} & \multicolumn{2}{c}{4\,px $\uparrow$}
 & \multicolumn{2}{c}{8\,px $\uparrow$} & \multicolumn{2}{c}{16\,px $\uparrow$} \\
\midrule
\grp{17}{DINOv2} \\
Pretrained                   & 42.53 &  & \underline{84.37} &  & 59.03 &  & 13.99 &  & 38.80 &  & 67.37 &  & 83.64 &  & 91.35 &  \\
3DCorrEnhance                & \underline{47.11} &  & 84.25 &  & \underline{64.12} &  & \underline{18.73} &  & \underline{48.12} &  & \underline{73.98} &  & \underline{87.00} &  & \underline{92.74} &  \\
Splat and Distill$^\dagger$  & 39.95 &  & 79.71 &  & 58.30 &  & 13.78 &  & 38.06 &  & 65.94 &  & 82.72 &  & 91.01 &  \\
\rowcolor{oursrow}
\textbf{Ours}                & \textbf{48.90} & \gain{6.4} & \textbf{84.57} & \gain{0.2} & \textbf{66.18} & \gain{7.2} & \textbf{19.91} & \gain{5.9} & \textbf{50.95} & \gain{12.2} & \textbf{77.67} & \gain{10.3} & \textbf{88.75} & \gain{5.1} & \textbf{93.59} & \gain{2.2} \\
\midrule
\grp{17}{DINOv3} \\
Pretrained                   & 40.09 &  & 79.91 &  & 58.47 &  & 12.55 &  & 36.71 &  & 66.77 &  & 84.02 &  & 92.30 &  \\
\rowcolor{oursrow}
\textbf{Ours}                & \textbf{46.76} & \gain{6.7} & \textbf{83.19} & \gain{3.3} & \textbf{64.62} & \gain{6.2} & \textbf{16.71} & \gain{4.2} & \textbf{47.00} & \gain{10.3} & \textbf{76.33} & \gain{9.6} & \textbf{88.91} & \gain{4.9} & \textbf{94.17} & \gain{1.9} \\
\midrule
\grp{17}{VJEPA 2.1} \\
Pretrained                   & 38.50 &  & 77.53 &  & 57.86 &  & 13.09 &  & 38.26 &  & 66.71 &  & 81.39 &  & 89.84 &  \\
\rowcolor{oursrow}
\textbf{Ours}                & \textbf{47.89} & \gain{9.4} & \textbf{84.61} & \gain{7.1} & \textbf{64.90} & \gain{7.0} & \textbf{18.11} & \gain{5.0} & \textbf{49.35} & \gain{11.1} & \textbf{77.17} & \gain{10.5} & \textbf{87.44} & \gain{6.1} & \textbf{92.42} & \gain{2.6} \\
\midrule
\grp{17}{Perception Encoder} \\
Pretrained                   & 37.43 &  & 79.60 &  & 55.73 &  & 11.61 &  & 34.11 &  & 62.96 &  & 80.36 &  & 89.63 &  \\  
\rowcolor{oursrow}
\textbf{Ours}                & \textbf{46.52} & \gain{9.1} & \textbf{81.88} & \gain{2.3} & \textbf{65.11} & \gain{9.4} & \textbf{17.53} & \gain{5.9} & \textbf{48.14} & \gain{14.0} & \textbf{77.05} & \gain{14.1} & \textbf{88.78} & \gain{8.4} & \textbf{94.04} & \gain{4.4} \\  
\bottomrule
\end{tabular}
\caption{\textbf{Tracking results on TAP-Vid DAVIS~\cite{doersch2023tapvidbenchmarktrackingpoint, ponttuset20182017davischallengevideo}.} We follow the 3DCorrEnhance~\cite{multiviewfeatequivICLR25} protocol on the 30 evaluation videos and report Average Jaccard (AJ), occlusion accuracy (OA), and the fraction of visible points tracked within 1--16\,px ($\delta$) together with its average ($\delta_\text{avg}$). \textbf{Bold} marks the best result and \underline{underline} the second best within each backbone. \textcolor{gaingreen}{Green} numbers give the absolute gain over the pretrained backbone. $^\dagger$Without blending.}
\label{tab:tracking-results}
\end{table*}

\begin{table}[h]
\centering
\footnotesize
\setlength{\tabcolsep}{4pt}
\renewcommand{\arraystretch}{1.12}
\begin{tabular}{l rG rG rG rG}
\toprule
\multirow{2}{*}{Method} & \multicolumn{4}{c}{Detection} & \multicolumn{4}{c}{Segmentation} \\
\cmidrule(lr){2-5} \cmidrule(lr){6-9}
 & \multicolumn{2}{c}{mAP $\uparrow$} & \multicolumn{2}{c}{F1 $\uparrow$}
 & \multicolumn{2}{c}{mAP $\uparrow$} & \multicolumn{2}{c}{F1 $\uparrow$} \\
\midrule
\grp{9}{DINOv2} \\
Pretrained                  & 10.76 & & 10.80 & & \underline{12.63} & & \underline{14.25} & \\
3DCorrEnhance               & 0.77  & & 0.61  & & 4.79  & & 4.60  & \\
Splat and Distill$^\dagger$ & \underline{11.46} & & \underline{12.20} & & 10.46 & & 11.64 & \\
\rowcolor{oursrow}
\textbf{Ours}               & \textbf{14.87} & \gain{4.1} & \textbf{14.20} & \gain{3.4} & \textbf{17.37} & \gain{4.7} & \textbf{18.91} & \gain{4.7} \\
\midrule
\grp{9}{DINOv3} \\
Pretrained                  & 10.97 & & 11.59 & & 11.66 & & 12.67 & \\
\rowcolor{oursrow}
\textbf{Ours}               & \textbf{12.22} & \gain{1.3} & \textbf{11.77} & \gain{0.2} & \textbf{14.99} & \gain{3.3} & \textbf{16.47} & \gain{3.8} \\
\midrule
\grp{9}{VJEPA 2.1} \\
Pretrained                  & 1.09 & & 0.73 & & 3.33 & & 3.06 & \\
\rowcolor{oursrow}
\textbf{Ours}               & \textbf{8.37} & \gain{7.3} & \textbf{5.78} & \gain{5.1} & \textbf{11.23} & \gain{7.9} & \textbf{9.66} & \gain{6.6} \\
\midrule
\grp{9}{Perception Encoder} \\
Pretrained                  & 4.22 & & 3.03 & & 12.75 & & 13.06 & \\
\rowcolor{oursrow}
\textbf{Ours}               & \textbf{16.74} & \gain{12.5} & \textbf{13.29} & \gain{10.3} & \textbf{23.15} & \gain{10.4} & \textbf{22.71} & \gain{9.7} \\  
\bottomrule
\end{tabular}
\caption{\textbf{Detection and segmentation results on PODS~\cite{sundaram2025personalized}.} We evaluate on the 70-object evaluation set consisting of 1,200 test images and report COCO~\cite{lin2015microsoftcococommonobjects} mAP and F1 score. For the Perception Encoder~\cite{bolya2025perceptionencoderbestvisual} we use PE-Spatial-B/16.
\textbf{Bold} marks the best result and \underline{underline} the second best within each backbone.
\textcolor{gaingreen}{Green} numbers give the absolute gain over the pretrained backbone.
$^\dagger$Without blending.}
\label{tab:det-seg-main}
\end{table}

\section{Performance on general purpose tasks}
\label{sec:supp-probes}

We evaluate the fine-tuned model performance on the general-purpose tasks. Ideally, the fine-tuned model should match the backbone model's performance on such tasks while performing well on object-centric tasks. In \Cref{tab:combined-results}, we observed that \method{} improved downstream performance across object-centric tasks; here, we present results on additional general-purpose perception tasks using the DINOv2~\cite{dinov2} backbone. Specifically, we probe the features from the fine-tuned model and evaluate on the OmniProbe suite defined in SoCo~\cite{dünkel2026socobenchmarkingsemanticobject} in \Cref{tab:general-probes}, including semantic segmentation, depth and normal prediction, and object-centric correspondences within the same and different object categories on the SoCo~\cite{dünkel2026socobenchmarkingsemanticobject} benchmark. Further, we evaluate on video-segmentation tasks following ~\cite{dino}. The benchmarks include ADE20K~\cite{zhou2018semanticunderstandingscenesade20k} for segmentation, NYUv2~\cite{Silberman:ECCV12} for depth and surface-normal prediction, DAVIS~\cite{ponttuset20182017davischallengevideo} for video object segmentation, and SoCo~\cite{dünkel2026socobenchmarkingsemanticobject} for same-category and cross-category point correspondences.

Depth is preserved ($\delta_1$ 75.6 $\to$ 75.7) and geometric correspondence on SoCo improves clearly (+4.7 within and +4.1 across categories), the best of all models. ADE20K semantic segmentation drops slightly ($-0.9$ mIoU), while surface normals ($-4.0$) and DAVIS video object segmentation ($-4.6$ J\&F) decrease, as they do for 3DCorrEnhance, the other correspondence fine-tuning ($-1.6$ and $-10.9$); Splat-and-Distill instead improves on ADE20K (+4.6) and DAVIS (+7.8).

\providecommand{\drop}[1]{\textcolor{red!70!black}{\scriptsize$-$#1}}  

\begin{table*}
\centering
\footnotesize
\setlength{\tabcolsep}{5pt}
\renewcommand{\arraystretch}{1.12}
\begin{tabular}{l cccccccc}
\toprule
\multirow{3}{*}{Method}
 & \textbf{\begin{tabular}[c]{@{}c@{}}Semantic\\Segmentation\end{tabular}}
 & \multicolumn{2}{c}{\textbf{Depth and Normal Prediction}}
 & \textbf{\begin{tabular}[c]{@{}c@{}}Video Object\\Segmentation\end{tabular}}
 & \multicolumn{4}{c}{\textbf{Object-centric Correspondence}} \\
\cmidrule(lr){2-2} \cmidrule(lr){3-4} \cmidrule(lr){5-5} \cmidrule(lr){6-9}
 & ADE20K & \multicolumn{2}{c}{NYUv2} & DAVIS & \multicolumn{2}{c}{SoCo, same category} & \multicolumn{2}{c}{SoCo, cross category} \\
\cmidrule(lr){2-2} \cmidrule(lr){3-4} \cmidrule(lr){5-5} \cmidrule(lr){6-7} \cmidrule(lr){8-9}
 & mIoU $\uparrow$ & Depth $\delta_1$ $\uparrow$ & Normals $11.25^\circ$ $\uparrow$ & $\mathcal{J}\&\mathcal{F}$ $\uparrow$ & Semantic $\uparrow$ & Geometric $\uparrow$ & Semantic $\uparrow$ & Geometric $\uparrow$ \\
\midrule
\grp{9}{DINOv2} \\
Pretrained             & \underline{43.2} & \underline{75.6} & \textbf{55.2} & \underline{66.6} & 61.1 & 73.4 & \underline{56.4} & 72.3 \\  
3DCorrEnhance          & 41.6 & 73.6 & \underline{53.6} & 55.7 & \textbf{64.5} & \underline{77.9} & \textbf{58.0} & \underline{76.0} \\  
Splat and Distill      & \textbf{47.8} & 72.9 & 52.6 & \textbf{74.4} & 58.8 & 73.6 & 54.3 & 72.8 \\  
\rowcolor{oursrow}
\textbf{Ours}          & 42.3 & \textbf{75.7} & 51.2 & 62.0 & \underline{64.2} & \textbf{78.1} & 56.1 & \textbf{76.4} \\  
\bottomrule
\end{tabular}
\caption{\textbf{General-purpose features.} We probe the features with the OmniProbe~\cite{dünkel2026socobenchmarkingsemanticobject} suite, each task at its standard resolution: a linear probe for semantic segmentation on ADE20K~\cite{zhou2018semanticunderstandingscenesade20k}, a probe head on the final layer for depth ($\delta_1$) and surface normals (\% of pixels within $11.25^\circ$) on NYUv2~\cite{Silberman:ECCV12}, label propagation without training for video object segmentation on DAVIS-2017~\cite{dino}, and zero-shot semantic and geometric correspondence (PCK@0.10) on SoCo~\cite{dünkel2026socobenchmarkingsemanticobject}, within and across object categories. \textbf{Bold} marks the best result and \underline{underline} the second best.}
\label{tab:general-probes}
\end{table*}

\section{Qualitative Results}
\label{sec:supp-qual}

\newcommand{\realphotocaption}{%
Casually captured real photographs, never seen in training. The object in the \emph{Source} image is coloured by its horizontal image position (turbo color map). Every object pixel in the three target images takes the color of its nearest neighbor (cosine similarity of dense features) on the Source object, so a clean gradient matching the Source means correct correspondences and scattered colors mean wrong ones. Only the visible part of the object is coloured; occluders are masked out. Targets change one or more nuisance factors: $T_1$ position, $T_2$ occluder, $T_3$ clutter + occluder.}

\subsection{Real photographs, every backbone}
\label{sec:supp-qual-real}
\begin{figure*}[t]
  \centering
  \begin{subfigure}[t]{0.495\textwidth}
    \centering\includegraphics[width=\linewidth]{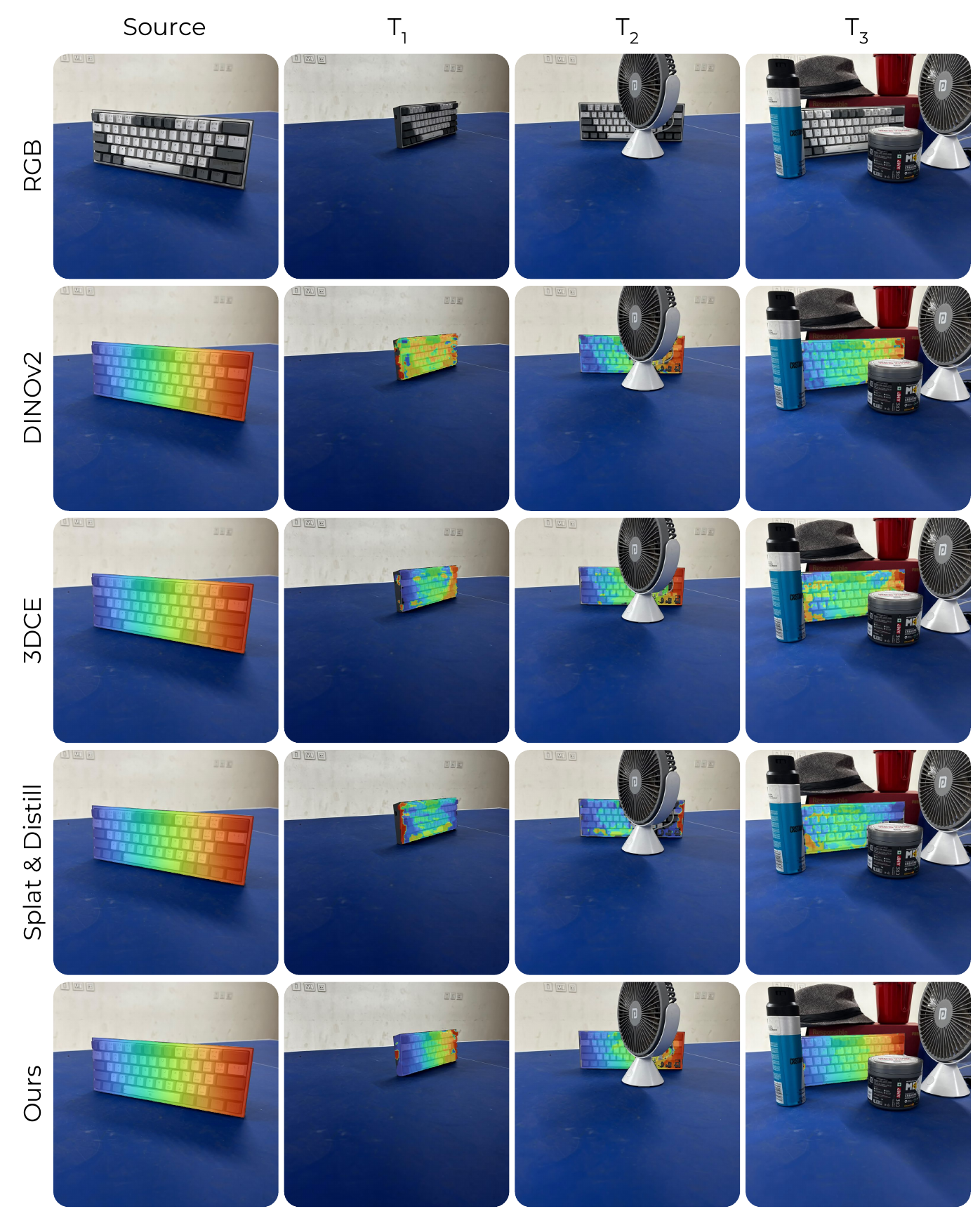}
    \caption{Keyboard}
  \end{subfigure}\hfill
  \begin{subfigure}[t]{0.495\textwidth}
    \centering\includegraphics[width=\linewidth]{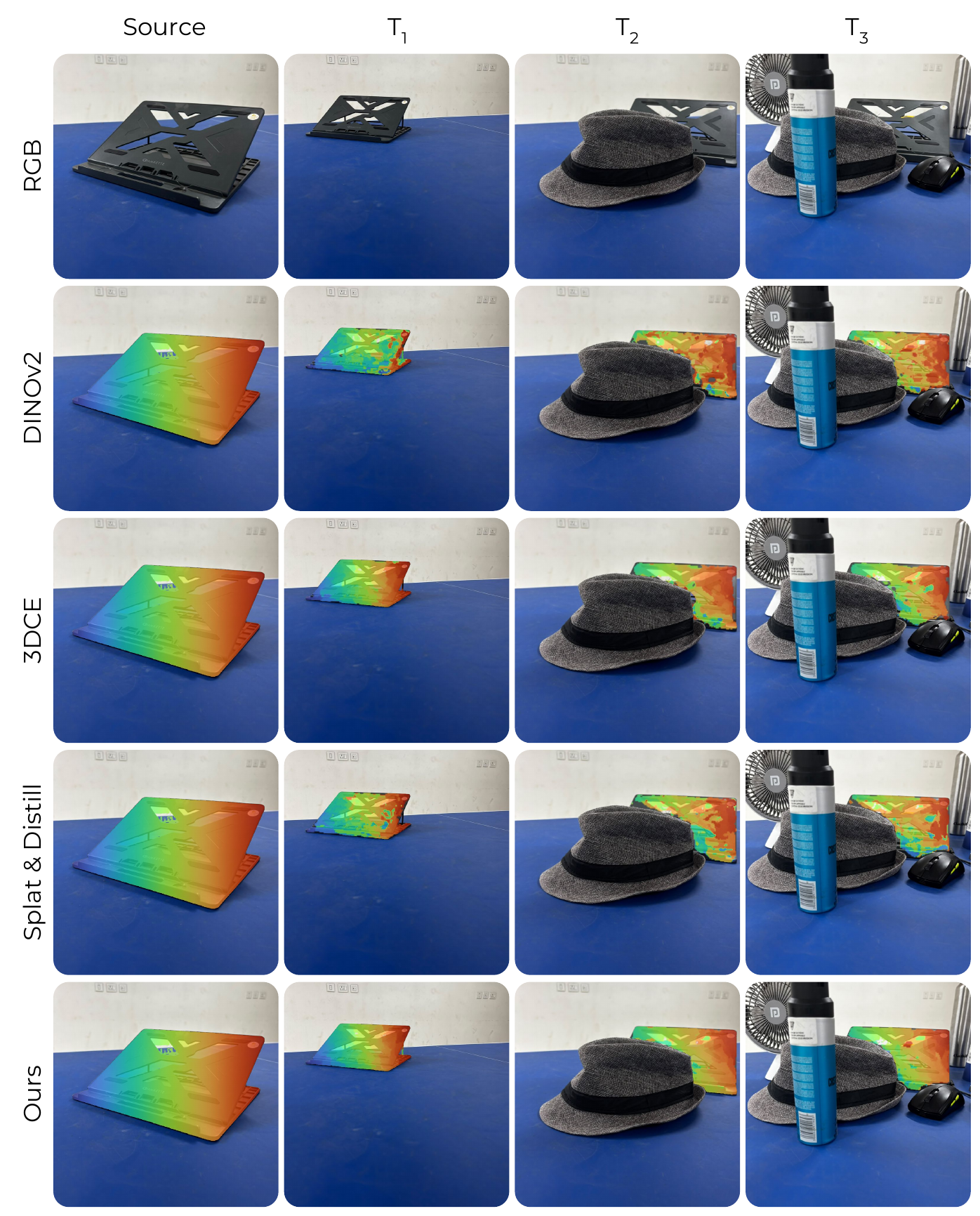}
    \caption{Laptop stand}
  \end{subfigure}
  \caption{\textbf{Real-photo correspondences, DINOv2 family~\cite{dinov2}.} Pretrained DINOv2~\cite{dinov2},
  3DCE~\cite{multiviewfeatequivICLR25}, Splat \& Distill~\cite{splatndistillICLR26}, and ours (all built on DINOv2~\cite{dinov2} ViT-B/14). \realphotocaption}
  \label{fig:supp_realphoto_dinov2}
\end{figure*}

\begin{figure*}[t]
  \centering
  \begin{subfigure}[t]{0.495\textwidth}
    \centering\includegraphics[width=\linewidth]{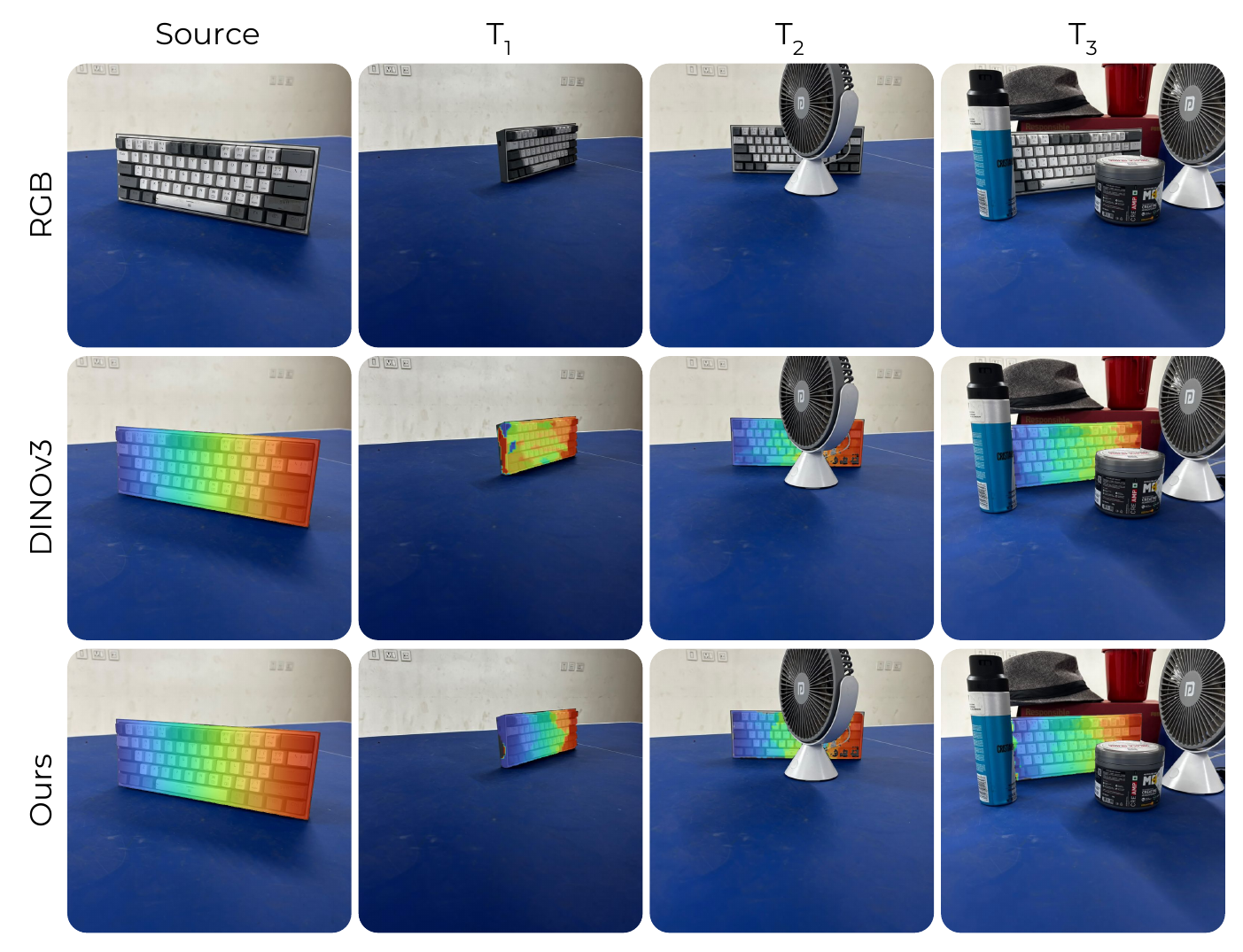}
    \caption{Keyboard}
  \end{subfigure}\hfill
  \begin{subfigure}[t]{0.495\textwidth}
    \centering\includegraphics[width=\linewidth]{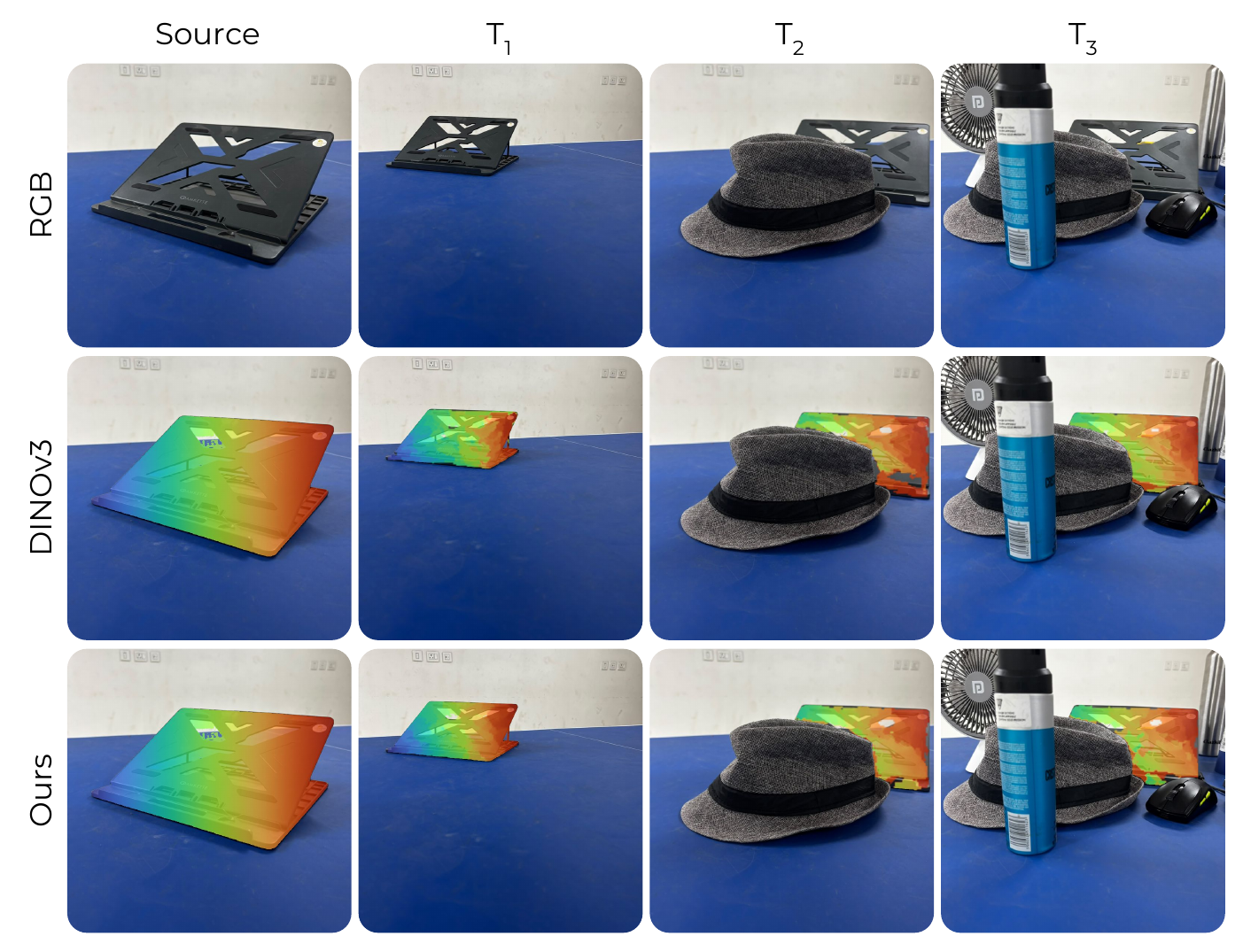}
    \caption{Laptop stand}
  \end{subfigure}
  \caption{\textbf{Real-photo correspondences, DINOv3~\cite{dinov3}.} Pretrained DINOv3~\cite{dinov3} and our
  fine-tune of it. \realphotocaption}
  \label{fig:supp_realphoto_dinov3}
\end{figure*}

\begin{figure*}[t]
  \centering
  \begin{subfigure}[t]{0.495\textwidth}
    \centering\includegraphics[width=\linewidth]{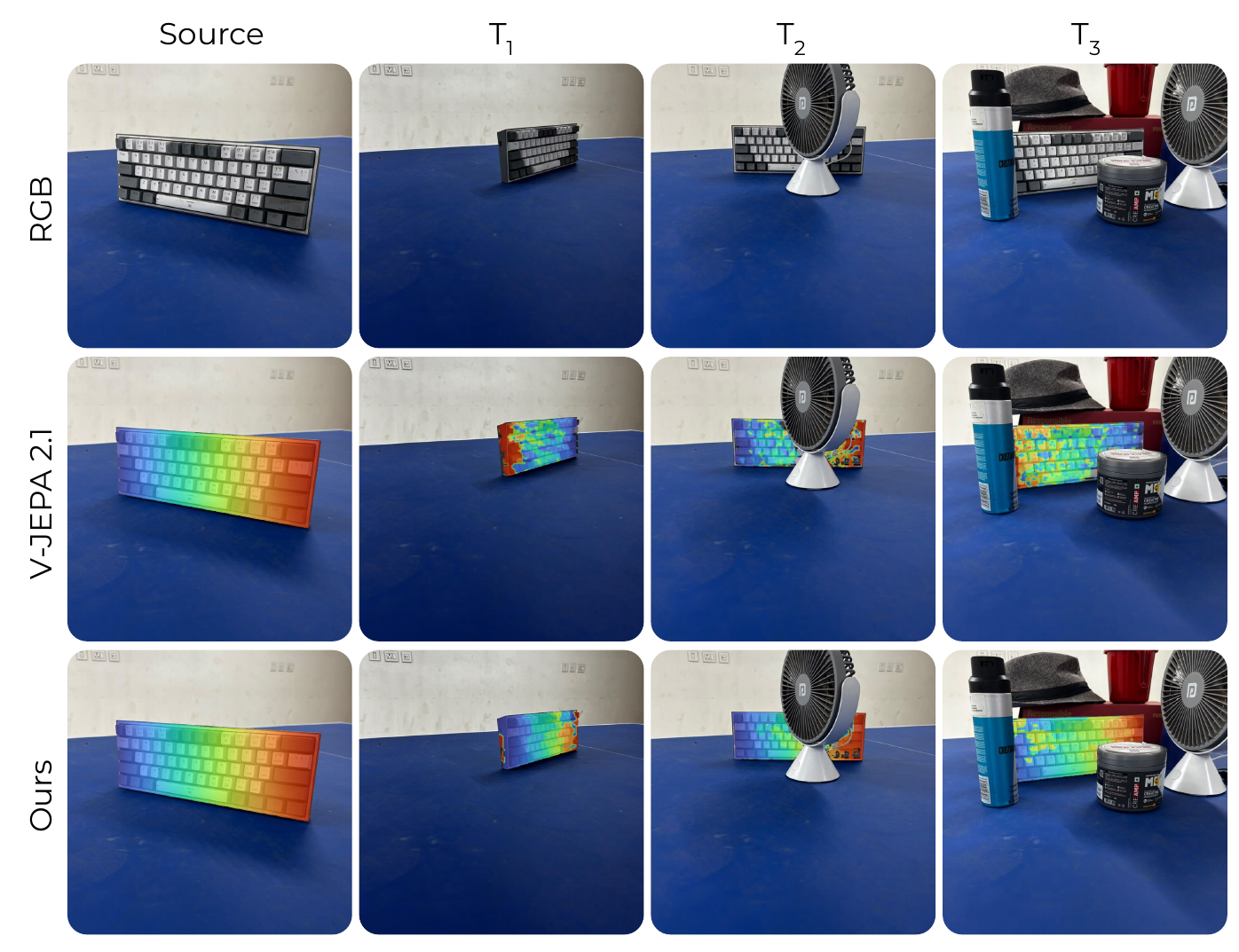}
    \caption{Keyboard}
  \end{subfigure}\hfill
  \begin{subfigure}[t]{0.495\textwidth}
    \centering\includegraphics[width=\linewidth]{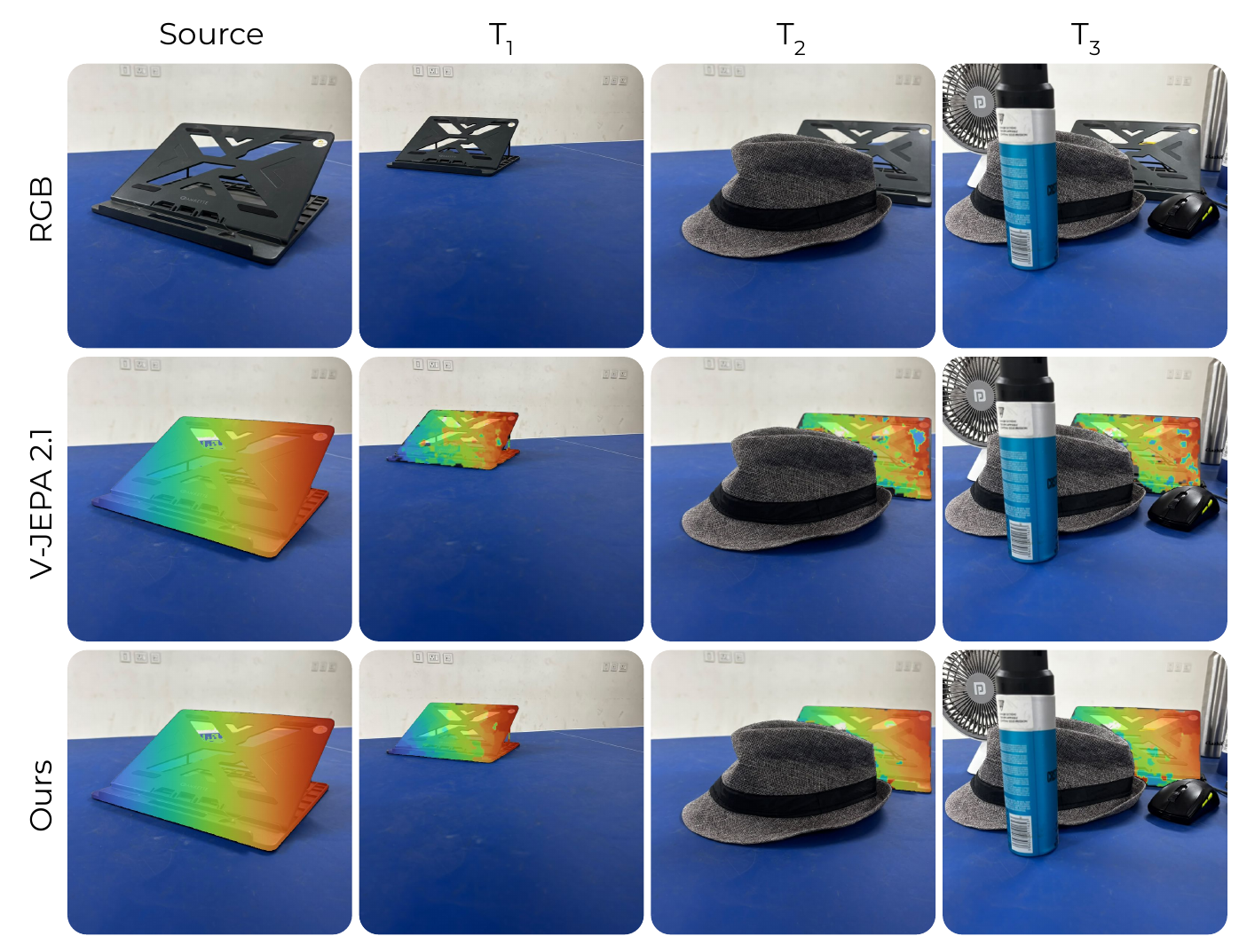}
    \caption{Laptop stand}
  \end{subfigure}
  \caption{\textbf{Real-photo correspondences, V-JEPA 2.1~\cite{vjepa21}.} Pretrained V-JEPA 2.1~\cite{vjepa21} and
  our fine-tune of it. \realphotocaption}
  \label{fig:supp_realphoto_vjepa}
\end{figure*}

\begin{figure*}[t]
  \centering
  \begin{subfigure}[t]{0.495\textwidth}
    \centering\includegraphics[width=\linewidth]{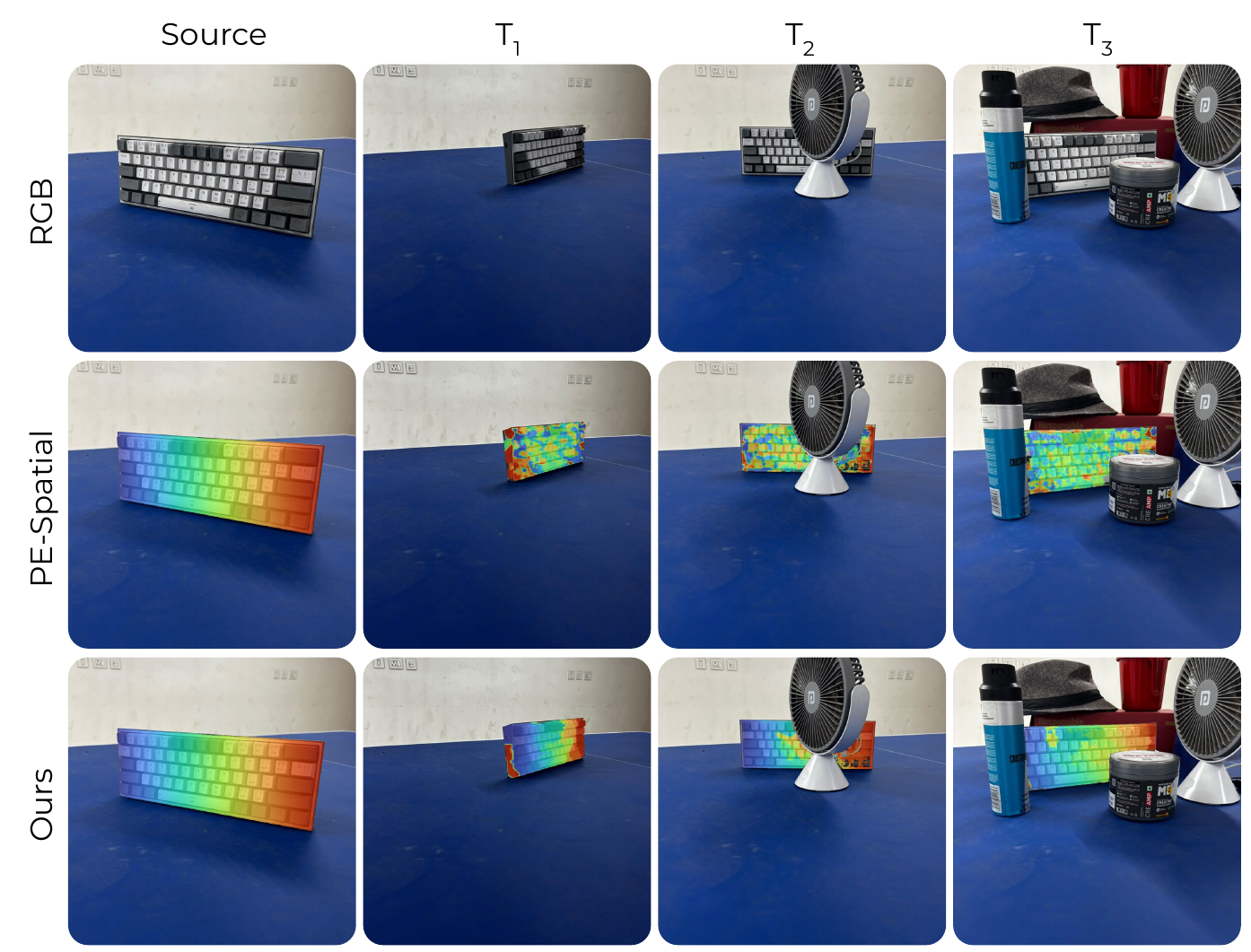}
    \caption{Keyboard}
  \end{subfigure}\hfill
  \begin{subfigure}[t]{0.495\textwidth}
    \centering\includegraphics[width=\linewidth]{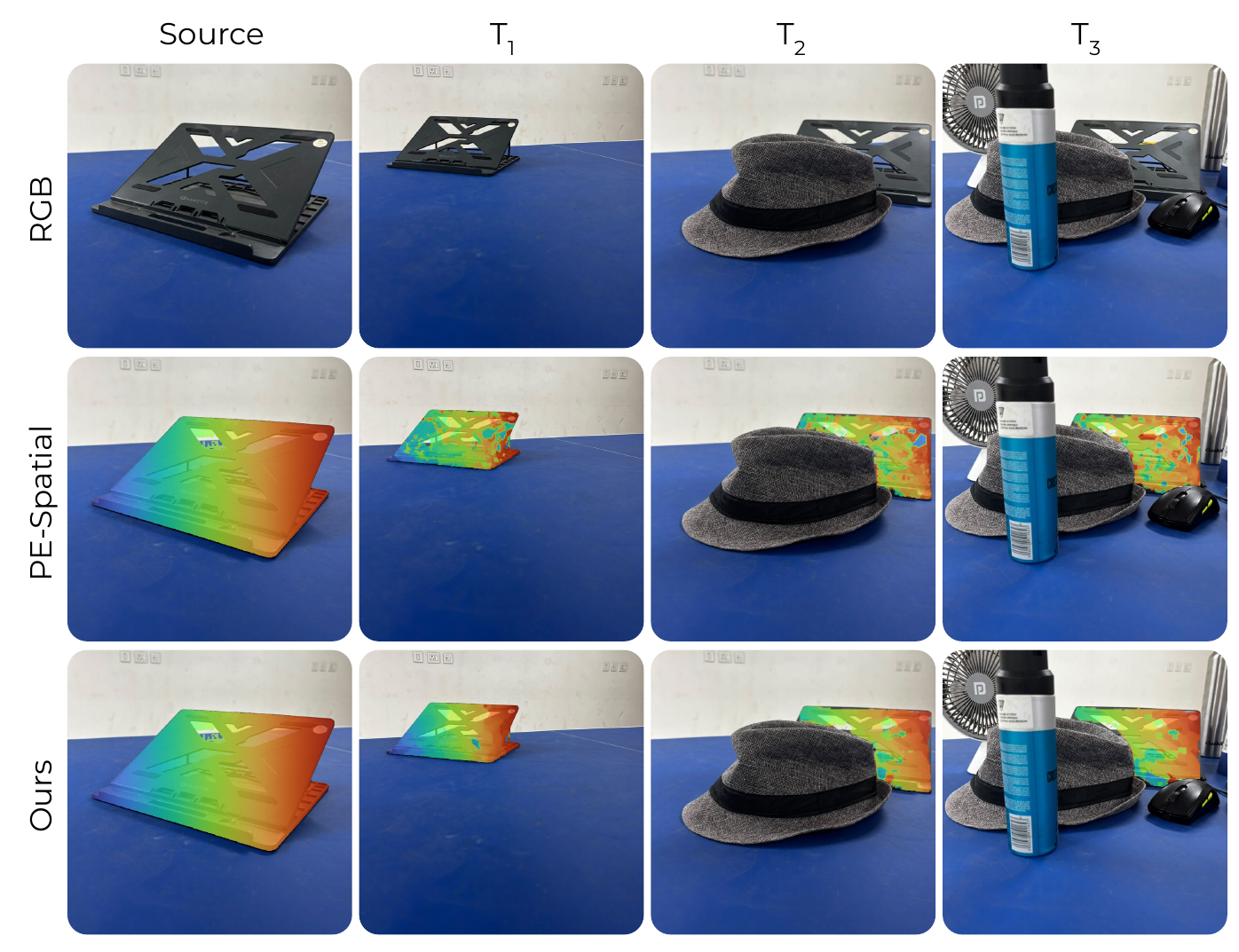}
    \caption{Laptop stand}
  \end{subfigure}
  \caption{\textbf{Real-photo correspondences, Perception Encoder (PE) - Spatial~\cite{bolya2025perceptionencoderbestvisual}.} Pretrained PE-Spatial~\cite{bolya2025perceptionencoderbestvisual} and
  our fine-tune of it. \realphotocaption}
  \label{fig:supp_realphoto_pe}
\end{figure*}

\Cref{fig:supp_realphoto_dinov2,fig:supp_realphoto_dinov3,fig:supp_realphoto_vjepa,fig:supp_realphoto_pe} repeat the
teaser visualization on new real photographs of two objects, a keyboard and a laptop stand, for every backbone. Each
object is photographed once as the source and then moved, partly hidden behind an occluder, and placed in clutter with an
occluder. Under position change, occlusion, and clutter, the colors of the pretrained backbones scatter, while ours keeps the
source's gradient across the targets.

\subsection{Downstream tasks}
\label{sec:supp-qual-downstream}
We show examples for the three downstream tasks in the main paper, comparing the pretrained backbones 3DCorrEnhance~\cite{multiviewfeatequivICLR25}, Splat-and-Distill~\cite{splatndistillICLR26}, and ours.
\begin{figure}[t]
  \centering
  \includegraphics[width=\linewidth]{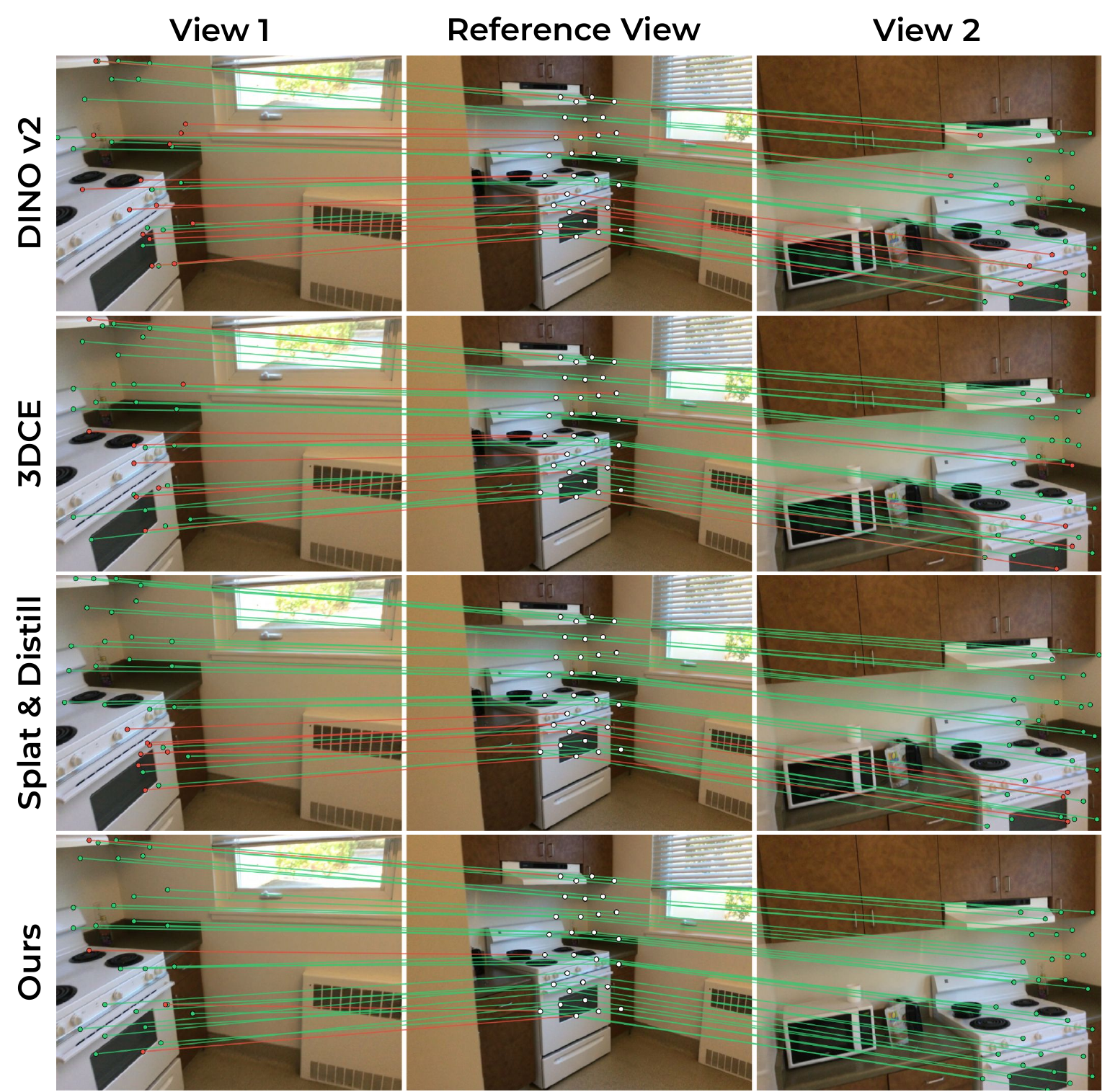}
  \caption{\textbf{Correspondence, DINOv2 family~\cite{dinov2}.} Pretrained DINOv2~\cite{dinov2}, 3DCE~\cite{multiviewfeatequivICLR25}, Splat \& Distill~\cite{splatndistillICLR26}, and ours
  (all built on DINOv2~\cite{dinov2} ViT-B/14). Query points (white) in the reference view of a ScanNet~\cite{dai2017scannetrichlyannotated3dreconstructions} scene are matched to their
  most similar feature in Views~1 and~2; green matches lie within 10\,px of the ground truth, red ones do not.
  65\%, 80\%, 83\% and 93\% of the matches are correct.}
  \label{fig:supp_corr_dinov2}
\end{figure}

\begin{figure}[t]
  \centering
  \includegraphics[width=\linewidth]{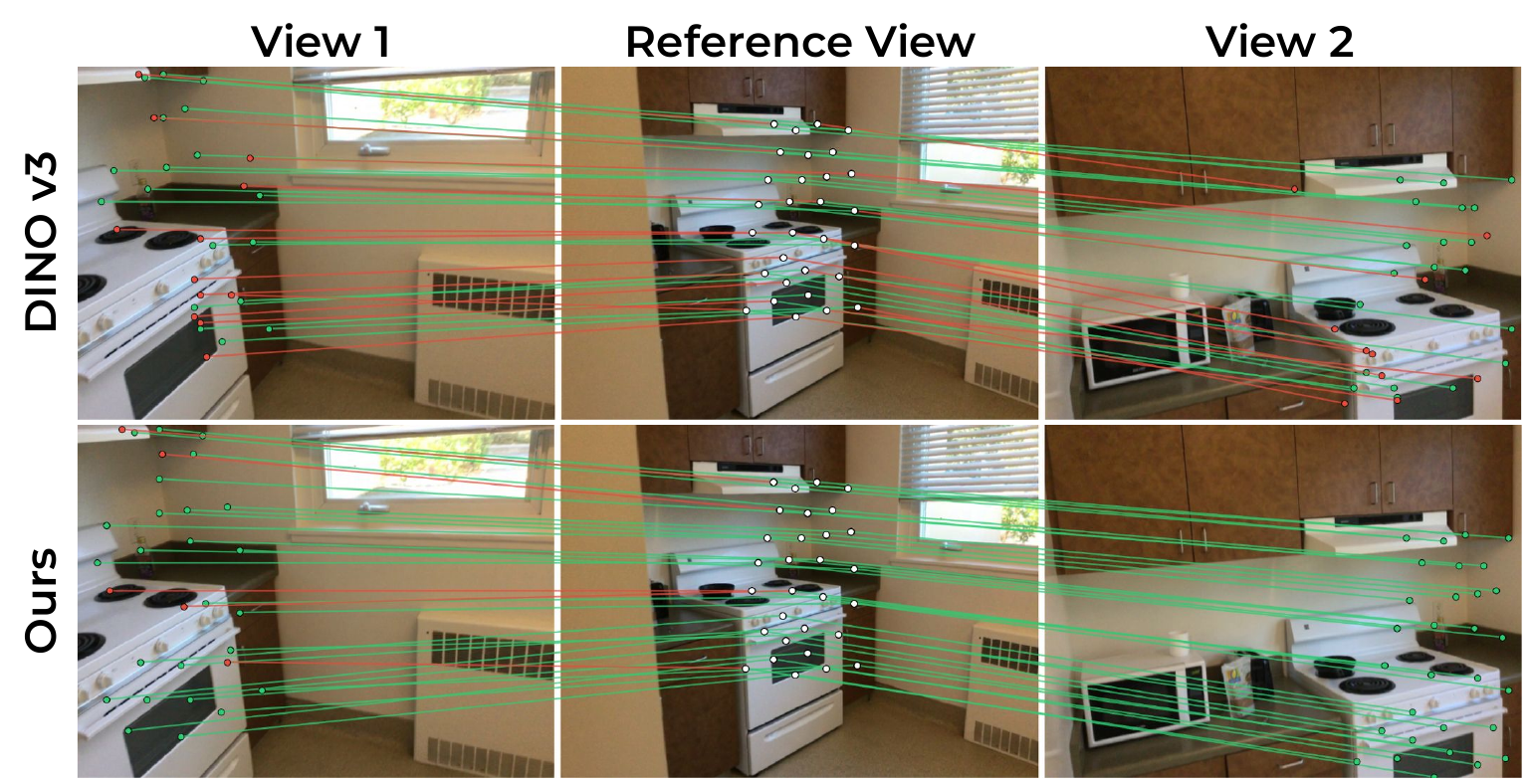}
  \caption{\textbf{Correspondence, DINOv3~\cite{dinov3}.} Pretrained DINOv3~\cite{dinov3} and ours, as in
  \cref{fig:supp_corr_dinov2}; 63\% and 92\% of the matches are correct.}
  \label{fig:supp_corr_dinov3}
\end{figure}

\begin{figure}[t]
  \centering
  \includegraphics[width=\linewidth]{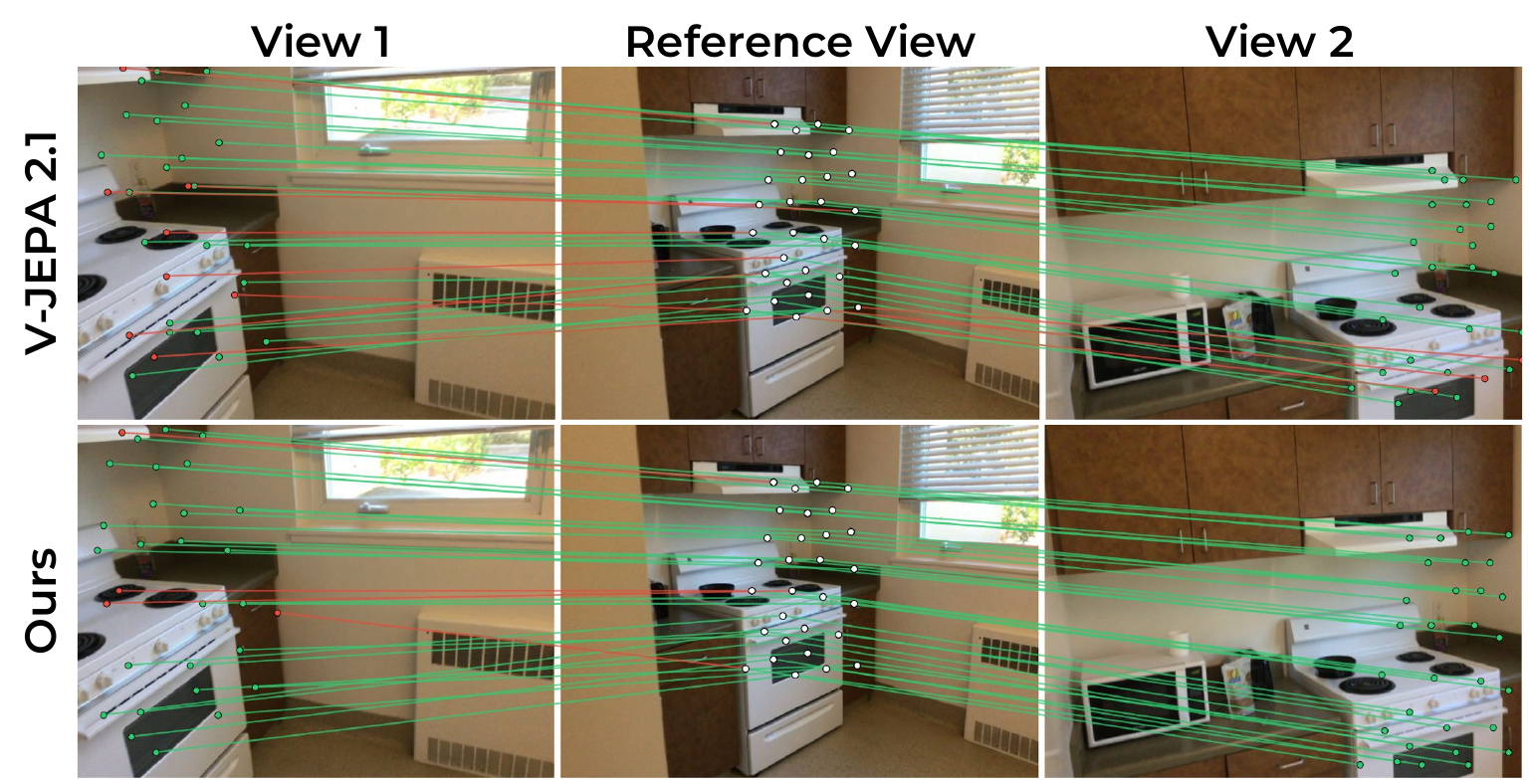}
  \caption{\textbf{Correspondence, V-JEPA 2.1~\cite{vjepa21}.} Pretrained V-JEPA 2.1~\cite{vjepa21} and ours, as in
  \cref{fig:supp_corr_dinov2}; 82\% and 93\% of the matches are correct.}
  \label{fig:supp_corr_vjepa}
\end{figure}

\begin{figure}[t]
  \centering
  \includegraphics[width=\linewidth]{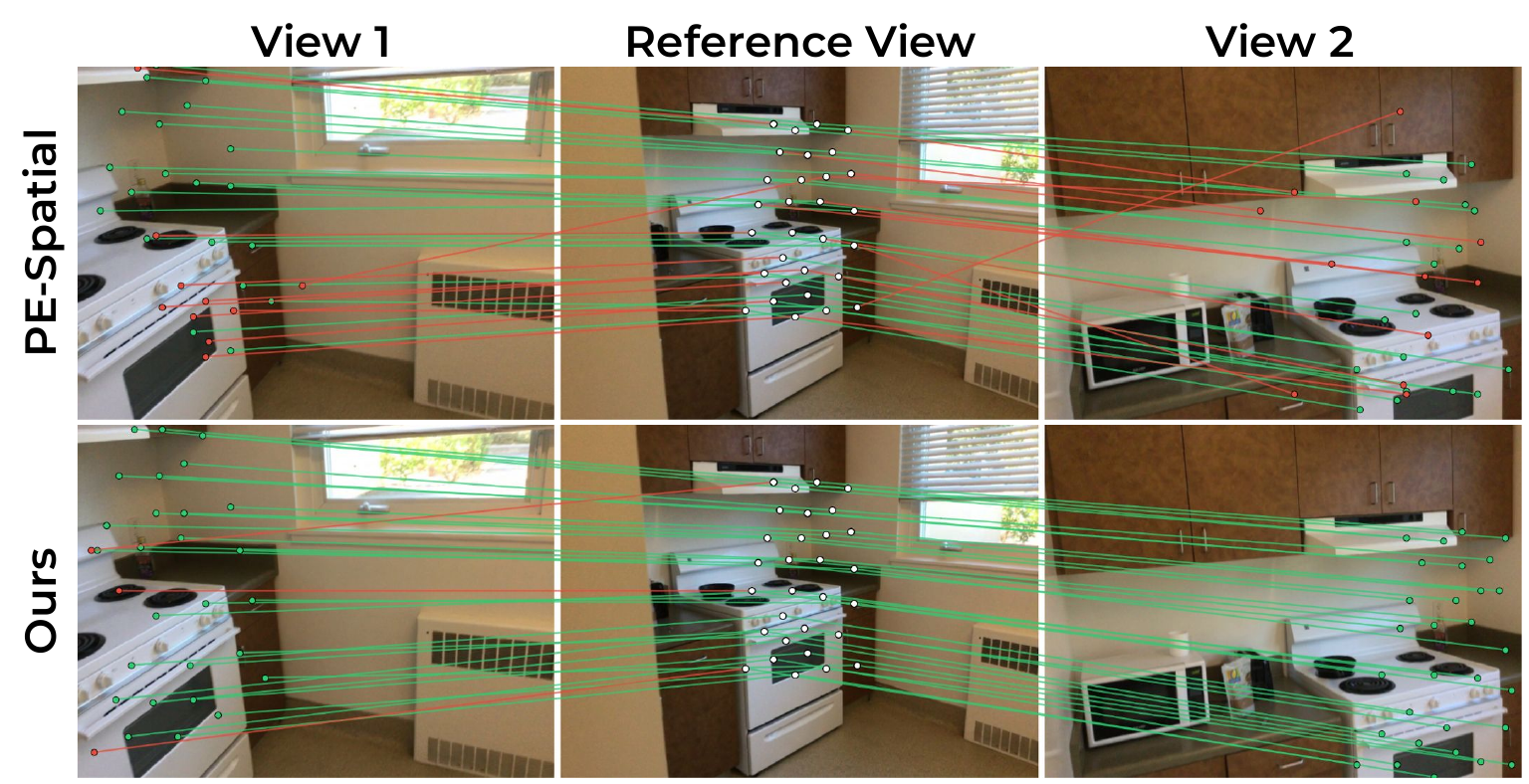}
  \caption{\textbf{Correspondence, Perception Encoder (PE) - Spatial~\cite{bolya2025perceptionencoderbestvisual}.} Pretrained
  PE-Spatial~\cite{bolya2025perceptionencoderbestvisual} and ours, as in \cref{fig:supp_corr_dinov2}; 63\% and 95\%
  of the matches are correct.}
  \label{fig:supp_corr_pe}
\end{figure}

\begin{figure}[t]
  \centering
  \includegraphics[width=\linewidth]{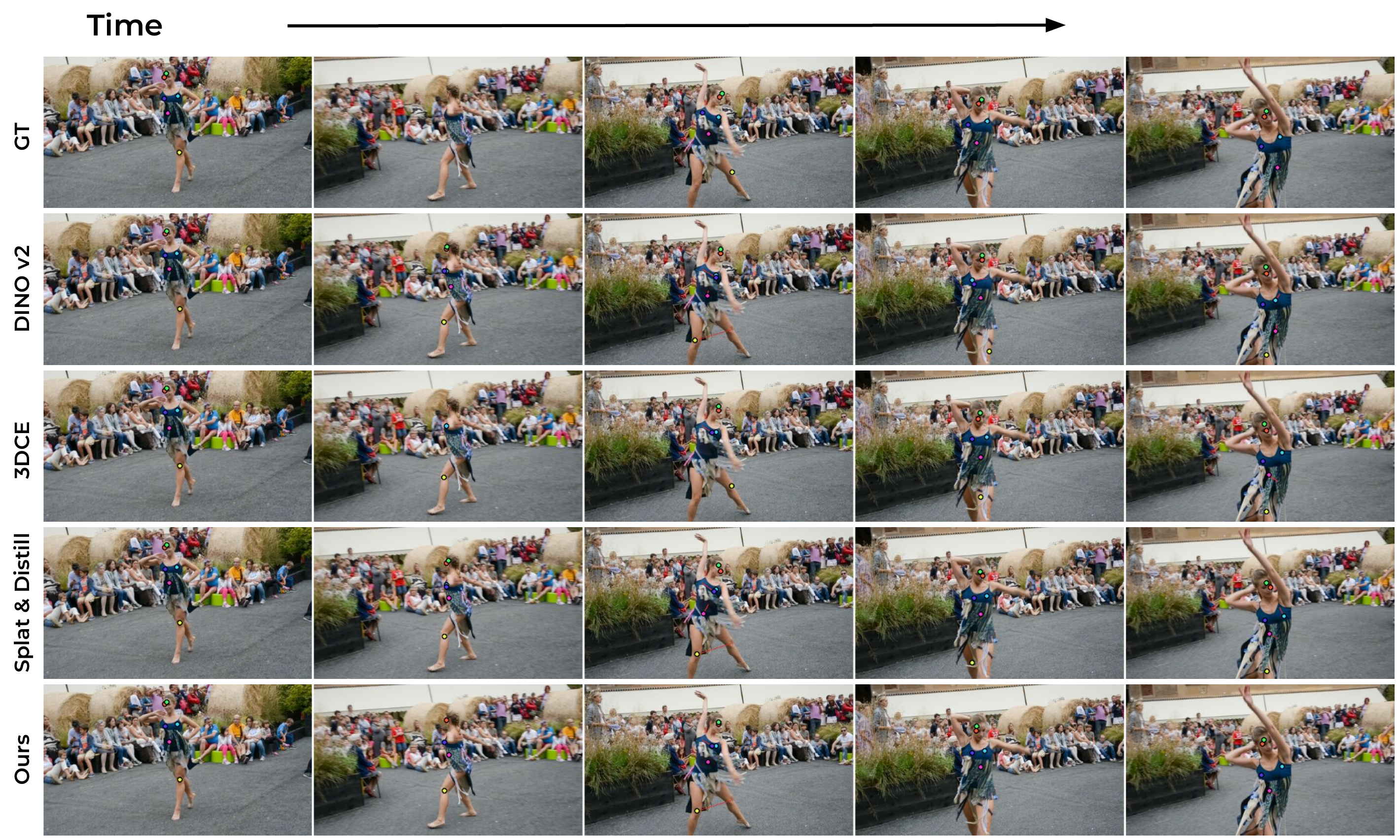}
  \caption{\textbf{Point tracking, DINOv2~\cite{dinov2} family.} Points on a dancer in a TAP-Vid DAVIS~\cite{doersch2023tapvidbenchmarktrackingpoint, ponttuset20182017davischallengevideo} video are
  queried in the first frame and tracked over time (GT: ground truth); a red line joins a prediction that is more
  than 8\,px from its true position. The points are tracked correctly in 42\% (DINOv2~\cite{dinov2}), 49\% (3DCE~\cite{multiviewfeatequivICLR25}), 40\%
  (Splat \& Distill~\cite{splatndistillICLR26}) and 51\% (ours) of the frames in which they are visible.}
  \label{fig:supp_track_dinov2}
\end{figure}

\begin{figure}[t]
  \centering
  \includegraphics[width=\linewidth]{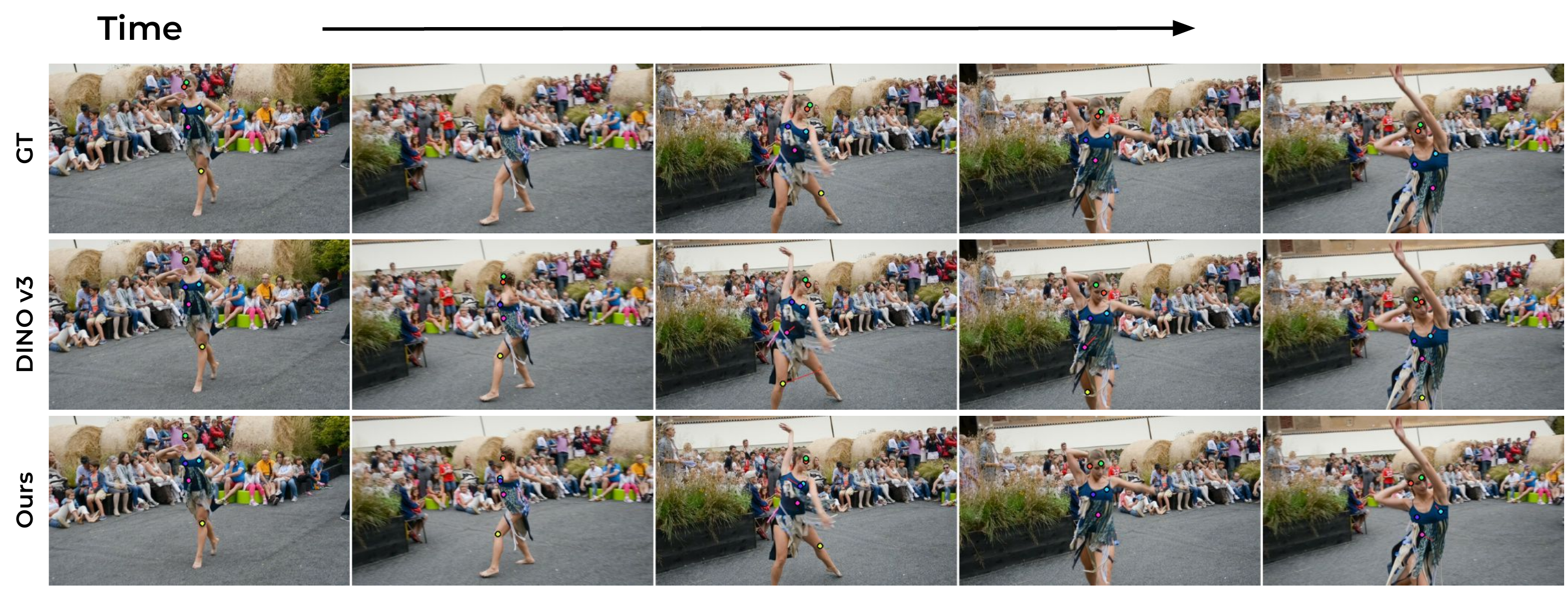}
  \caption{\textbf{Point tracking, DINOv3~\cite{dinov3}.} Same video and visualization as
  \cref{fig:supp_track_dinov2}; tracked correctly in 40\% (pretrained) and 50\% (ours) of the visible frames.}
  \label{fig:supp_track_dinov3}
\end{figure}

\begin{figure}[t]
  \centering
  \includegraphics[width=\linewidth]{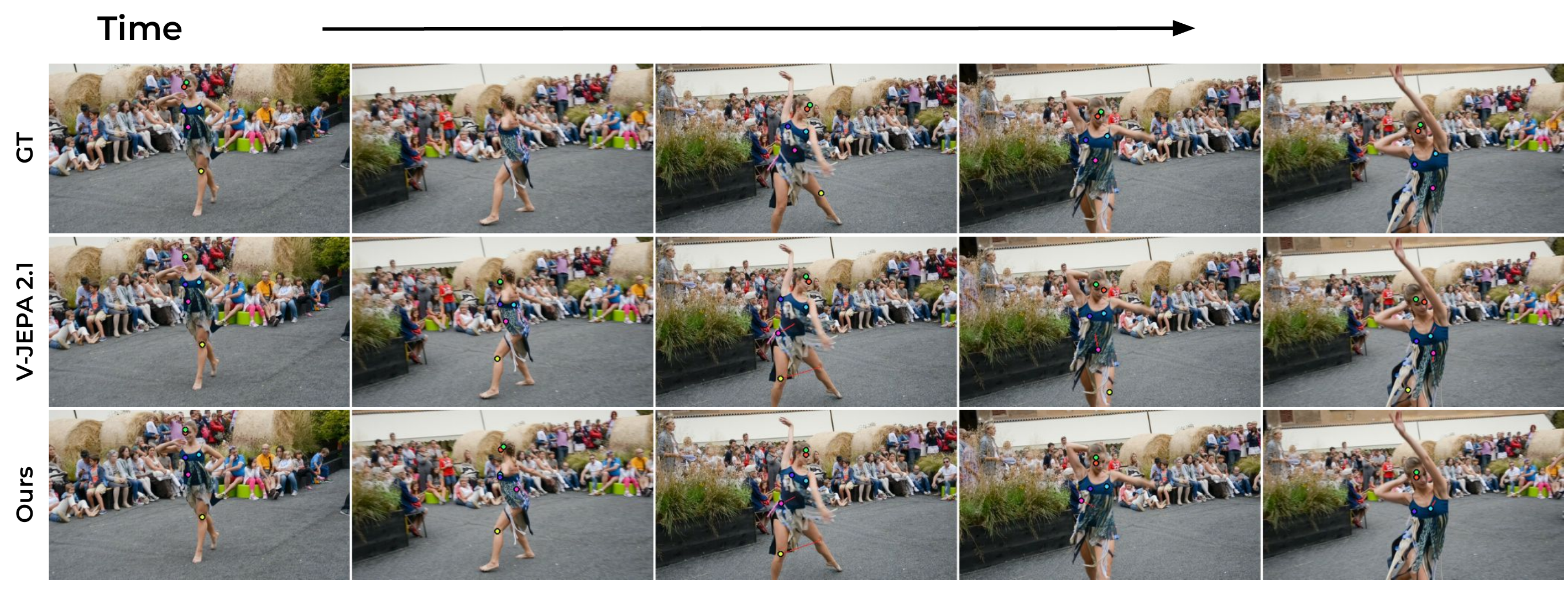}
  \caption{\textbf{Point tracking, V-JEPA 2.1~\cite{vjepa21}.} Same video and visualization as
  \cref{fig:supp_track_dinov2}; tracked correctly in 38\% (pretrained) and 47\% (ours) of the visible frames.}
  \label{fig:supp_track_vjepa}
\end{figure}

\begin{figure}[t]
  \centering
  \includegraphics[width=\linewidth]{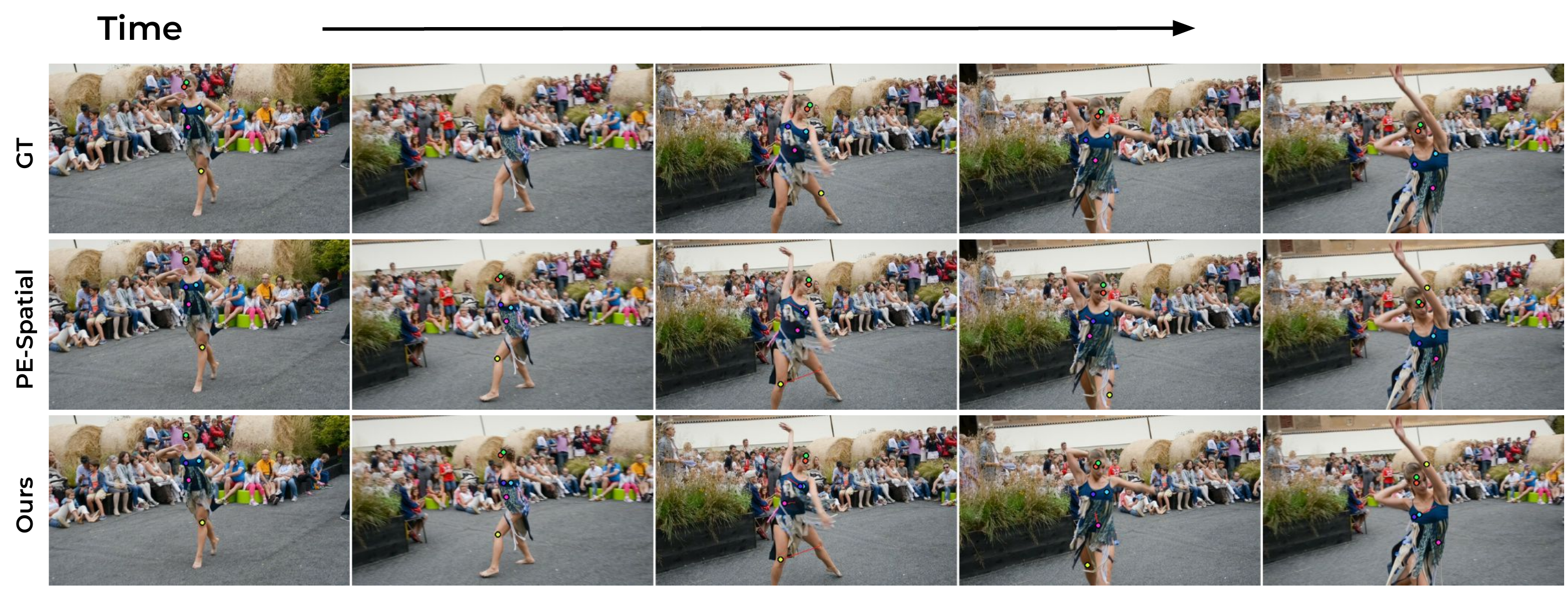}
  \caption{\textbf{Point tracking, Perception Encoder (PE) - Spatial~\cite{bolya2025perceptionencoderbestvisual}.}
  Same video and visualisation as \cref{fig:supp_track_dinov2}; tracked correctly in 41\% (pretrained) and 47\%
  (ours) of the visible frames.}
  \label{fig:supp_track_pe}
\end{figure}

\begin{figure}[t]
  \centering
  \includegraphics[width=\linewidth]{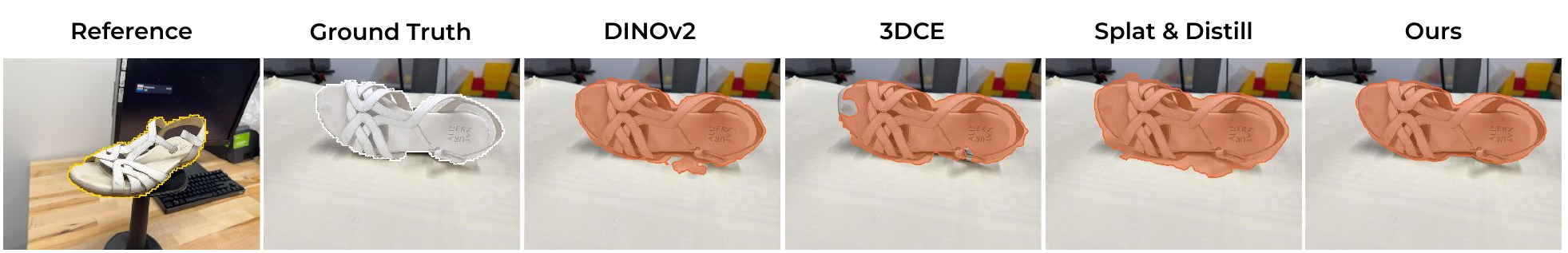}
  \caption{\textbf{Personalized segmentation, DINOv2~\cite{dinov2} family.} The object outlined in the reference
  shot is segmented in a PODS~\cite{sundaram2025personalized} test image; white: ground truth, orange: predicted mask. Mask IoU: 0.85 (DINOv2~\cite{dinov2}), 0.83
  (3DCE~\cite{multiviewfeatequivICLR25}), 0.76 (Splat \& Distill~\cite{splatndistillICLR26}) and 0.89 (ours). Note that while 3DCE achieves a comparable mask IoU on this isolated example (0.83), its PODS mAP across all 1,200 test images is 0.77 (vs.\ 10.8 for DINOv2): pushing features apart within an object degrades the pooled similarity score used to rank detections across the dataset.}
  \label{fig:supp_seg_dinov2}
\end{figure}

\begin{figure}[t]
  \centering
  \includegraphics[width=\linewidth]{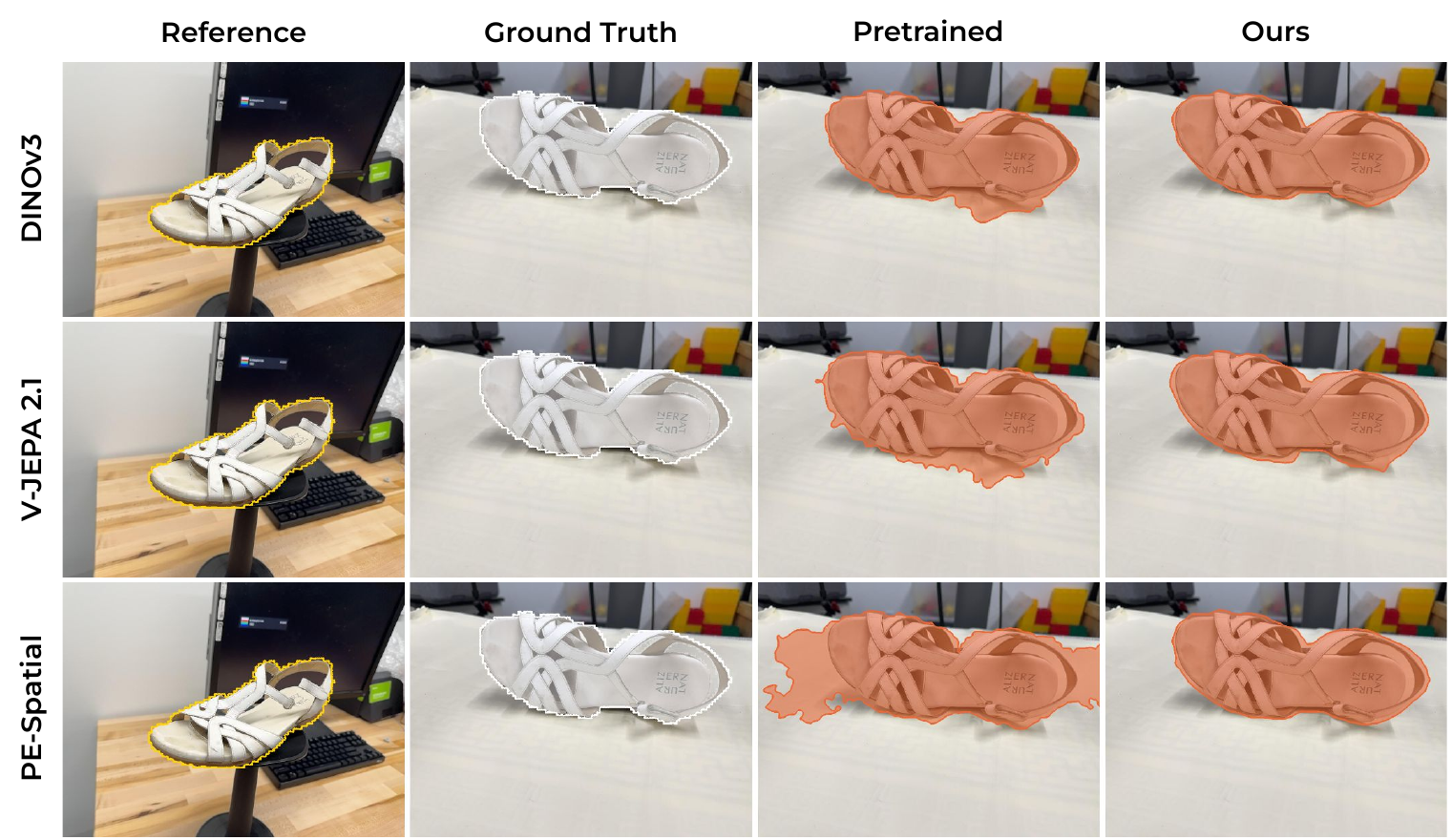}
  \caption{\textbf{Personalized segmentation, DINOv3~\cite{dinov3}, V-JEPA 2.1~\cite{vjepa21} and Perception
  Encoder (PE) - Spatial~\cite{bolya2025perceptionencoderbestvisual}.} Same example as \cref{fig:supp_seg_dinov2},
  one backbone per row. The pretrained masks spill onto the table, while ours stay on the sandal (mask IoU 0.84
  $\to$ 0.90, 0.80 $\to$ 0.86 and 0.66 $\to$ 0.88).}
  \label{fig:supp_seg_nondinov2}
\end{figure}

\section{Benchmark and Dataset Details}
\label{sec:supp-data}

\subsection{Dataset generation}
\label{sec:supp-data-gen}
\begin{figure*}[t]
  \centering
  \includegraphics[width=\linewidth]{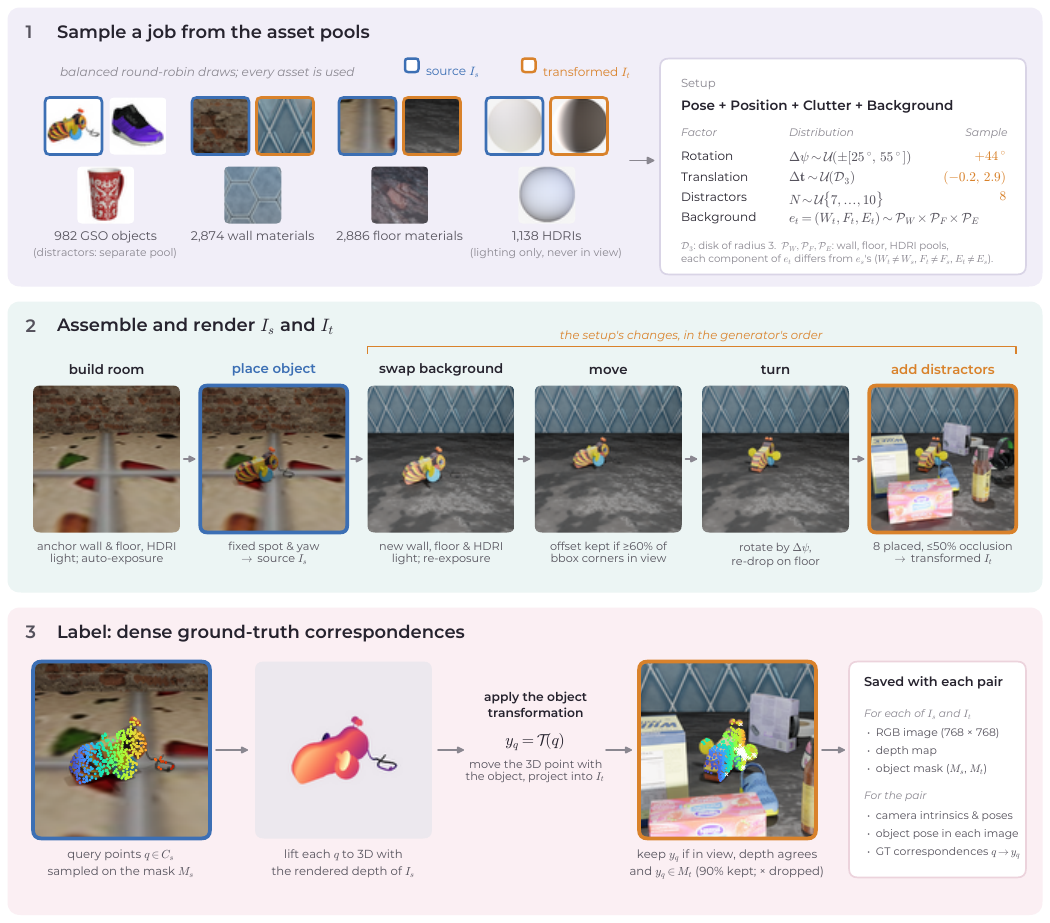}
  \caption{\textbf{Dataset generation pipeline.} Each pair is generated from a scene assembled using three asset pools: one of 982 Google Scanned Objects (GSOs)~\cite{gsod} as the primary object, physically based wall and floor materials (approximately 2,900 each), and one of 1,154 HDRI environment maps for illumination~\cite{yin2026tdfixer}. The source image $I_s$ is rendered first, followed by a setup change (a single transformation or a combination of transformations), after which the target image $I_t$ is rendered from the same scene using Blender Cycles~\cite{denninger2019blenderproc} at $768{\times}768$\,px. Each pair stores the RGB images, depth maps, instance segmentation masks, object poses, camera parameters, and dense ground-truth correspondences for the primary object, along with a visibility flag for each correspondence. The resulting 100,000 pairs (14,000 per single transformation and 10,000 per transformation combination) are split by object identity: 834 objects (84,924 pairs) are used for training, while 148 unseen objects (15,076 pairs) are reserved for the held-out \benchmark{}.}
  \label{fig:data-curation}
\end{figure*}

\Cref{fig:data-curation} summarises how \benchmark{} pairs are generated. Each pair consists of a source image and a target image rendered from the same scene after one setup change: one of five single transformations (background, position, pose, occlusion, clutter) or one of three combinations. Every pair stores the RGB images, depth, instance segmentation, object poses, camera parameters, and dense ground-truth correspondences with visibility.

\subsection{Benchmark metrics}
\label{sec:supp-metrics}
\begin{figure*}[t]
  \centering
  \includegraphics[width=\linewidth]{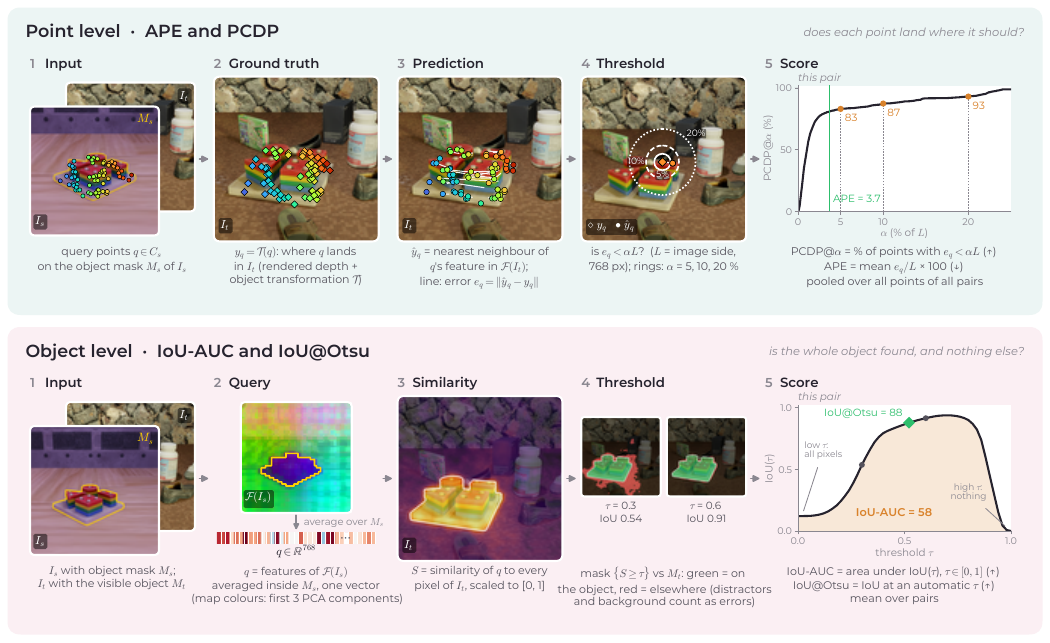}
  \caption{\textbf{Evaluation metrics.} \textbf{Point level:} Source keypoints are matched to their nearest neighbors in
  the target feature map; APE is the mean error as a percentage of the image size and PCDP the fraction of points within a
  threshold. \textbf{Object level:} the source object's features are averaged into one query vector $q$, its similarity
  map over the target is thresholded at every level $\tau$, and IoU-AUC is the area under the IoU curve against the
  visible target mask.}
  \label{fig:metric-visuals}
\end{figure*}

\Cref{fig:metric-visuals} illustrates the two metric families. At the point level, every ground-truth keypoint of the source image is matched to its nearest neighbor in the target feature map; APE is the mean distance to the true location as a percentage of the image size, and PCDP is the fraction of points within a threshold. At the object level, the source object's patch features are averaged into one query vector, compared with every target patch, and the normalized similarity map is thresholded at every level $\tau$; IoU-AUC is the area under the resulting IoU curve against the visible target mask. The curve is unimodal rather than monotonic, since a low threshold keeps every pixel and a high one keeps none. Distractors and occluders count as false positives.

\section{Training Details and Clarifications}
\label{sec:supp-method}

\subsection{End-to-end training pipeline}
\label{sec:supp-training}
Each training step uses 64 pairs, for 3,075 steps; images are rendered at 768\,px and fed at 756\,px for patch size 14. The source and target images receive independent random crops (scale $\mathcal{U}[0.5, 1]$) and photometric augmentation. An EMA copy of the student (momentum $0.996 \to 0.9995$) encodes the source image and serves as the teacher; the student encodes the target image. $\mathcal{L}_\text{local}$ queries visible object and static-scene pixels of the target and builds soft targets over the teacher's whole source grid from 3D distances (same class only, within one patch footprint); queries without a visible counterpart in the source are dropped, and under a background change the scene is used only for negatives. $\mathcal{L}_\text{fg}$ and $\mathcal{L}_\text{id}$ (one prototype per training object) act at the object level, and $\mathcal{L}_\text{sim}$ anchors the student's patch similarities to the frozen backbone's with weight $w = 1 - \exp((s_\text{frozen} - 1)/\tau)$ and $\lambda_s = 30$. The adapter is LoRA~\cite{hu2021loralowrankadaptationlarge} of rank 96 on all attention projections plus a zero-initialized $3{\times}3$ residual convolution.

\section{Evaluation Protocols and Fairness}
\label{sec:supp-eval}
\begin{figure*}[t]
  \centering
  \includegraphics[width=\linewidth]{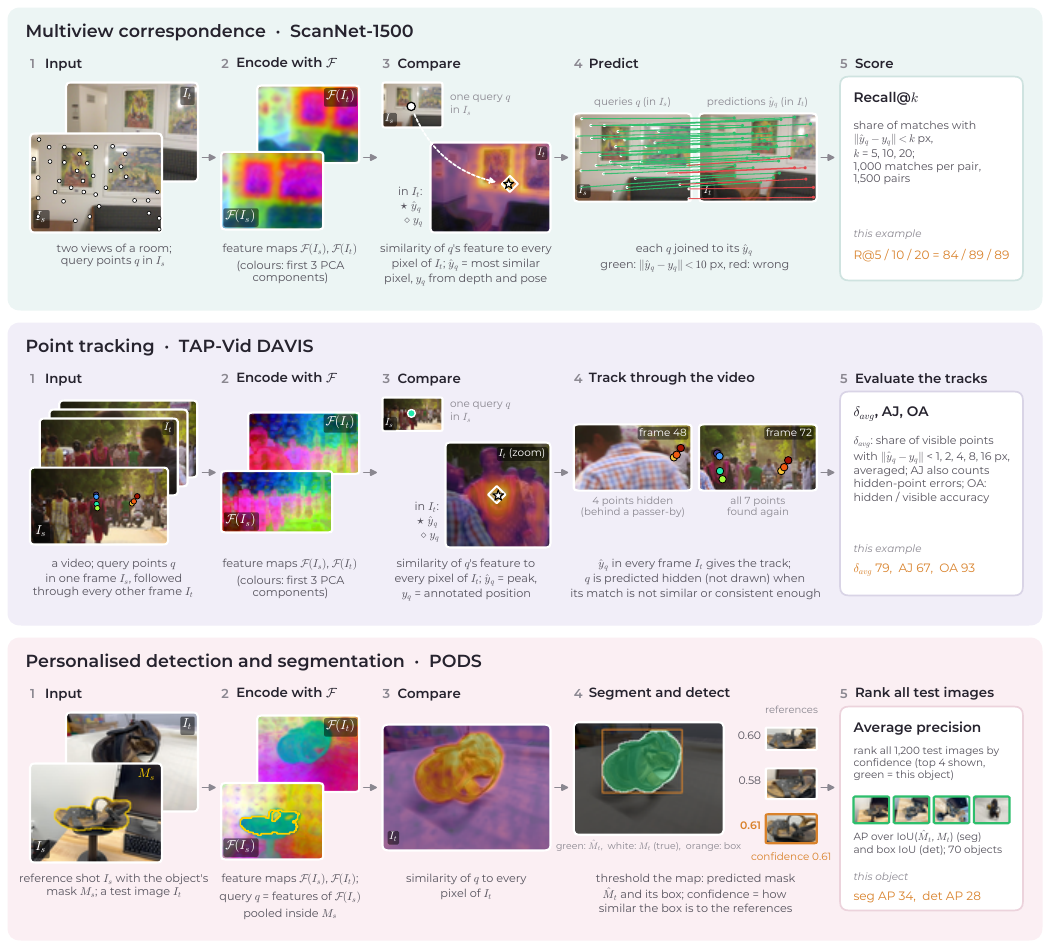}
  \caption{\textbf{Downstream evaluation protocols.} Each task follows an established evaluation protocol and uses the authors' publicly released implementation, with only $\mathcal{F}$ varied across the rows of our tables. \textbf{Top:} ScanNet-1500~\cite{dai2017scannetrichlyannotated3dreconstructions} multiview correspondence (Splat-and-Distill~\cite{splatndistillICLR26} protocol), evaluated using the recall of nearest-neighbor matches within 5, 10, and 20\,px of the ground truth. \textbf{Middle:} TAP-Vid DAVIS~\cite{doersch2023tapvidbenchmarktrackingpoint, ponttuset20182017davischallengevideo} point tracking (3DCorrEnhance~\cite{multiviewfeatequivICLR25} protocol), where query points are tracked across video frames and predicted as occluded when their matches are deemed unreliable; evaluated using $\delta_{\text{avg}}$, average Jaccard (AJ), and occlusion accuracy. \textbf{Bottom:} PODS personalized segmentation and detection~\cite{sundaram2025personalized}, where a pooled object feature $q$ generates a similarity map that is thresholded to obtain a mask and bounding box for each test image; all 1,200 test images are ranked to compute average precision. Feature maps are visualized using their first three principal components, and all intermediate outputs and per-example scores shown are produced by our model (DINOv2~\cite{dinov2}).}
  \label{fig:supp-protocols}
\end{figure*}

\vspace{-1.5pt}
Every downstream task follows a published protocol and runs using the authors' released code (\cref{fig:supp-protocols}); only the feature extractor changes. The input resolution is fixed by each protocol and is the same for every model; every model is read with the same feature rule, and every evaluation run is deterministic given a trained checkpoint.

\section{Limitations and Discussion}
\label{sec:supp-limits}
Our formulation focuses on object-centric tasks and thus defines evaluation metrics relevant to the equivariance of object-focused features. It does not consider the effect of inter-object interactions on the representations, which might be of interest for some downstream tasks. Further, our dataset construction and benchmark focus on rigid object transformations and do not consider non-rigid transformations such as articulated objects or objects that can deform over time, such as human poses. Both directions are important, and our work can serve as a guiding framework for exploration. 

\begin{figure*}[p]
  \centering
  \includegraphics[width=\textwidth,height=0.88\textheight,keepaspectratio]{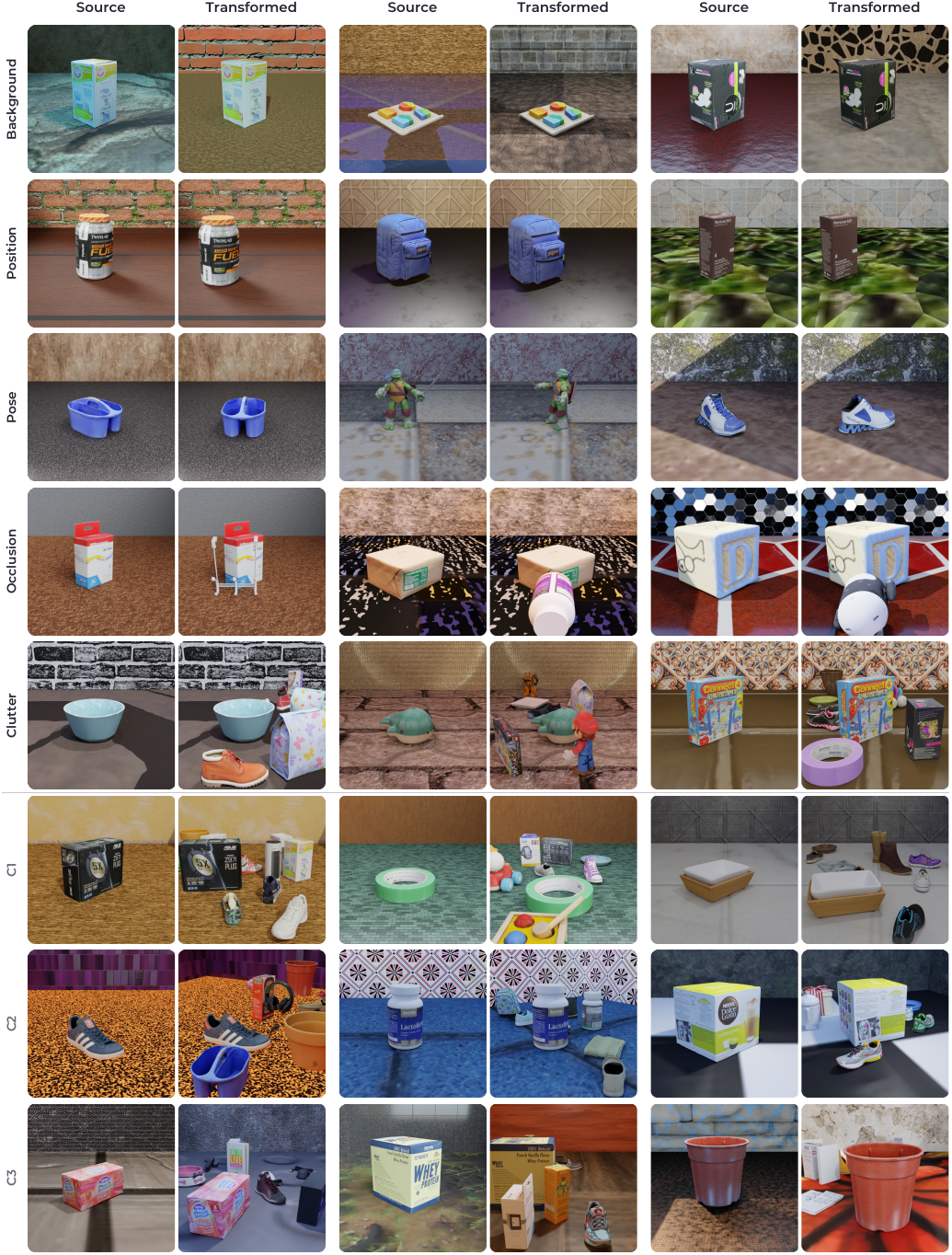}
  \caption{\textbf{Samples from \benchmark{}.} Each row shows three source images $I_s$ with their transformed images $I_t$ for one transformation. \textbf{Background}: new wall, floor, and lighting. \textbf{Position}: the object is moved across the floor. \textbf{Pose}: the object is rotated by 30--75$^\circ$. \textbf{Occlusion}: an occluder hides 20--70\% of the object. \textbf{Clutter}: 7--10 distractor objects are added. The combinations stack several changes: \textbf{C1} = position + pose + clutter, \textbf{C2} = C1 + a change of camera viewpoint, and \textbf{C3} = C1 + background. Each pair shows a different Google Scanned Objects~\cite{gsod} model; pairs were chosen at random from those in which the object is clearly visible and well-lit.}
  \label{fig:dataset-samples}
\end{figure*}

\begin{figure*}[p]
  \centering
  \includegraphics[width=\textwidth,height=0.88\textheight,keepaspectratio]{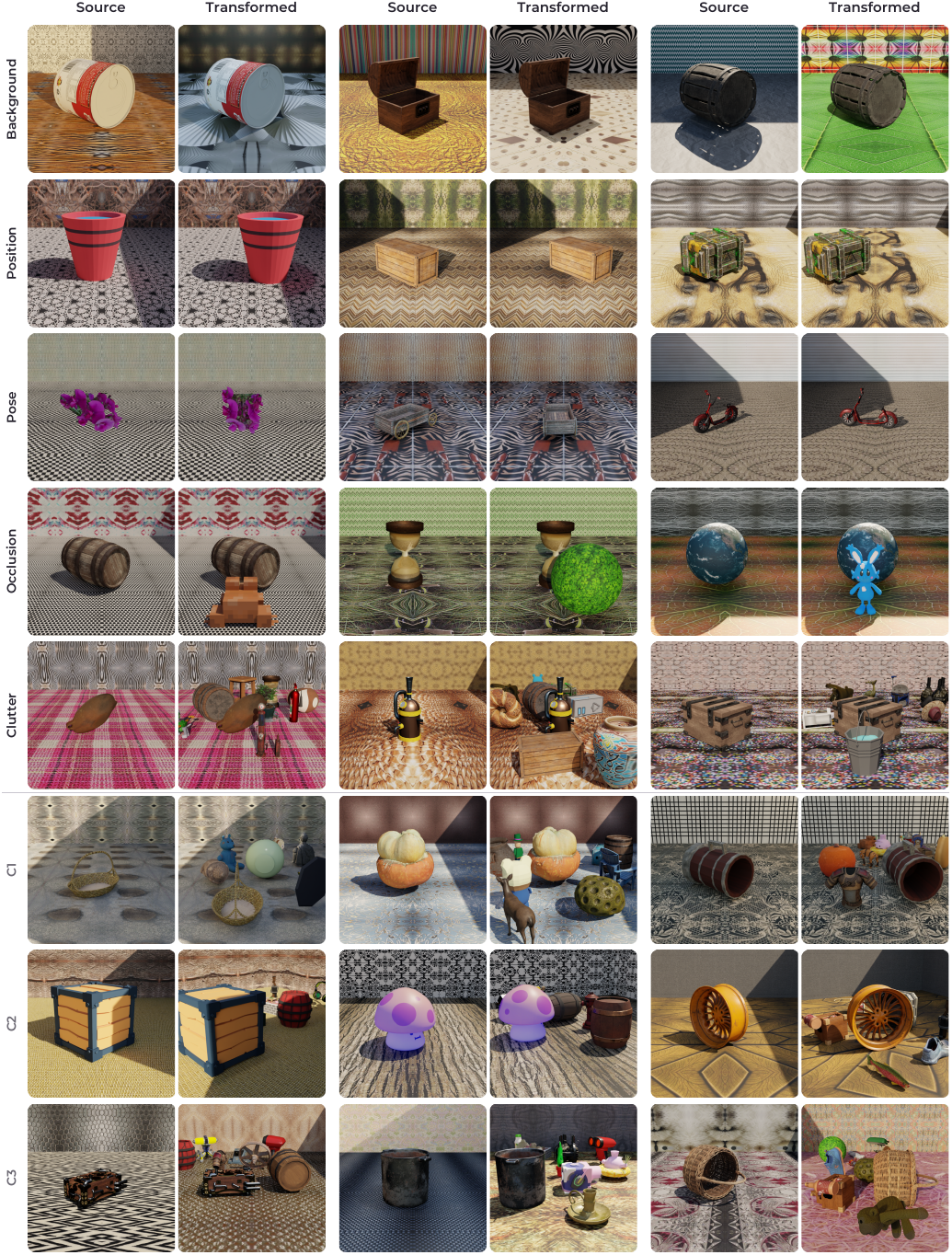}
  \caption{\textbf{Samples from the out-of-distribution set.} Same layout and transformations as
  \cref{fig:dataset-samples}, rendered with the same generator but with none of the training assets: objects from Objaverse-XL~\cite{deitke2023objaversexluniverse10m3d} instead of Google Scanned Objects~\cite{gsod}, walls and floors textured with photographs from the Describable Textures Dataset~\cite{cimpoi2013describingtextureswild} instead of PBR materials, and a procedural sky instead of HDRI environment maps~\cite{yin2026tdfixer}. Each pair shows a different object; pairs were chosen at random from those whose objects are clearly visible and well-lit.}
  \label{fig:ood-samples}
\end{figure*} 
{
    \small
    \bibliographystyle{ieeenat_fullname}
    \bibliography{main}

@String(CVPR= {IEEE Conf. Comput. Vis. Pattern Recog.})

@String(ECCV= {Eur. Conf. Comput. Vis.})

@String(CVPR  = {CVPR})

@String(ECCV  = {ECCV})

@misc{ijepa,
      title={Self-Supervised Learning from Images with a Joint-Embedding Predictive Architecture}, 
      author={Mahmoud Assran and Quentin Duval and Ishan Misra and Piotr Bojanowski and Pascal Vincent and Michael Rabbat and Yann LeCun and Nicolas Ballas},
      year={2023},
      eprint={2301.08243},
      archivePrefix={arXiv},
      primaryClass={cs.CV},
      url={https://arxiv.org/abs/2301.08243}, 
}

@misc{dino,
      title={Emerging Properties in Self-Supervised Vision Transformers}, 
      author={Mathilde Caron and Hugo Touvron and Ishan Misra and Hervé Jégou and Julien Mairal and Piotr Bojanowski and Armand Joulin},
      year={2021},
      eprint={2104.14294},
      archivePrefix={arXiv},
      primaryClass={cs.CV},
      url={https://arxiv.org/abs/2104.14294}, 
}

@misc{vjepa,
      title={Revisiting Feature Prediction for Learning Visual Representations from Video}, 
      author={Adrien Bardes and Quentin Garrido and Jean Ponce and Xinlei Chen and Michael Rabbat and Yann LeCun and Mahmoud Assran and Nicolas Ballas},
      year={2024},
      eprint={2404.08471},
      archivePrefix={arXiv},
      primaryClass={cs.CV},
      url={https://arxiv.org/abs/2404.08471}, 
}

@article{dinov2,
  TITLE = {{DINOv2: Learning Robust Visual Features without Supervision}},
  AUTHOR = {Oquab, Maxime and Darcet, Timoth{\'e}e and Moutakanni, Th{\'e}o and Vo, Huy and Szafraniec, Marc and Khalidov, Vasil and Fernandez, Pierre and Haziza, Daniel and Massa, Francisco and El-Nouby, Alaaeldin and Assran, Mahmoud and Ballas, Nicolas and Galuba, Wojciech and Howes, Russell and Huang, Po-Yao and Li, Shang-Wen and Misra, Ishan and Rabbat, Michael and Sharma, Vasu and Synnaeve, Gabriel and Xu, Hu and Jegou, Herv{\'e} and Mairal, Julien and Labatut, Patrick and Joulin, Armand and Bojanowski, Piotr},
  URL = {https://hal.science/hal-04376640},
  JOURNAL = {{Transactions on Machine Learning Research }},
  PUBLISHER = {{[Amherst Massachusetts]: OpenReview.net, 2022}},
  PAGES = {1-31},
  YEAR = {2024},
  MONTH = Jan,
  DOI = {10.48550/arxiv.2304.07193},
  HAL_ID = {hal-04376640},
  HAL_VERSION = {v1},
}

@article{dinov3,
title={{DINO}v3},
author={Oriane Sim{\'e}oni and Huy V. Vo and Maximilian Seitzer and Federico Baldassarre and Maxime Oquab and Cijo Jose and Vasil Khalidov and Marc Szafraniec and Seung Eun Yi and Michael Ramamonjisoa and Francisco Massa and Daniel HAZIZA and Luca Wehrstedt and Jianyuan Wang and Timoth{\'e}e Darcet and Th{\'e}o Moutakanni and Leonel Sentana and Claire Roberts and Andrea Vedaldi and Jamie Tolan and John Brandt and Camille Couprie and Julien Mairal and Herve Jegou and Patrick Labatut and Piotr Bojanowski},
journal={Transactions on Machine Learning Research},
issn={2835-8856},
year={2026},
url={https://openreview.net/forum?id=2NlGyqNjns},
note={Featured Certification}
}

@inproceedings{vjepa21,
  title={V-jepa 2.1: Unlocking dense features in video self-supervised learning},
  author={Mur-Labadia, Lorenzo and Muckley, Matthew and Bar, Amir and Assran, Mido and Sinha, Koustuv and Rabbat, Mike and LeCun, Yann and Ballas, Nicolas},
  booktitle={European Conference on Computer Vision},
  pages={671--689},
  year={2026},
  organization={Springer}
}

@inproceedings{depthanything,
  title={Depth Anything: Unleashing the Power of Large-Scale Unlabeled Data},
  author={Yang, Lihe and Kang, Bingyi and Huang, Zilong and Xu, Xiaogang and Feng, Jiashi and Zhao, Hengshuang},
  booktitle={CVPR},
  year={2024}
}

@article{depth_anything_v2,
  title={Depth Anything V2},
  author={Yang, Lihe and Kang, Bingyi and Huang, Zilong and Zhao, Zhen and Xu, Xiaogang and Feng, Jiashi and Zhao, Hengshuang},
  journal={arXiv:2406.09414},
  year={2024}
}

@article{depthanything3,
  title={Depth Anything 3: recovering the visual space from any views},
  author={Haotong Lin and Sili Chen and Jun Hao Liew and Donny Y. Chen and Zhenyu Li and Guang Shi and Jiashi Feng and Bingyi Kang},
  journal={arXiv preprint arXiv:2511.10647},
  year={2025}
}

@article{cutler,
    author={Wang, Xudong and Girdhar, Rohit and Yu, Stella X and Misra, Ishan},
    title={Cut and Learn for Unsupervised Object Detection and Instance Segmentation},
    journal={arXiv preprint arXiv:2301.11320},
    year={2023},
}

@inproceedings{dino_tracker_2024,
    author        = {Tumanyan, Narek and Singer, Assaf and Bagon, Shai and Dekel, Tali},
    title         = {DINO-Tracker: Taming DINO for Self-Supervised Point Tracking in a Single Video},
    year          = {2024},
    booktitle = {European Conference on Computer Vision (ECCV)},
}

@misc{amradio,
      title={AM-RADIO: Agglomerative Vision Foundation Model -- Reduce All Domains Into One}, 
      author={Mike Ranzinger and Greg Heinrich and Jan Kautz and Pavlo Molchanov},
      year={2024},
      eprint={2312.06709},
      archivePrefix={arXiv},
      primaryClass={cs.CV},
      url={https://arxiv.org/abs/2312.06709}, 
}

@inproceedings{mapanything,
  title        = {{MapAnything}: Universal Feed-Forward Metric {3D} Reconstruction},
  author       = {Nikhil Keetha and Norman M\"uller and Johannes Sch\"onberger and Lorenzo Porzi and
                  Yuchen Zhang and Tobias Fischer and Arno Knapitsch and Duncan Zauss and
                  Ethan Weber and Nelson Antunes and Jonathon Luiten and Manuel Lopez-Antequera and 
                  Samuel Rota Bul\`o and Christian Richardt and Deva Ramanan and Sebastian Scherer and Peter Kontschieder},
  booktitle    = {International Conference on 3D Vision (3DV)},
  year         = {2026},
  organization = {IEEE}
}

@article{pi3,
  title={$\pi^3$: Permutation-Equivariant Visual Geometry Learning},
  author={Wang, Yifan and Zhou, Jianjun and Zhu, Haoyi and Chang, Wenzheng and Zhou, Yang and Li, Zizun and Chen, Junyi and Pang, Jiangmiao and Shen, Chunhua and He, Tong},
  journal={arXiv preprint arXiv:2507.13347},
  year={2025}
}

@misc{zhou2024dinowmworldmodelspretrained,
    title={DINO-WM: World Models on Pre-trained Visual Features enable Zero-shot Planning}, 
    author={Gaoyue Zhou and Hengkai Pan and Yann LeCun and Lerrel Pinto},
    year={2024},
    eprint={2411.04983},
    archivePrefix={arXiv},
    primaryClass={cs.RO},
    url={https://arxiv.org/abs/2411.04983}
}

@misc{assran2025vjepa2selfsupervisedvideo,
      title={V-JEPA 2: Self-Supervised Video Models Enable Understanding, Prediction and Planning}, 
      author={Mido Assran and Adrien Bardes and David Fan and Quentin Garrido and Russell Howes and Mojtaba and Komeili and Matthew Muckley and Ammar Rizvi and Claire Roberts and Koustuv Sinha and Artem Zholus and Sergio Arnaud and Abha Gejji and Ada Martin and Francois Robert Hogan and Daniel Dugas and Piotr Bojanowski and Vasil Khalidov and Patrick Labatut and Francisco Massa and Marc Szafraniec and Kapil Krishnakumar and Yong Li and Xiaodong Ma and Sarath Chandar and Franziska Meier and Yann LeCun and Michael Rabbat and Nicolas Ballas},
      year={2025},
      eprint={2506.09985},
      archivePrefix={arXiv},
      primaryClass={cs.AI},
      url={https://arxiv.org/abs/2506.09985}, 
}

@inproceedings{karypidis2025dinoforesight,
title={{DINO}-Foresight: Looking into the Future with {DINO}},
author={Efstathios Karypidis and Ioannis Kakogeorgiou and Spyros Gidaris and Nikos Komodakis},
booktitle={The Thirty-ninth Annual Conference on Neural Information Processing Systems},
year={2025},
url={https://openreview.net/forum?id=gimtybo07H}
}

@misc{backtothefeatures,
      title={Back to the Features: DINO as a Foundation for Video World Models}, 
      author={Federico Baldassarre and Marc Szafraniec and Basile Terver and Vasil Khalidov and Francisco Massa and Yann LeCun and Patrick Labatut and Maximilian Seitzer and Piotr Bojanowski},
      year={2025},
      eprint={2507.19468},
      archivePrefix={arXiv},
      primaryClass={cs.CV},
      url={https://arxiv.org/abs/2507.19468}, 
}

@misc{wang2021densecontrastivelearningselfsupervised,
      title={Dense Contrastive Learning for Self-Supervised Visual Pre-Training}, 
      author={Xinlong Wang and Rufeng Zhang and Chunhua Shen and Tao Kong and Lei Li},
      year={2021},
      eprint={2011.09157},
      archivePrefix={arXiv},
      primaryClass={cs.CV},
      url={https://arxiv.org/abs/2011.09157}, 
}

@misc{dipalo2024dinobotrobotmanipulationretrieval,
      title={DINOBot: Robot Manipulation via Retrieval and Alignment with Vision Foundation Models}, 
      author={Norman Di Palo and Edward Johns},
      year={2024},
      eprint={2402.13181},
      archivePrefix={arXiv},
      primaryClass={cs.RO},
      url={https://arxiv.org/abs/2402.13181}, 
}

@inproceedings{wang2024d3fields,
    title={D$^3$Fields: Dynamic 3D Descriptor Fields for Zero-Shot Generalizable Rearrangement},
    author={Wang, Yixuan and Zhang, Mingtong and Li, Zhuoran and Kelestemur, Tarik and Driggs-Campbell, Katherine and Wu, Jiajun and Fei-Fei, Li and Li, Yunzhu},
    booktitle={8th Annual Conference on Robot Learning},
    year={2024}
}

@article{kim24openvla,
    title={OpenVLA: An Open-Source Vision-Language-Action Model},
    author={{Moo Jin} Kim and Karl Pertsch and Siddharth Karamcheti and Ted Xiao and Ashwin Balakrishna and Suraj Nair and Rafael Rafailov and Ethan Foster and Grace Lam and Pannag Sanketi and Quan Vuong and Thomas Kollar and Benjamin Burchfiel and Russ Tedrake and Dorsa Sadigh and Sergey Levine and Percy Liang and Chelsea Finn},
    journal = {arXiv preprint arXiv:2406.09246},
    year={2024},
}

@inproceedings{
shang2024theia,
title={Theia: Distilling Diverse Vision Foundation Models for Robot Learning},
author={Jinghuan Shang and Karl Schmeckpeper and Brandon B. May and Maria Vittoria Minniti and Tarik Kelestemur and David Watkins and Laura Herlant},
booktitle={8th Annual Conference on Robot Learning},
year={2024},
url={https://openreview.net/forum?id=ylZHvlwUcI}
}

@inproceedings{objectnet,
 author = {Barbu, Andrei and Mayo, David and Alverio, Julian and Luo, William and Wang, Christopher and Gutfreund, Dan and Tenenbaum, Josh and Katz, Boris},
 booktitle = {Advances in Neural Information Processing Systems},
 editor = {H. Wallach and H. Larochelle and A. Beygelzimer and F. d\textquotesingle Alch\'{e}-Buc and E. Fox and R. Garnett},
 pages = {},
 publisher = {Curran Associates, Inc.},
 title = {ObjectNet: A large-scale bias-controlled dataset for pushing the limits of object recognition models},
 url = {https://proceedings.neurips.cc/paper_files/paper/2019/file/97af07a14cacba681feacf3012730892-Paper.pdf},
 volume = {32},
 year = {2019}
}

@inproceedings{strikeapose,
author = {Ramanan, Deva and Forsyth, D. A. and Zisserman, Andrew},
title = {Strike a Pose: Tracking People by Finding Stylized Poses},
year = {2005},
isbn = {0769523722},
publisher = {IEEE Computer Society},
address = {USA},
url = {https://doi.org/10.1109/CVPR.2005.335},
doi = {10.1109/CVPR.2005.335},
booktitle = {Proceedings of the 2005 IEEE Computer Society Conference on Computer Vision and Pattern Recognition (CVPR'05) - Volume 1 - Volume 01},
pages = {271–278},
numpages = {8},
series = {CVPR '05}
}

@Article{Lenc2014UnderstandingIR,
 author = {K. Lenc and A. Vedaldi},
 booktitle = {International Journal of Computer Vision},
 journal = {International Journal of Computer Vision},
 pages = {456 - 476},
 title = {Understanding Image Representations by Measuring Their Equivariance and Equivalence},
 volume = {127},
 year = {2014}
}

@misc{cohen2016groupequivariantconvolutionalnetworks,
      title={Group Equivariant Convolutional Networks}, 
      author={Taco S. Cohen and Max Welling},
      year={2016},
      eprint={1602.07576},
      archivePrefix={arXiv},
      primaryClass={cs.LG},
      url={https://arxiv.org/abs/1602.07576}, 
}

@misc{bordes2023pugphotorealisticsemanticallycontrollable,
      title={PUG: Photorealistic and Semantically Controllable Synthetic Data for Representation Learning}, 
      author={Florian Bordes and Shashank Shekhar and Mark Ibrahim and Diane Bouchacourt and Pascal Vincent and Ari S. Morcos},
      year={2023},
      eprint={2308.03977},
      archivePrefix={arXiv},
      primaryClass={cs.CV},
      url={https://arxiv.org/abs/2308.03977}, 
}

@article{DICARLO2007333,
title = {Untangling invariant object recognition},
journal = {Trends in Cognitive Sciences},
volume = {11},
number = {8},
pages = {333-341},
year = {2007},
issn = {1364-6613},
doi = {https://doi.org/10.1016/j.tics.2007.06.010},
url = {https://www.sciencedirect.com/science/article/pii/S1364661307001593},
author = {James J. DiCarlo and David D. Cox},
}

@article{dicarlo2012how,
  author = {DiCarlo, James J and Zoccolan, Davide and Rust, Nicole C},
  title = {How does the brain solve visual object recognition?},
  journal = {Neuron},
  shortjournal = {Neuron},
  year = {2012},
  volume = {73},
  number = {3},
  pages = {415--434},
  doi = {10.1016/j.neuron.2012.01.010},
  pmid = {22325196},
  issn = {1097-4199},
}

@misc{garrido2023selfsupervisedlearningsplitinvariant,
      title={Self-supervised learning of Split Invariant Equivariant representations}, 
      author={Quentin Garrido and Laurent Najman and Yann Lecun},
      year={2023},
      eprint={2302.10283},
      archivePrefix={arXiv},
      primaryClass={cs.CV},
      url={https://arxiv.org/abs/2302.10283}, 
}

@inproceedings{yin2026tdfixer,
  title={3D-Fixer: Coarse-to-Fine In-place Completion for 3D Scenes from a Single Image},
  author={Yin, Ze-Xin and Liu, Liu and Wang, Xinjie and Sui, Wei and Su, Zhizhong and Yang, Jian and Xie, jin},
  booktitle={Proceedings of the Computer Vision and Pattern Recognition Conference},
  year={2026}
}

@misc{hu2021loralowrankadaptationlarge,
      title={LoRA: Low-Rank Adaptation of Large Language Models}, 
      author={Edward J. Hu and Yelong Shen and Phillip Wallis and Zeyuan Allen-Zhu and Yuanzhi Li and Shean Wang and Lu Wang and Weizhu Chen},
      year={2021},
      eprint={2106.09685},
      archivePrefix={arXiv},
      primaryClass={cs.CL},
      url={https://arxiv.org/abs/2106.09685}, 
}

@misc{hénaff2021efficientvisualpretrainingcontrastive,
      title={Efficient Visual Pretraining with Contrastive Detection}, 
      author={Olivier J. Hénaff and Skanda Koppula and Jean-Baptiste Alayrac and Aaron van den Oord and Oriol Vinyals and João Carreira},
      year={2021},
      eprint={2103.10957},
      archivePrefix={arXiv},
      primaryClass={cs.CV},
      url={https://arxiv.org/abs/2103.10957}, 
}

@InProceedings{Radford2021LearningTV,
 author = {A. Radford and Jong Wook Kim and Chris Hallacy and A. Ramesh and Gabriel Goh and S. Agarwal and G. Sastry and Amanda Askell and Pamela Mishkin and Jack Clark and G. Krueger and I. Sutskever},
 booktitle = {International Conference on Machine Learning},
 pages = {8748-8763},
 title = {Learning Transferable Visual Models From Natural Language Supervision},
 year = {2021}
}

@misc{zhai2023sigmoidlosslanguageimage,
      title={Sigmoid Loss for Language Image Pre-Training}, 
      author={Xiaohua Zhai and Basil Mustafa and Alexander Kolesnikov and Lucas Beyer},
      year={2023},
      eprint={2303.15343},
      archivePrefix={arXiv},
      primaryClass={cs.CV},
      url={https://arxiv.org/abs/2303.15343}, 
}

@misc{tschannen2025siglip2multilingualvisionlanguage,
      title={SigLIP 2: Multilingual Vision-Language Encoders with Improved Semantic Understanding, Localization, and Dense Features}, 
      author={Michael Tschannen and Alexey Gritsenko and Xiao Wang and Muhammad Ferjad Naeem and Ibrahim Alabdulmohsin and Nikhil Parthasarathy and Talfan Evans and Lucas Beyer and Ye Xia and Basil Mustafa and Olivier Hénaff and Jeremiah Harmsen and Andreas Steiner and Xiaohua Zhai},
      year={2025},
      eprint={2502.14786},
      archivePrefix={arXiv},
      primaryClass={cs.CV},
      url={https://arxiv.org/abs/2502.14786}, 
}

@misc{bolya2025perceptionencoderbestvisual,
      title={Perception Encoder: The best visual embeddings are not at the output of the network}, 
      author={Daniel Bolya and Po-Yao Huang and Peize Sun and Jang Hyun Cho and Andrea Madotto and Chen Wei and Tengyu Ma and Jiale Zhi and Jathushan Rajasegaran and Hanoona Rasheed and Junke Wang and Marco Monteiro and Hu Xu and Shiyu Dong and Nikhila Ravi and Daniel Li and Piotr Dollár and Christoph Feichtenhofer},
      year={2025},
      eprint={2504.13181},
      archivePrefix={arXiv},
      primaryClass={cs.CV},
      url={https://arxiv.org/abs/2504.13181}, 
}

@misc{he2021maskedautoencodersscalablevision,
      title={Masked Autoencoders Are Scalable Vision Learners}, 
      author={Kaiming He and Xinlei Chen and Saining Xie and Yanghao Li and Piotr Dollár and Ross Girshick},
      year={2021},
      eprint={2111.06377},
      archivePrefix={arXiv},
      primaryClass={cs.CV},
      url={https://arxiv.org/abs/2111.06377}, 
}

@misc{zhou2022ibotimagebertpretraining,
      title={iBOT: Image BERT Pre-Training with Online Tokenizer}, 
      author={Jinghao Zhou and Chen Wei and Huiyu Wang and Wei Shen and Cihang Xie and Alan Yuille and Tao Kong},
      year={2022},
      eprint={2111.07832},
      archivePrefix={arXiv},
      primaryClass={cs.CV},
      url={https://arxiv.org/abs/2111.07832}, 
}

@misc{tang2023emergentcorrespondenceimagediffusion,
      title={Emergent Correspondence from Image Diffusion}, 
      author={Luming Tang and Menglin Jia and Qianqian Wang and Cheng Perng Phoo and Bharath Hariharan},
      year={2023},
      eprint={2306.03881},
      archivePrefix={arXiv},
      primaryClass={cs.CV},
      url={https://arxiv.org/abs/2306.03881}, 
}

@misc{zhang2023talefeaturesstablediffusion,
      title={A Tale of Two Features: Stable Diffusion Complements DINO for Zero-Shot Semantic Correspondence}, 
      author={Junyi Zhang and Charles Herrmann and Junhwa Hur and Luisa Polania Cabrera and Varun Jampani and Deqing Sun and Ming-Hsuan Yang},
      year={2023},
      eprint={2305.15347},
      archivePrefix={arXiv},
      primaryClass={cs.CV},
      url={https://arxiv.org/abs/2305.15347}, 
}

@misc{zhang2024tellingleftrightidentifying,
      title={Telling Left from Right: Identifying Geometry-Aware Semantic Correspondence}, 
      author={Junyi Zhang and Charles Herrmann and Junhwa Hur and Eric Chen and Varun Jampani and Deqing Sun and Ming-Hsuan Yang},
      year={2024},
      eprint={2311.17034},
      archivePrefix={arXiv},
      primaryClass={cs.CV},
      url={https://arxiv.org/abs/2311.17034}, 
}

@misc{xiao2020noisesignalroleimage,
      title={Noise or Signal: The Role of Image Backgrounds in Object Recognition}, 
      author={Kai Xiao and Logan Engstrom and Andrew Ilyas and Aleksander Madry},
      year={2020},
      eprint={2006.09994},
      archivePrefix={arXiv},
      primaryClass={cs.CV},
      url={https://arxiv.org/abs/2006.09994}, 
}

@misc{zhao2022oodcvbenchmarkrobustnessoutofdistribution,
      title={OOD-CV: A Benchmark for Robustness to Out-of-Distribution Shifts of Individual Nuisances in Natural Images}, 
      author={Bingchen Zhao and Shaozuo Yu and Wufei Ma and Mingxin Yu and Shenxiao Mei and Angtian Wang and Ju He and Alan Yuille and Adam Kortylewski},
      year={2022},
      eprint={2111.14341},
      archivePrefix={arXiv},
      primaryClass={cs.CV},
      url={https://arxiv.org/abs/2111.14341}, 
}

@misc{zhang2024imagenetdbenchmarkingneuralnetwork,
      title={ImageNet-D: Benchmarking Neural Network Robustness on Diffusion Synthetic Object}, 
      author={Chenshuang Zhang and Fei Pan and Junmo Kim and In So Kweon and Chengzhi Mao},
      year={2024},
      eprint={2403.18775},
      archivePrefix={arXiv},
      primaryClass={cs.CV},
      url={https://arxiv.org/abs/2403.18775}, 
}

@misc{dangovski2022equivariantcontrastivelearning,
      title={Equivariant Contrastive Learning}, 
      author={Rumen Dangovski and Li Jing and Charlotte Loh and Seungwook Han and Akash Srivastava and Brian Cheung and Pulkit Agrawal and Marin Soljačić},
      year={2022},
      eprint={2111.00899},
      archivePrefix={arXiv},
      primaryClass={cs.CV},
      url={https://arxiv.org/abs/2111.00899}, 
}

@misc{lee2021improvingtransferabilityrepresentationsaugmentationaware,
      title={Improving Transferability of Representations via Augmentation-Aware Self-Supervision}, 
      author={Hankook Lee and Kibok Lee and Kimin Lee and Honglak Lee and Jinwoo Shin},
      year={2021},
      eprint={2111.09613},
      archivePrefix={arXiv},
      primaryClass={cs.LG},
      url={https://arxiv.org/abs/2111.09613}, 
}

@misc{devillers2023equimodequivariancemoduleimprove,
      title={EquiMod: An Equivariance Module to Improve Self-Supervised Learning}, 
      author={Alexandre Devillers and Mathieu Lefort},
      year={2023},
      eprint={2211.01244},
      archivePrefix={arXiv},
      primaryClass={cs.LG},
      url={https://arxiv.org/abs/2211.01244}, 
}

@misc{pariza2025nearfarpatchorderingenhances,
      title={Near, far: Patch-ordering enhances vision foundation models' scene understanding}, 
      author={Valentinos Pariza and Mohammadreza Salehi and Gertjan Burghouts and Francesco Locatello and Yuki M. Asano},
      year={2025},
      eprint={2408.11054},
      archivePrefix={arXiv},
      primaryClass={cs.CV},
      url={https://arxiv.org/abs/2408.11054}, 
}

@misc{pinheiro2020unsupervisedlearningdensevisual,
      title={Unsupervised Learning of Dense Visual Representations}, 
      author={Pedro O. Pinheiro and Amjad Almahairi and Ryan Y. Benmalek and Florian Golemo and Aaron Courville},
      year={2020},
      eprint={2011.05499},
      archivePrefix={arXiv},
      primaryClass={cs.CV},
      url={https://arxiv.org/abs/2011.05499}, 
}

@misc{lebailly2024criboselfsupervisedlearningcrossimage,
      title={CrIBo: Self-Supervised Learning via Cross-Image Object-Level Bootstrapping}, 
      author={Tim Lebailly and Thomas Stegmüller and Behzad Bozorgtabar and Jean-Philippe Thiran and Tinne Tuytelaars},
      year={2024},
      eprint={2310.07855},
      archivePrefix={arXiv},
      primaryClass={cs.CV},
      url={https://arxiv.org/abs/2310.07855}, 
}

@misc{liu2024matchersegmentshotusing,
      title={Matcher: Segment Anything with One Shot Using All-Purpose Feature Matching}, 
      author={Yang Liu and Muzhi Zhu and Hengtao Li and Hao Chen and Xinlong Wang and Chunhua Shen},
      year={2024},
      eprint={2305.13310},
      archivePrefix={arXiv},
      primaryClass={cs.CV},
      url={https://arxiv.org/abs/2305.13310}, 
}

@misc{fu2023dreamsimlearningnewdimensions,
      title={DreamSim: Learning New Dimensions of Human Visual Similarity using Synthetic Data}, 
      author={Stephanie Fu and Netanel Tamir and Shobhita Sundaram and Lucy Chai and Richard Zhang and Tali Dekel and Phillip Isola},
      year={2023},
      eprint={2306.09344},
      archivePrefix={arXiv},
      primaryClass={cs.CV},
      doi={https://doi.org/10.5555/3666122.3668330},
      url={https://arxiv.org/abs/2306.09344}, 
}

@misc{zhang2023personalizesegmentmodelshot,
      title={Personalize Segment Anything Model with One Shot}, 
      author={Renrui Zhang and Zhengkai Jiang and Ziyu Guo and Shilin Yan and Junting Pan and Xianzheng Ma and Hao Dong and Peng Gao and Hongsheng Li},
      year={2023},
      eprint={2305.03048},
      archivePrefix={arXiv},
      primaryClass={cs.CV},
      url={https://arxiv.org/abs/2305.03048}, 
}

@misc{probe3d,
      title={Probing the 3D Awareness of Visual Foundation Models}, 
      author={Mohamed El Banani and Amit Raj and Kevis-Kokitsi Maninis and Abhishek Kar and Yuanzhen Li and Michael Rubinstein and Deqing Sun and Leonidas Guibas and Justin Johnson and Varun Jampani},
      year={2024},
      eprint={2404.08636},
      archivePrefix={arXiv},
      primaryClass={cs.CV},
      url={https://arxiv.org/abs/2404.08636}, 
}

@misc{mochi,
      title={Evaluating Multiview Object Consistency in Humans and Image Models}, 
      author={Tyler Bonnen and Stephanie Fu and Yutong Bai and Thomas O'Connell and Yoni Friedman and Nancy Kanwisher and Joshua B. Tenenbaum and Alexei A. Efros},
      year={2024},
      eprint={2409.05862},
      archivePrefix={arXiv},
      primaryClass={cs.CV},
      url={https://arxiv.org/abs/2409.05862}, 
}

@misc{vidfm3d,
      title={How Much 3D Do Video Foundation Models Encode?}, 
      author={Zixuan Huang and Xiang Li and Zhaoyang Lv and James M. Rehg},
      year={2025},
      eprint={2512.19949},
      archivePrefix={arXiv},
      primaryClass={cs.CV},
      url={https://arxiv.org/abs/2512.19949}, 
}

@misc{feat2gs,
      title={Feat2GS: Probing Visual Foundation Models with Gaussian Splatting}, 
      author={Yue Chen and Xingyu Chen and Anpei Chen and Gerard Pons-Moll and Yuliang Xiu},
      year={2026},
      eprint={2412.09606},
      archivePrefix={arXiv},
      primaryClass={cs.CV},
      doi={https://doi.org/10.1109/CVPR52734.2025.00595},
      url={https://arxiv.org/abs/2412.09606}, 
}

@misc{seese3,
      title={SeeSE3: Emergence of 3D Space in Vision Features}, 
      author={Caroline Chen and Sayna Ebrahimi and Fedor Kitashov and Ming-Hsuan Yang and Leonidas Guibas and Viorica Pătrăucean and Maks Ovsjanikov},
      year={2026},
      eprint={2607.14228},
      archivePrefix={arXiv},
      primaryClass={cs.CV},
      url={https://arxiv.org/abs/2607.14228}, 
}

@misc{lexicon3d,
      title={Lexicon3D: Probing Visual Foundation Models for Complex 3D Scene Understanding}, 
      author={Yunze Man and Shuhong Zheng and Zhipeng Bao and Martial Hebert and Liang-Yan Gui and Yu-Xiong Wang},
      year={2025},
      eprint={2409.03757},
      archivePrefix={arXiv},
      primaryClass={cs.CV},
      url={https://arxiv.org/abs/2409.03757}, 
}

@misc{fit3d,
      title={Improving 2D Feature Representations by 3D-Aware Fine-Tuning}, 
      author={Yuanwen Yue and Anurag Das and Francis Engelmann and Siyu Tang and Jan Eric Lenssen},
      year={2024},
      eprint={2407.20229},
      archivePrefix={arXiv},
      primaryClass={cs.CV},
      url={https://arxiv.org/abs/2407.20229}, 
}

@misc{mum,
      title={Improving 2D Feature Representations by 3D-Aware Fine-Tuning}, 
      author={Yuanwen Yue and Anurag Das and Francis Engelmann and Siyu Tang and Jan Eric Lenssen},
      year={2024},
      eprint={2407.20229},
      archivePrefix={arXiv},
      primaryClass={cs.CV},
      url={https://arxiv.org/abs/2407.20229}, 
}

@misc{muskie,
      title={Muskie: Multi-view Masked Image Modeling for 3D Vision Pre-training}, 
      author={Wenyu Li and Sidun Liu and Peng Qiao and Yong Dou and Tongrui Hu},
      year={2025},
      eprint={2511.18115},
      archivePrefix={arXiv},
      primaryClass={cs.CV},
      url={https://arxiv.org/abs/2511.18115}, 
}

@misc{poincar3,
      title={Emergent Multi-View Geometry Through Self-Distillation}, 
      author={David Nordström and Thibaut Loiseau and Vincent Lepetit and Michael Felsberg and Guillaume Bourmaud and Fredrik Kahl},
      year={2026},
      eprint={2609.39227},
      archivePrefix={arXiv},
      primaryClass={cs.CV},
      url={https://arxiv.org/abs/2609.39227}, 
}

@inproceedings{any4d,
  title={Any4d: Unified feed-forward metric 4d reconstruction},
  author={Karhade, Jay and Keetha, Nikhil and Zhang, Yuchen and Gupta, Tanisha and Sharma, Akash and Scherer, Sebastian and Ramanan, Deva},
  booktitle={Proceedings of the IEEE/CVF Conference on Computer Vision and Pattern Recognition},
  pages={14578--14589},
  year={2026}
}

@inproceedings{vggt,
  title={Vggt: Visual geometry grounded transformer},
  author={Wang, Jianyuan and Chen, Minghao and Karaev, Nikita and Vedaldi, Andrea and Rupprecht, Christian and Novotny, David},
  booktitle={2025 IEEE/CVF Conference on Computer Vision and Pattern Recognition (CVPR)},
  pages={5294--5306},
  year={2025},
  organization={IEEE}
}

@misc{multiviewfeatequivICLR25,
      title={Multiview Equivariance Improves 3D Correspondence Understanding with Minimal Feature Finetuning}, 
      author={Yang You and Yixin Li and Congyue Deng and Yue Wang and Leonidas Guibas},
      year={2025},
      eprint={2411.19458},
      archivePrefix={arXiv},
      primaryClass={cs.CV},
      url={https://arxiv.org/abs/2411.19458}, 
}

@misc{splatndistillICLR26,
      title={Splat and Distill: Augmenting Teachers with Feed-Forward 3D Reconstruction For 3D-Aware Distillation}, 
      author={David Shavin and Sagie Benaim},
      year={2026},
      eprint={2602.06032},
      archivePrefix={arXiv},
      primaryClass={cs.CV},
      url={https://arxiv.org/abs/2602.06032}, 
}

@misc{sarlin2020supergluelearningfeaturematching,
      title={SuperGlue: Learning Feature Matching with Graph Neural Networks}, 
      author={Paul-Edouard Sarlin and Daniel DeTone and Tomasz Malisiewicz and Andrew Rabinovich},
      year={2020},
      eprint={1911.11763},
      archivePrefix={arXiv},
      primaryClass={cs.CV},
      url={https://arxiv.org/abs/1911.11763}, 
}

@article{segre2025multi,
  title={Multi-View Foundation Models},
  author={Segre, Leo and Hirschorn, Or and Avidan, Shai},
  journal={arXiv preprint arXiv:2512.15708},
  year={2025}
}

@inproceedings{sundaram2025personalized,
  title={Personalized representation from personalized generation},
  author={Sundaram, Shobhita and Chae, Julia and Tian, Yonglong and Beery, Sara and Isola, Phillip},
  booktitle={International Conference on Learning Representations},
  volume={2025},
  pages={92572--92606},
  year={2025}
}

@misc{deitke2023objaversexluniverse10m3d,
      title={Objaverse-XL: A Universe of 10M+ 3D Objects}, 
      author={Matt Deitke and Ruoshi Liu and Matthew Wallingford and Huong Ngo and Oscar Michel and Aditya Kusupati and Alan Fan and Christian Laforte and Vikram Voleti and Samir Yitzhak Gadre and Eli VanderBilt and Aniruddha Kembhavi and Carl Vondrick and Georgia Gkioxari and Kiana Ehsani and Ludwig Schmidt and Ali Farhadi},
      year={2023},
      eprint={2307.05663},
      archivePrefix={arXiv},
      primaryClass={cs.CV},
      url={https://arxiv.org/abs/2307.05663}, 
}

@misc{cimpoi2013describingtextureswild,
      title={Describing Textures in the Wild}, 
      author={Mircea Cimpoi and Subhransu Maji and Iasonas Kokkinos and Sammy Mohamed and Andrea Vedaldi},
      year={2013},
      eprint={1311.3618},
      archivePrefix={arXiv},
      primaryClass={cs.CV},
      url={https://arxiv.org/abs/1311.3618}, 
}

@inproceedings{Silberman:ECCV12,
  author    = {Nathan Silberman, Derek Hoiem, Pushmeet Kohli and Rob Fergus},
  title     = {Indoor Segmentation and Support Inference from RGBD Images},
  booktitle = {ECCV},
  year      = {2012}
}

@misc{zhou2018semanticunderstandingscenesade20k,
      title={Semantic Understanding of Scenes through the ADE20K Dataset}, 
      author={Bolei Zhou and Hang Zhao and Xavier Puig and Tete Xiao and Sanja Fidler and Adela Barriuso and Antonio Torralba},
      year={2018},
      eprint={1608.05442},
      archivePrefix={arXiv},
      primaryClass={cs.CV},
      url={https://arxiv.org/abs/1608.05442}, 
}

@inproceedings{kim2025orida,
    title={ORIDa: Object-centric Real-world Image Composition Dataset},
    author={Kim, Jinwoo and Han, Sangmin and Jeong, Jinho and Choi, Jiwoo and Kim, Dongyeoung and Kim, Seon Joo},
    booktitle={Proceedings of the Computer Vision and Pattern Recognition Conference},
    pages={3051--3060},
    year={2025}
  }

@misc{dünkel2026socobenchmarkingsemanticobject,
      title={SOCO: Benchmarking Semantic Object Correspondence in Vision Foundation Models},
      author={Olaf Dünkel and Basavaraj Sunagad and Haoran Wang and David T. Hoffmann and Christian Theobalt and Adam Kortylewski},
      year={2026},
      eprint={2605.31597},
      archivePrefix={arXiv},
      primaryClass={cs.CV},
      url={https://arxiv.org/abs/2605.31597},
}

@misc{gsod,
      title={Google Scanned Objects: A High-Quality Dataset of 3D Scanned Household Items}, 
      author={Laura Downs and Anthony Francis and Nate Koenig and Brandon Kinman and Ryan Hickman and Krista Reymann and Thomas B. McHugh and Vincent Vanhoucke},
      year={2022},
      eprint={2204.11918},
      archivePrefix={arXiv},
      primaryClass={cs.RO},
      url={https://arxiv.org/abs/2204.11918}, 
}

@misc{doersch2023tapvidbenchmarktrackingpoint,
      title={TAP-Vid: A Benchmark for Tracking Any Point in a Video}, 
      author={Carl Doersch and Ankush Gupta and Larisa Markeeva and Adrià Recasens and Lucas Smaira and Yusuf Aytar and João Carreira and Andrew Zisserman and Yi Yang},
      year={2023},
      eprint={2211.03726},
      archivePrefix={arXiv},
      primaryClass={cs.CV},
      url={https://arxiv.org/abs/2211.03726}, 
}

@misc{ponttuset20182017davischallengevideo,
      title={The 2017 DAVIS Challenge on Video Object Segmentation}, 
      author={Jordi Pont-Tuset and Federico Perazzi and Sergi Caelles and Pablo Arbeláez and Alex Sorkine-Hornung and Luc Van Gool},
      year={2018},
      eprint={1704.00675},
      archivePrefix={arXiv},
      primaryClass={cs.CV},
      url={https://arxiv.org/abs/1704.00675}, 
}

@misc{dai2017scannetrichlyannotated3dreconstructions,
      title={ScanNet: Richly-annotated 3D Reconstructions of Indoor Scenes}, 
      author={Angela Dai and Angel X. Chang and Manolis Savva and Maciej Halber and Thomas Funkhouser and Matthias Nießner},
      year={2017},
      eprint={1702.04405},
      archivePrefix={arXiv},
      primaryClass={cs.CV},
      url={https://arxiv.org/abs/1702.04405}, 
}

@misc{lin2015microsoftcococommonobjects,
      title={Microsoft COCO: Common Objects in Context}, 
      author={Tsung-Yi Lin and Michael Maire and Serge Belongie and Lubomir Bourdev and Ross Girshick and James Hays and Pietro Perona and Deva Ramanan and C. Lawrence Zitnick and Piotr Dollár},
      year={2015},
      eprint={1405.0312},
      archivePrefix={arXiv},
      primaryClass={cs.CV},
      url={https://arxiv.org/abs/1405.0312}, 
}

@misc{denninger2019blenderproc,
      title={BlenderProc}, 
      author={Maximilian Denninger and Martin Sundermeyer and Dominik Winkelbauer and Youssef Zidan and Dmitry Olefir and Mohamad Elbadrawy and Ahsan Lodhi and Harinandan Katam},
      year={2019},
      eprint={1911.01911},
      archivePrefix={arXiv},
      primaryClass={cs.CV},
      url={https://arxiv.org/abs/1911.01911}, 
}

@misc{romaomega,
      title={RoMa-$\Omega$: What Feed-Forward 3D Models Know About Image Matching}, 
      author={David Nordström and Xinyue Zhang and Thibaut Loiseau and Vincent Lepetit and Fredrik Kahl},
      year={2026},
      eprint={2609.09507},
      archivePrefix={arXiv},
      primaryClass={cs.CV},
      url={https://arxiv.org/abs/2609.09507}, 
}
}
\end{document}